\documentclass[twoside,11pt]{article}
\usepackage[preprint]{jmlr2e}
\renewenvironment{proof}{\par\noindent\textbf{Proof}\enspace}
  {\unskip\nobreak\hfill\quad\BlackBox\par\addvspace{2mm}}
\usepackage[T1]{fontenc}
\usepackage{lmodern,microtype,amsmath,mathtools,booktabs,array,enumitem,xcolor}
\ifdefined\pdfglyphtounicode
  \InputIfFileExists{glyphtounicode-cmex.tex}{}{}
\fi
\hypersetup{colorlinks=true,linkcolor=blue!40!black,citecolor=blue!40!black,urlcolor=blue!40!black,
 pdfauthor={Siu-Cheong Lau},
 pdftitle={Divergence of Learning Dynamics and Compactification on Quiver Moduli}}
\setlist{nosep,leftmargin=*}
\newtheorem{mainresult}{Theorem}

\newcommand{\R}{\mathbb R}
\newcommand{\C}{\mathbb C}
\newcommand{\tr}{\operatorname{tr}}

\newcommand{\Gr}{\operatorname{Gr}}
\newcommand{\grad}{\operatorname{grad}}
\newcommand{\diag}{\operatorname{diag}}
\newcommand{\Crit}{\operatorname{Crit}}
\newcommand{\DivThm}{\hyperref[thm:divergence]{Divergence Theorem}}
\newcommand{\ConvThm}{\hyperref[thm:compact-sgd]{Convergence Theorem}}
\ShortHeadings{Divergence and Compactification in Learning}{Lau}
\firstpageno{1}
\begin{document}
\setlength{\abovedisplayskip}{8pt plus 2pt minus 4pt}
\setlength{\belowdisplayskip}{8pt plus 2pt minus 4pt}
\setlength{\bibsep}{3.5pt plus 1pt minus 1pt}
\renewcommand{\bibfont}{\small}
\title{Divergence of Learning Dynamics and Compactification\\
on Quiver Moduli}
\author{\name Siu-Cheong Lau \email \href{mailto:lau@math.bu.edu}{lau@math.bu.edu}\\
        \addr Department of Mathematics and Statistics, Boston University\\
        \addr 665 Commonwealth Avenue, Boston, MA 02215, USA}
\maketitle
\thispagestyle{empty}
\begin{abstract}%
When must the weight norm tend to infinity during Euclidean training,
and how can learning continue? Our Divergence Theorem gives criteria
for gradient flow and full-batch gradient descent. Consider a class of
smooth regression networks of arbitrary width with a shared scalar
affine bottleneck. For almost all datasets with $p\ge1$ features and
at least $p+2$ observations, there is an open set of initial conditions
from which each output weight grows in magnitude on the order of $t^{1/3}$
under gradient flow.
The limiting model still admits strict descent. Using framed quiver moduli
\citep{jeffreys2021quiver,jeffreys2023uniform}, we define a smooth
reconstruction loss on a compact space of networks. From one selected
model trained on BoolQ features, Euclidean gradient flow approaches a chart
boundary asymptotically while gradient flow for a metric defined by quiver
paths crosses it in finite time. Our Convergence Theorem gives conditions under which
stochastic gradient descent approaches the critical set almost surely
and converges to one critical point if the set is finite. In next-byte
prediction, normalized frames reduced test loss relative to fixed
coordinates in all 48 paired comparisons across six frozen predictors.
\end{abstract}
\begin{keywords}
gradient flow, parameter divergence, stochastic gradient descent, framed quiver moduli, compactification
\end{keywords}
\section{Introduction}

Learning usually proceeds by stochastic gradient descent (SGD) or one
of its variants in a Euclidean space of weights \citep{bottou2018}.
Given a loss $L$ averaged over the training set, SGD updates the weights
by $\theta_{k+1}=\theta_k-\eta_k G_k$, where $G_k$ estimates $\nabla L(\theta_k)$
from a random batch of examples and $\eta_k>0$ is the step size.
In continuous time, \emph{gradient flow} follows the negative gradient of the full loss,
$\dot\theta=-\nabla L(\theta)$. Even as the loss decreases, weights
can grow without bound, precluding convergence to a finite weight vector.
In floating-point arithmetic, a small update to a large weight can be
lost to rounding \citep[Section~4.3]{an2026}.
How can learning continue if weights diverge?

\paragraph{Crossing infinity.}
We fit a line through the origin to $\pm(1,2),\pm(1,3)$ by minimizing
mean squared distance. Our only weight is the slope $z$.
We start at $z=-0.8$. The optimal slope is
$z_*=(11+\sqrt{221})/10>0$ (Section~\ref{sec:one-sided}).
Every continuous path of finite slopes between them passes through
$-0.5$, where the loss is $7.4$, above the initial loss of about $6.79$.
Thus every continuous path to the optimum along which the loss never
increases must pass through the vertical line. The slope must \emph{cross infinity}.

\begin{figure}[tb]
\centering
\includegraphics[width=\linewidth]{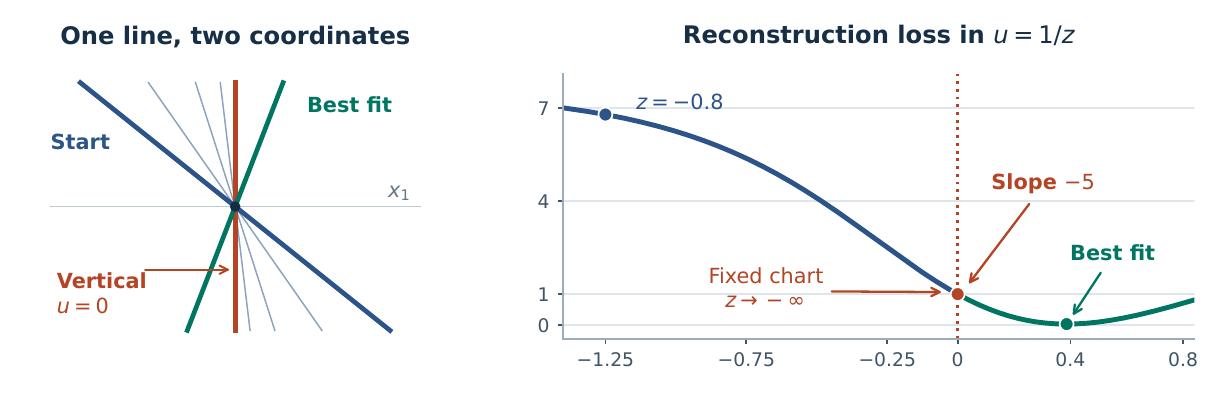}
\caption{From $z=-0.8$ (blue), descent in $z$ approaches the vertical
$u=0$ (red). Descent in the angle crosses it and converges to $z_*$ (green).}
\label{fig:mechanism}
\end{figure}

We write $[1:z]$ for the line spanned by $(1,z)$. For $z\ne0$ the same
line is $[u:1]$, where $u=1/z$. Each coordinate describes part of the
space of lines and is called a \emph{chart}. The vertical line is $u=0$
(Figure~\ref{fig:mechanism}). In these coordinates we have
\[
 F(u)=\frac{1-5u+6.5u^2}{1+u^2},\qquad
 F'(0)=-5,\qquad \frac{d}{dz}F(1/z)=-\frac{F'(1/z)}{z^2}.
\]
How fast does the line move as it approaches the vertical?
Euclidean gradient flow in $z$ induces $\dot u=-u^4 F'(u)$, so its
speed in $u$ tends to zero. Measuring distances between lines by
their angle gives $\dot u=-(1+u^2)^2 F'(u)$ (Section~\ref{sec:one-sided}).
The velocity at $u=0$ is now $5$. The line crosses the vertical in
finite time and converges to the best fit.

What happens if we use SGD in the original slope coordinate?
From $z=-0.8$, SGD drives $z$ to $-\infty$ for \emph{every} minibatch sequence
under the conditions of Corollary~\ref{cor:stochastic-divergence}.
After 30,000 updates from this slope with 32 paired sample sequences
(Section~\ref{sec:synthetic-projection}), median loss was $1.52070$
in $z$ and $0.03357$ on the unit circle, against a minimum of $0.03348$.

\paragraph{When must the weights diverge?}
Our \DivThm{} (Theorem~\ref{thm:divergence}) identifies regions from
which Euclidean gradient descent must diverge. Part~(i) concerns a
closed region preserved by gradient flow in which the twice continuously
differentiable loss $L$ is bounded below and $\nabla L$ never vanishes. Every trajectory
starting there diverges in norm. The same conclusion holds for full-batch
descent when the updates preserve the region and satisfy the stated
Hessian and step-size bounds.
Of 568 feature pairs in four datasets, 303 pass our covariance test
(Section~\ref{sec:long-learning}). For 258 of these pairs, the probability
of divergence under gradient flow exceeds $30\%$ for a standard normal initial slope.

For the regression networks in part~(ii), we can test for such a region
\emph{before training}. We fit an affine function to the targets $y_i$
by least squares and obtain the fitted values $\hat y_i=\alpha+\beta^\top x_i$.
We check that the input matrix, augmented by a column of ones for
the intercept, has linearly independent columns. We also test whether
$\sum_i(\hat y_i-y_i)\hat y_i^2\ne0$.
For $p\ge1$ features and $N\ge p+2$ observations, we prove that the
datasets failing either test form a set of volume zero in $\R^{N(p+1)}$.
Thus both tests pass with probability one for any probability density
on this space of inputs and targets, since its integral over that set is zero.

For each dataset passing both tests, a nonempty open set of initial
weights leads to divergence. Every nonsingular Gaussian initialization
has positive probability of falling in this set. Under additional
independence and variance assumptions, Proposition~\ref{prop:regression-probability}
gives bounds as the width varies.
Under gradient flow from this set, the magnitude of each output
weight $a_j$ is of order $t^{1/3}$. Its hidden weight $v_j$ tends to zero,
while $a_jv_j$ tends to a finite nonzero limit.
Proposition~\ref{prop:generic-reference} extends this rate to a class
of networks of arbitrary depth that subtract a frozen reference output.

\paragraph{What if the region contains critical points?}
Part~(iii) of the \DivThm{} allows isolated critical points with a
direction of negative curvature. The initial conditions whose trajectories
converge to these points form a set of volume zero in the region.
For an initialization law $\mu$ with a density, the probability of
divergence is therefore at least $\mu(S)$, where $S$ is the region.

\paragraph{The analogue of the vertical line.}
As the output weights diverge, the prediction at each training input
$x_i$ converges to the least-squares value $\hat y_i$ above.
Can the network do better? The reciprocals $1/a_j$ tend to zero,
just as the reciprocal slope does at the vertical line. With the
products $a_jv_j$ and the shared affine function fixed at their limits,
moving the reciprocals slightly past zero gives a strictly smaller loss
(Section~\ref{sec:framing-chart}).

\paragraph{Remedy via compactification.}
\citet{jeffreys2021quiver,jeffreys2023uniform} show how to define
regression losses on compactified spaces of framed networks.
A \emph{quiver} is a directed graph. A \emph{framing} maps a fixed
external space into the state space at a vertex. We require the framing
vectors and their images along directed paths to span each state space.
Identifying these networks under internal changes of basis gives the
framed quiver moduli space. Euclidean weights give one chart.
The original regression loss extends locally across the limit in the
reciprocal chart. For reconstruction on trees the loss is smooth on
the whole compact space. Proposition~\ref{prop:tree-divergence}(ii)
gives an open set of initial conditions from which Euclidean flow
diverges and compact gradient flow crosses the chart boundary in finite time.

\paragraph{What converges under SGD?}
On a compact manifold, gradient flow converges to a critical point
if the loss function is \emph{Morse}, meaning its Hessian is nonsingular
at each critical point. Our \ConvThm{} (Theorem~\ref{thm:compact-sgd})
extends this guarantee to SGD under the stated assumptions
(Corollary~\ref{cor:morse-sgd}). Even without the Morse condition,
the loss converges and the gradient norm tends to zero almost surely.
Isolated critical points suffice for almost sure convergence to one
of them. We implement the same intrinsic SGD step (Section~\ref{sec:algorithms})
in local coordinates and on normalized frames, matrices with orthonormal rows.
With one row
per vertex these form a product of spheres. We also compare ordinary
Euclidean SGD with and without chart switching.

\paragraph{Can we intervene early?}
In a synthetic experiment we learn a plane spanned by $(0,1,0,0)$
and $(1,0,z,0)$. We test whether the expected update points away
from $z=0$ while the gradient on the space
of planes remains large. Proposition~\ref{prop:outward-confidence}
bounds the probability of a false declaration across repeated tests.
All 16 runs from $z=-1$, where SGD diverges almost surely, triggered
a warning at update 20. None of the 16 control runs from $z=+1$
triggered a warning. Switching to orthonormal frames at the warning
reduced median final loss from $1.3943$ to $0.6329$, close to the minimum $0.6320$
(Figure~\ref{fig:grassmann-warning}).

\paragraph{Two continuations of one trained network.}
We train two layers to reconstruct four features from a frozen language
model on BoolQ (Section~\ref{sec:boolq-reconstruction}). After 20,000
steps, 14 of 16 runs showed less than $0.06\%$ difference in held-out
mean squared error between fixed-chart SGD and SGD in the path metric
of Section~\ref{sec:smooth-predictor}. We selected run 16, where the
path metric reduced this error by $14.68\%$.
For the second-layer framing $(b_1,b_2)$ of this fixed-chart checkpoint, Euclidean
gradient flow drives $b_1/b_2$ to $-\infty$, while compact gradient flow
carries $b_2/b_1$ through zero (Corollary~\ref{cor:boolq-flow}).
Restarting SGD from this checkpoint, both the path metric and ordinary
Euclidean chart switching reduced held-out error by $14.06\%$ at
100,000 total steps relative to continued fixed-chart SGD
(Table~\ref{tab:boolq-reconstruction}).

\paragraph{Does the advantage persist at larger scale?}
We compress 128 features to 64 by pairing consecutive principal directions.
In the resulting charts, Euclidean gradient flow diverges from almost
every initial matrix in $\R^{64\times64}$.
Even when we draw just one line per pair, the probability of divergence
exceeds $99.98\%$ for both orientations of the exact axes
(Proposition~\ref{prop:gr64-angles}). A separate loss bound certifies
divergence of gradient flow restarted from each of 96 saved matrices
in exact principal coordinates (Corollary~\ref{cor:gr64}).
Intrinsic SGD reduced test error relative to fixed-chart SGD in all 24
trials even when the optimum had finite coordinates (Table~\ref{tab:gr64}).

For next-byte prediction, compact SGD lowered test loss relative to
fixed-chart SGD in all 48 comparisons across six frozen predictors.
Test accuracy rose by $1.25$ percentage points on Tiny Shakespeare and
$0.64$ on WikiText-2. These objectives admit regions of guaranteed
divergence under Euclidean gradient flow
(Proposition~\ref{prop:language-boundary}). On the other hand, in these
experiments the recorded iterates lay outside the verified regions,
so their eventual behavior remains open.

\section{Related work}

\paragraph{Why weights diverge.}
In separable classification the weights can diverge as their directions
converge \citep{soudry2018}. Extensions address partially separable data
\citep{ji2019} and homogeneous networks \citep{lyu2020,ji2020}.
\citet[Theorem~4.2]{petersen2021} exhibit functions converging uniformly
to zero for which all representing weight sequences diverge.
For polynomial targets of degree at least two and certain nonpolynomial
analytic activations, \citet[Corollary~3.6]{kranz2025} prove divergence of
gradient flow given sufficiently large networks, sufficiently many generic
inputs and low initial loss. The loss tends to zero, although no finite
weights attain it.

\paragraph{Two mechanisms in regression.}
\citet[Section~4, Eqs.~(3)--(4)]{martinelli2025} study a pair of neurons
whose input weights approach each other while their output weights diverge
with opposite signs. Cancellation produces a central difference quotient
of the activation. If we allow a signed separation $\epsilon$, reversing
its sign simply exchanges the neurons. The extended loss is therefore
even in $\epsilon$ and has zero derivative at $\epsilon=0$.

Part~(ii) of the \DivThm{} applies even to a single hidden neuron.
For generic data in model~\eqref{eq:generic-network}, we exhibit an open
set of initial conditions from which all output weights diverge with
the same sign at rate $t^{1/3}$. Each neuron's contribution converges
individually. With $a_jv_j$ and the shared affine function fixed at their
limits, the loss has a nonzero derivative in each reciprocal weight
$1/a_j$ at zero (Section~\ref{sec:framing-chart}). Moving the reciprocals
slightly past zero thus gives a strictly smaller loss at finite weights.

\paragraph{Descent to infinity.}
\citet{liang2022} give regularizers that rule out decreasing paths to
infinity in a class of neural networks. \citet{josz2023} give conditions
excluding spurious local minima at infinity, including boundedness of
subgradient trajectories. For constant and vanishing steps, respectively,
\citet{lee2016} and \citet{panageas2019} study avoidance of critical points
with a negative Hessian eigenvalue. Part~(iii) of the \DivThm{} combines
this local instability with a global argument to prove almost sure
divergence in the stated regions.

\paragraph{Geometry of the update.}
A metric specifies which direction is steepest \citep{amari1998}.
A singular parameterization can restrict the directions available to
first order \citep{trager2020,levin2025}. Chart changes are used in
flow continuation and system identification \citep{ledoux2009,usevich2014}.
Optimization over subspaces and orthonormal frames has a well-developed
theory \citep{edelman1998,absil2008,boumal2023}. For SGD on the Stiefel
manifold of orthonormal frames, \citet[Theorem~3.9]{jiang2017} state an
$O(T^{-1/2})$ bound on the expected squared gradient norm at a uniformly
sampled iterate. Equation~\eqref{eq:finite-time-bound} gives the same rate
on compact manifolds for steps proportional to $T^{-1/2}$.
\citet{wang2022} treat nonsmooth objectives on the Stiefel manifold, and
\citet{he2025} analyze stochastic optimization on compact submanifolds.
For almost sure convergence in the \ConvThm{} we follow
\citet[Theorem~2]{bonnabel2013}.
Other convergence results use inequalities relating gradient norms to
loss differences \citep{absil2005,dereich2024}.

\paragraph{Framed networks.}
Framed quiver moduli spaces arise in representation theory.
For quivers without directed cycles, their topology can be studied
by expressing them as towers of Grassmann bundles, as in
\citet[Theorems~4.10 and~5.2]{reineke2008framed} and
\citet[Theorem~3.3]{craw2011}.
Ordinary quiver maps are linear.
\citet[Sections~4.2 and~4.3.2]{jeffreys2021quiver} show how to incorporate
nonlinear activations so that evaluation and gradient descent are
well defined on framed quiver moduli. Their construction uses framings
and metrics derived from directed paths. Their sequel
\citep{jeffreys2023uniform} relates the spherical, Euclidean and hyperbolic
geometries of framed quiver moduli.
\citet[Section~7]{armenta2022} use input and output framings
to relate data-dependent representations to nonlinear evaluation.
We identify trajectories that diverge even in exact arithmetic and
determine when descent continues across the chart boundary.

\section{Euclidean divergence for generic training data}
\label{sec:divergence}

A trajectory \emph{diverges in norm} if $\|\theta(t)\|\to\infty$ as
$t\to\infty$, and likewise for a sequence as its index tends to infinity.
We call a set \emph{forward invariant} if solutions starting there remain
there throughout their existence. A critical point is a point where the
loss differential vanishes. A property of data is \emph{generic} here if it holds on an open
dense set of full Lebesgue measure. Each dataset in this set has a
neighborhood in the set, every dataset can be approximated by one
in the set, and the complement has measure zero.

Our regression network has a shared scalar affine bottleneck
$u^\top\tilde x$, where $\tilde x=(1,x)$. Its $m$ nonlinear units feed a
linear output. For training data $((x_i,y_i))_{i=1}^N\in(\R^p\times\R)^N$,
the prediction and half sum of squared errors are
\begin{equation}
 f(x)=\sum_{j=1}^m a_j\sigma(v_j u^\top\tilde x),\qquad
 E=\tfrac12\sum_{i=1}^N(f(x_i)-y_i)^2.
 \label{eq:generic-network}
\end{equation}
We train $u\in\R^{p+1}$ and $a,v\in\R^m$ jointly. We write $X$ for the matrix with rows
$\tilde x_i^\top$ and $\hat y$ for the orthogonal projection of $y$ onto
its column space, the affine least-squares fit.

To prove divergence from every initial condition in a region we exclude
critical points. To prove it from almost every initial condition we can
allow isolated critical points with a direction of negative curvature.
For regression we apply (i) to the closure of each trajectory from an
open set and determine the growth of every output weight.
\begin{theorem}[Divergence Theorem]
\label{thm:divergence}
\leavevmode
\begin{enumerate}[label=\textup{(\roman*)},beginpenalty=10000]
\item Let $L\in C^2(\R^d)$ be bounded below on a nonempty closed
forward-invariant set $S$ containing no critical point. Every solution of
$\dot\theta=-\nabla L(\theta)$ starting in $S$ exists for every $t\ge0$ and
diverges in norm.
\item Let $p,m\geq1$, $N\geq p+2$, and $\sigma\in C^3(\R)$ with
$\sigma(0)=0$ and $b=\sigma'(0)\ne0$, $\sigma''(0)\ne0$.
For generic data, $X$ has full column rank and
\begin{equation}
 \Gamma=\frac{\sigma''(0)}{b^2}\sum_{i=1}^N(\hat y_i-y_i)\hat y_i^2\ne0.
 \label{eq:residual-test}
\end{equation}
Whenever $X$ has full column rank and $\Gamma\ne0$, there is a nonempty
open forward-invariant set $V_m$ from which Euclidean gradient flow for
\eqref{eq:generic-network} satisfies, for every $j$,
\begin{equation}
 a_j(t)\sim\operatorname{sign}(\Gamma)
 \left(\frac{3|\Gamma|t}{2m^2}\right)^{1/3},\quad v_j(t)\to0,\quad
 a_j(t)v_j(t)\to T_*/m
 \label{eq:generic-rate}
\end{equation}
for some $T_*>0$ depending on the initial condition. The training
predictions tend to $\hat y$, and the limiting loss strictly exceeds
the loss at some finite weight vector. For $m\ge2$ and any
$\varepsilon>0$, we can choose a point in $V_m$ with $|a_j|<\varepsilon$
simultaneously for any prescribed $m-1$ indices.
\item\label{part:divergence-iii} Retain the assumptions of (i) except that
$S$ may contain critical points. Assume each is isolated in $S$ and
its Hessian has a negative eigenvalue. Every trajectory from $S$ exists
for all positive time. Outside a set of initial conditions of Lebesgue
measure zero in $S$, the trajectories diverge in norm. For an initialization
law $\mu$ with a density on $\R^d$,
\[
 \mathbb P_\mu(\text{divergence in norm})\ge \mu(S).
\]
\end{enumerate}
The conclusions of (i) and (iii) also hold for full-batch descent
$\theta_{k+1}=\theta_k-\eta_k\nabla L(\theta_k)$, replacing flow invariance
by invariance under each step. Here we assume $\|\nabla^2L\|_{\rm op}\le M$
on $\R^d$ for some $M>0$ and any prescribed schedule with
$0<\eta_k\le\bar\eta<1/M$ and $\sum_k\eta_k=\infty$.
The exceptional set in (iii) may depend on the schedule.
\end{theorem}

\begin{proof}
\emph{Finite accumulation points in (i) and (iii).}
Along the flow, $\dot L=-\|\dot\theta\|^2$, so the squared speed is
integrable. At any finite maximal time Cauchy--Schwarz would give a
limit in the closed set $S$, allowing the solution to extend.
For descent, Taylor's inequality gives
$L(\theta_k)-L(\theta_{k+1})\ge\eta_k\|\nabla L(\theta_k)\|^2/2$.
We interpolate the iterates linearly over intervals of length $\eta_k$.
Again $\int_0^\infty\|\dot\theta\|^2\,dt<\infty$, and bounded step sizes
imply $\|\theta_{k+1}-\theta_k\|\to0$.

In either case $\dot\theta(t)=-\nabla L(\bar\theta(t))$ almost everywhere,
where $\bar\theta(t)\in S$ is the flow point or the preceding iterate and
$\|\bar\theta(t)-\theta(t)\|\to0$. Every finite accumulation point lies
in $S$ and is critical. Indeed, near a noncritical point the speed is
eventually bounded below by some $c>0$ whenever the curve is in a small
ball about that point. It cannot stay there forever, and each passage from
the concentric half-ball to the boundary contributes at least $c$ times
the distance traveled to the squared-speed integral. This proves (i).
If a trajectory accumulates at an isolated critical point in $S$ without
converging to it, it crosses some small closed annulus around it infinitely often.
By isolation and compactness the gradient on $S$ is bounded away from
zero in a slightly larger annulus. The same argument excludes these
crossings. Thus failure of divergence in (iii) implies convergence to
a critical point.

\emph{Exceptional initial conditions in (iii).}
Center coordinates at such a critical point and write
$-\nabla L(x)=Ax+g(x)$ with $A=-\nabla^2 L(0)$. Let $U$ be the span of
the eigenvectors of $A$ with positive eigenvalues and $\alpha>0$ the
smallest positive eigenvalue. Since $Dg(0)=0$, in a small ball $g$ has
Lipschitz constant at most $\alpha/4$. Write $(u,v)\in U\oplus U^\perp$
for the difference of two solutions staying in this ball. When
$\|u\|\ge\|v\|$, the flow satisfies
\[
 \tfrac12(\|u\|^2-\|v\|^2)'
 \ge\alpha\|u\|^2-\tfrac\alpha4(\|u\|^2+\|v\|^2)
 \ge\tfrac\alpha2\|u\|^2.
\]
For distinct trajectories the difference of squared norms becomes
strictly positive in this cone and then grows at least exponentially,
contradicting boundedness. For a step of size $\eta$, $I+\eta A$
has operator norm at most one on $U^\perp$. In the cone the nonlinear
term in each component has norm at most $\eta\alpha\sqrt{2}\|u\|/4$.
Thus $\|u^+\|\ge(1+\eta\alpha/2)\|u\|\ge\|v^+\|$ in the cone,
where $+$ denotes the next iterate. The product diverges since
$\log(1+\eta\alpha/2)\ge\eta\alpha/(2+\bar\eta\alpha)$.

Thus any two distinct points staying in the ball forever have
$\|u\|<\|v\|$ for their difference. They lie on a $1$-Lipschitz graph
over a subset of $U^\perp$. The graph has Lebesgue measure
zero since $\dim U>0$. This holds from any starting time. The flow maps
at fixed times and finite compositions of steps have $C^1$ local inverses
by smooth dependence for the flow and invertibility of $I-\eta\nabla^2L$
for the steps. Hence preimages of null sets are null, by a countable cover
of inverse neighborhoods. A converging trajectory stays in such a ball
after some integer time or step. The isolated critical points form a
countable set, so the union of all exceptions is null. This proves (iii).

\emph{Genericity in (ii).}
When $X$ has full column rank, we have $\hat y=bX\beta_*$ with
$\beta_*=(X^\top X)^{-1}X^\top y/b$. Multiplying $\Gamma$ by
$\det(X^\top X)^3$ clears the denominators and gives a polynomial
in the inputs and targets. To see that it is nonzero, let $\ell$ be
the first feature column of $X$ and $\ell^{\odot2}$ its entrywise
square. Inputs $0,e_1,\ldots,e_p,2e_1$ and arbitrary remaining
inputs give $[X,\ell^{\odot2}]$ full column rank, since $0,1,4$
at $0,e_1,2e_1$ cannot be affine. For
$y=\ell-(I-P_X)\ell^{\odot2}$, with $P_X$ the projector onto the column
space of $X$, we obtain $\hat y=\ell$. The sum in \eqref{eq:residual-test}
is then $\|(I-P_X)\ell^{\odot2}\|^2>0$. The union of the zero sets of
the two nonzero polynomials, the determinant and the cleared numerator,
is closed, has measure zero and has empty interior. Both inputs and
targets vary here. For a single binary feature taking both values,
$\hat y^{\odot2}$ belongs to the column space of $X$, so $\Gamma=0$
for every target.

\emph{An invariant region.}
Let $r_*=\hat y-y$ and $E_*=\|r_*\|^2/2$. With
$\epsilon=\operatorname{sign}\Gamma$, we make the orthogonal change
$(a_j,v_j)=\epsilon(w_j,z_j)$. We apply $\sigma$ entrywise and define
\[
 \phi_u(z)=\epsilon\sigma(\epsilon zXu),\qquad
 R=\sum_j w_j\phi_u(z_j)-y,\qquad H_R(z)=\langle R,\phi_u(z)\rangle,
\]
holding $R,u$ fixed when differentiating $H_R$.
Then $H_{r_*}(0)=H'_{r_*}(0)=0$ by $X^\top r_*=0$, and
$H''_{r_*}(0)=\epsilon\sigma''(0)\langle r_*,(Xu)^{\odot2}\rangle$
equals $\lambda^2|\Gamma|>0$ at $u=\lambda\beta_*$ for $\lambda>0$. For $1\leq\|u\|\leq2$
with direction in the closure of a small open spherical cap $K$ about
$\beta_*/\|\beta_*\|$,
we thus have $H_R''(z)\geq2c>0$ uniformly for $|z|\leq d$ and $R$
close to $r_*$. We choose the closed cap inside the open hemisphere
centered at $\beta_*/\|\beta_*\|$ and take $0<d<1$. These choices
are independent of $m$.

Write $z=(z_1,\ldots,z_m)$, $I=\|u\|^2-\|z\|^2$ and $T=\sum_j w_jz_j$.
For $\delta>0$ independent of $m$, we define $V_m$ by
\begin{equation}
 1<I<2,\quad u/\|u\|\in K,\quad \|z\|<d,\quad
 w_j>|z_j|\ \text{for all }j,\quad E<E_*+\delta/\sqrt m .
 \label{eq:regression-region}
\end{equation}
On its closure we have $1\le\|u\|\le2$. Expanding about $r_*$
and using $X^\top r_*=0$ gives
\begin{equation}
 E-E_*=\tfrac12\|R-r_*\|^2+\sum_j w_jH_{r_*}(z_j)
 \geq \tfrac12\|R-r_*\|^2+c\sum_j w_jz_j^2 .
 \label{eq:regression-gap}
\end{equation}
Since $\sum_j w_jz_j^2\ge\sum_j|z_j|^3\ge\|z\|^3/\sqrt m$,
choosing $\delta<cd^3$ forces $\|z\|<d$ even on the closure. A sufficiently
small $\delta>0$ also ensures the lower bound on $H_R''$. Taylor expansion gives
$R+y=bX(Tu)+O(\sum_j w_jz_j^2)$, so $\|bX(Tu-\beta_*)\|\le
\sqrt{2\delta}+C\delta/c$. By full rank $Tu=\beta_*+O(\sqrt\delta)$
uniformly in $m$. For small $\delta$ the hemisphere condition then forces
$T>0$ bounded away from zero and $u/\|u\|$ strictly inside $K$. Finally $I$ is conserved since
$\langle u,\partial_u E\rangle=\sum_j z_j\partial_{z_j}E$.
The equations $\dot w_j=-H_R(z_j)$ and $\dot z_j=-w_jH_R'(z_j)$ give
\begin{equation}
 \tfrac12(w_j^2-z_j^2)'=w_j[z_jH_R'(z_j)-H_R(z_j)]
 \geq c w_jz_j^2
 \label{eq:unit-growth}
\end{equation}
by integrating $sH_R''(s)$ from zero to $z_j$. Thus $w_j^2-z_j^2$
never falls below its positive initial value. Together with loss
descent this precludes a first exit from $V_m$. On the closure of
each trajectory we have
$w_j\ge\sqrt{w_j(0)^2-z_j(0)^2}>0$. This closure is forward invariant
by continuous dependence. At a critical point in it,
\eqref{eq:unit-growth} would force every $z_j=0$, contradicting
$T>0$. Part (i) gives divergence in norm.

To construct initial conditions we take $u$ a positive multiple of $\beta_*$ with
$\|u\|^2=3/2$, $w_1=W$ and $z_1=\|\beta_*\|/(W\|u\|)$. For $j>1$ we set
$z_j=0$ and choose any $w_j>0$. As $W\to\infty$, $E\to E_*$, so all
constraints hold for large finite $W$. Permuting the units gives the
claimed freedom in the remaining output weights.

\emph{Prediction limit.}
The full weight vector $\theta(t)$ has norm $o(\sqrt t)$ by Cauchy--Schwarz on
arbitrarily late tails of its finite energy integral. Indeed, for $t>s$,
$\|\theta(t)-\theta(s)\|\le\sqrt{t-s}\,(\int_s^\infty\|\dot\theta\|^2)^{1/2}$.
The claim follows on dividing by $\sqrt t$ and taking first $t\to\infty$
and then $s\to\infty$.
Integrating \eqref{eq:unit-growth} gives
$\int_0^t\sum_j w_jz_j^2=o(t)$. By finite energy, the time average of
$\sum_j w_jz_j^2+\|\nabla E\|^2$ tends to zero, so the integrand tends
to zero along a sequence of times tending to infinity. On this sequence
$\partial_u E=bT X^\top R+o(1)$ gives $X^\top R\to0$. Since
$R-r_*=bX(Tu-\beta_*)+o(1)$ and $X^\top r_*=0$, we obtain $R\to r_*$. By monotonicity $E\to E_*$,
so \eqref{eq:regression-gap} gives $R\to r_*$, $z_j\to0$ and
$Tu\to\beta_*$ along the full trajectory. Conservation of $I$ implies
$T\to T_*=\|\beta_*\|/\sqrt I>0$ and $u\to u_*=\beta_*/T_*$.

\emph{Individual rates.}
Let $h_j=(w_j^2-z_j^2)^{1/2}$, $g=H_R'(0)$ and
$\kappa=\epsilon\sigma''(0)\langle r_*,(Xu_*)^{\odot2}\rangle
=|\Gamma|/T_*^2>0$.
Since $z_j\to0$ and $h_j\ge h_j(0)>0$, we have $w_j/h_j\to1$.
Then \eqref{eq:unit-growth} and the equation for $\dot z_j$ give
\[
 \dot h_j=(\kappa/2+o(1))z_j^2,\qquad
 C_j z_j=-g-\dot z_j/w_j,\qquad
 C_j=\int_0^1 H_R''(\tau z_j)\,d\tau\to\kappa .
\]
At least one $h_j$ is unbounded, so some $z_j$ is not square integrable.
Each $w_j$ has a positive lower bound along the trajectory, so
$\dot z_j/w_j$ is square integrable and $\int_0^\infty g^2=\infty$.
Writing $G(t)=\int_0^t g^2$, squaring the second identity and applying
Cauchy--Schwarz gives $\int_0^t C_j^2z_j^2=G(t)+O(\sqrt{G(t)}+1)$.
Since $C_j\to\kappa$, we have $\int_0^t z_j^2\sim G(t)/\kappa^2$ and
hence $h_j(t)\sim G(t)/(2\kappa)$ for every $j$.

We take $W=w_1$, so $w_j/W\to1$, and define $Y_j=W^2 z_j/w_j$.
Since $\dot w_j=-H_R(z_j)$ is bounded, differentiation gives
$\dot Y_j=-W^2g+(-C_jw_j+2\dot W/W-\dot w_j/w_j)Y_j
=-W^2g-(\kappa+o(1))WY_j$.
For $D=\max_jY_j-\min_jY_j$, boundedness of
$T=\sum_j(w_j/W)^2Y_j$ gives $|Y_j|\leq D+O(1)$.
Subtracting extremal derivatives yields
$\dot D\leq W[-\kappa D+o(1)(1+D)]$ almost everywhere.
For any $\eta>0$, eventually $\dot D\leq-\kappa WD/2$ whenever
$D\geq\eta$. Since $\int_0^\infty W=\infty$ and $D$ is locally Lipschitz,
$D\to0$. Each $Y_j$ therefore tends to the limit of
$T/\sum_i(w_i/W)^2$, namely $T_*/m$. Thus $w_jz_j\to T_*/m$ and
$(h_j^3)'\to3\kappa T_*^2/(2m^2)$, proving \eqref{eq:generic-rate}.
Finally $u=u_*$, $v_j=sT_*/m$, $a_j=1/s$ give $v_jXu=sX\beta_*/m$.
The predictions extend at $s=0$ to $\hat y$ with loss derivative
$\Gamma/(2m)\ne0$.
This derivative varies the same $s$ in all $m$ terms. Taking $s$ small
with sign opposite to $\Gamma$ gives strictly lower loss.
\end{proof}

\paragraph{Enlarging the region.}
If $L\in C^2(\R^d)$ is bounded below with nonsingular Hessian at every
critical point, we can apply part (iii) to the closure of each connected
component of $\{L<c\}$ without a local minimum. This closure is invariant
under the flow by descent and continuity. Each boundary point has value $c$ and nearby
points of strictly smaller loss, so the closure contains no local minimum.
Its critical points are isolated with a negative Hessian eigenvalue.
Taking all rational $c$ gives a countable family since each open component
contains a rational point. Almost every initial condition in their union
leads to divergence.

\paragraph{Probability under Gaussian initialization.}
Fix data and an activation as in part (ii) with $X$ of full column rank
and $\Gamma\ne0$. Every initialization law with \emph{full support},
meaning that every nonempty open set has positive probability, gives
positive probability to $V_m$. We can quantify this as the width grows.
Write $\mathbb P(V_m)$ for the probability of initialization in
\eqref{eq:regression-region} and $\Phi$ for the standard normal
distribution function.

\begin{proposition}[Gaussian initialization and width]
\label{prop:regression-probability}
Let $u$ have a fixed Gaussian law with positive definite covariance,
independent of the mutually independent centered Gaussian weights
$a_j,v_j$. If these scalar weights have common variance $s_m^2$ with
$0<c_0\le m s_m^2\le C_0<\infty$, there is a constant $C>0$ depending
only on the fixed data, activation, choice of region, law of $u$ and
$c_0,C_0$ such that, for all sufficiently large $m$,
\[
 e^{-Cm}\le\mathbb P(V_m)\le 4^{-m},\qquad
 \mathbb P(\min_j w_j>1)=\Phi(-1/s_m)^m\le e^{-m^2/(2C_0)} .
\]
If instead $a_j\sim\mathcal N(0,1/m)$ and $v_j\sim\mathcal N(0,1)$, then
$\log\mathbb P(V_m)=-\tfrac12m\log m+O(m)$.
\end{proposition}

Appendix~\ref{app:regression-probability} proves these bounds and gives
a lower bound for any fixed width. Under the first variance assumption
the probability of $V_m$ eventually exceeds that of any region
requiring every signed output weight $w_j=\operatorname{sign}(\Gamma)a_j$
to exceed one. At $s_m^2=1/m$ and $m=4$, the event $\min_j w_j>1$ has probability
about $2.68\times10^{-7}$. Only the lower bounds for $V_m$ transfer
to the probability of divergence, since other initial conditions may
also lead to divergence.

If the bias in $u$ is initialized at zero and all remaining weights have
a joint nonsingular Gaussian law, $V_m$ has positive probability exactly when
it intersects the zero-bias hyperplane.
For the sigmoid linear unit (SiLU), $\sigma(t)=t/(1+e^{-t})$ and
$b=\sigma''(0)=1/2$. For inputs $(-1,0,1)$ and targets $(-2,2,0)$,
the fitted values equal the inputs. The residuals $(1,-2,1)$ give
$\Gamma=4$, and $\beta_*=(0,2)^\top$. Thus the construction with $u$
parallel to $\beta_*$ lies on that hyperplane at every width.

Appendix~\ref{app:generic-extensions} gives two additional settings
with generic divergence, including deep networks with a fixed reference.

\section{Geometric forms and examples of parameter divergence}
\label{sec:divergence-types}
\label{sec:divergence-examples}

The vertical line in Figure~\ref{fig:mechanism} admits further descent.
How does this differ from divergence towards a minimizer?

\subsection{One-sided divergence in projection learning}
\label{sec:one-sided}

\begin{proposition}[A divergent interval for flow and gradient descent]
\label{prop:projection-divergence}
Let $L(z)$ be the mean squared distance from centered planar data
$x_1,\ldots,x_N$ to the line $[1:z]$. Suppose the covariance
$C=N^{-1}\sum_i x_ix_i^\top=\left(\begin{smallmatrix}a&b\\b&c\end{smallmatrix}\right)$
satisfies $\delta=c-a>0$ and $b>0$. The loss and the divergence
threshold for gradient flow are
\begin{equation}
 L(z)=\frac{c-2bz+az^2}{1+z^2},\qquad
 z_-=-\frac{2b}{\delta+\sqrt{\delta^2+4b^2}}\in(-1,0).
 \label{eq:projection-loss}
\end{equation}
If $z_0<z_-$, Euclidean gradient flow satisfies
\begin{equation}
 z(t)\to-\infty,\qquad
 z(t)\sim-(6bt)^{1/3},\qquad L(z(t))\to a.
 \label{eq:divergence-rate}
\end{equation}
For $z_{k+1}=z_k-\eta_kL'(z_k)$ with $0<\eta_k<\infty$ and
$\sum_k\eta_k=\infty$, the same initial conditions give $z_k\to-\infty$.
\end{proposition}

\begin{proof}
Differentiation gives $-L'(z)=2[\delta z+b(1-z^2)]/(1+z^2)^2<0$
for $z<z_-$. The set $(-\infty,z_0]$
satisfies part~(i) of the \DivThm{}. Writing $w=-z$ gives
$w^2\dot w\to2b$, so $w^3/t\to6b$.
For $z<z_-$, each descent step with positive step size decreases $z$. If the iterates had a
finite limit $\bar z\le z_0$, continuity would bound
$L'(z_k)$ below by a positive constant for all sufficiently large
$k$, contradicting $\sum_k\eta_k=\infty$.
\end{proof}

\paragraph{A noncritical limit in the compact model space.}
The real projective line $\mathbb{RP}^1$ is the compact space of
lines through the origin in $\R^2$. In $u=1/z$ the missing line
$[0:1]$ has $u=0$, and the loss
$F(u)=(a-2bu+cu^2)/(1+u^2)$ has derivative $-2b$ there.
The Euclidean metric $dz^2=u^{-4}du^2$ gives $\dot u=-u^4F'(u)$.
Unit vectors induce the smooth metric
\begin{equation}
 ds^2=\frac{dz^2}{(1+z^2)^2}
     =\frac{du^2}{(1+u^2)^2}.
 \label{eq:projective-metric}
\end{equation}
For $z_0<z_-$, let $u_0=1/z_0$. The gradient flow for this metric satisfies
$\dot u=2(b-\delta u-bu^2)>0$ on $[u_0,0]$.
The velocity has positive minimum there, so the flow crosses zero in
finite time. The only critical lines are the eigenlines of $C$. Strict
descent gives convergence to the principal eigenline
$z_+=(\delta+\sqrt{\delta^2+4b^2})/(2b)$, with loss
$\lambda_{\min}(C)<a$.
At the Euclidean limit, $\|\grad L\|\to2b$ in the projective metric
but $|L'(z)|\to0$. For the orthogonal projectors $P_z,P_\infty$ onto $[1:z]$
and $[0:1]$ we have $\|P_z-P_\infty\|_2=1/\sqrt{1+z^2}$ in operator norm.

\begin{proposition}[Probability of divergence for a random line]
\label{prop:line-probability}
Under the assumptions of Proposition~\ref{prop:projection-divergence},
let $p_{\mathrm{div}}$ be the probability that the slope diverges
under Euclidean gradient flow in the initial chart.
For $z_0\sim\mathcal N(0,s^2)$ with $s>0$,
\[
 p_{\mathrm{div}}=\Phi(z_-/s)>\Phi(-1/s).
\]
The lower bound is sharp at each fixed $s$. If instead the initial
line is uniform in angle modulo $\pi$ and we fix the component of
larger initial magnitude as the denominator throughout training, then
\begin{equation}
 p_{\mathrm{div}}=(\arctan z_-+\pi/4)/\pi .
 \label{eq:divergence-probability}
\end{equation}
For the four points in Figure~\ref{fig:mechanism}, the probability
under the Gaussian law that SGD diverges for \emph{every} sequence of
nonempty minibatches and positive finite steps of infinite sum is
$\Phi(-1/(2s))$.
\end{proposition}

For a standard normal initial slope, the sharp lower bound for flow
rounds to $15.87\%$. The four points give $z_-=(11-\sqrt{221})/10$,
hence $34.95\%$ for flow and $30.85\%$ for the guarantee over all
minibatch sequences and step schedules. The latter probability refers
to the initial slope alone. The following result identifies the
interval responsible for this guarantee.

\begin{corollary}[SGD divergence for every minibatch sequence]
\label{cor:stochastic-divergence}
Suppose the data distribution is uniform on $\pm(1,2),\pm(1,3)$ and
$z_0<-1/2$. Then Euclidean SGD satisfies $z_k\to-\infty$ for every
sequence of nonempty minibatches and positive finite step sizes with
divergent sum. The population loss tends to $1$, above
the attainable minimum $(15-\sqrt{221})/4$. Each minibatch gradient is
the average of the sample gradients, with repetitions allowed.
\end{corollary}

\paragraph{Interacting lines.}
With several slopes, a single divergent coordinate suffices for
divergence in norm. Write $z_j=\tan\theta_j$ for $r$ lines, where
each angle is defined modulo $\pi$. The losses may couple the lines.

\begin{proposition}[SGD on interacting lines]
\label{prop:coupled-probability}
Let $F=n^{-1}\sum_{i=1}^n F_i$ with $C^2$ sample losses on the product
of $r$ projective lines. Take $\theta_j(0)\in(-\pi/2,\pi/2)$.
For each $j$, suppose that some $c_j,d_j>0$ satisfy
\[
 \partial_{\theta_j}F_i(\theta)\ge c_j\qquad
 \text{whenever }-\pi/2<\theta_j\le-\arctan d_j,
\]
for every sample and all other angles. Each $z_j(0)\le-d_j$ forces
$z_j\to-\infty$ under Euclidean gradient flow and under every SGD
schedule in Corollary~\ref{cor:stochastic-divergence}.
For independent $z_j(0)\sim\mathcal N(0,s_j^2)$, $s_j>0$, the
probability of divergence in norm is therefore at least
\[
 1-\prod_{j=1}^r\Phi(d_j/s_j).
\]
Gradient flow for $\sum_j d\theta_j^2$ crosses each such missing line in finite time.
\end{proposition}

For example, take $r=8$, $h_{ij}\in\{2,3\}$, $\theta_9=\theta_1$ and
\[
 F_i(\theta)=\sum_{j=1}^8(h_{ij}\cos\theta_j-\sin\theta_j)^2
       +\frac1{20}\sum_{j=1}^8\sin^2(\theta_j-\theta_{j+1}).
\]
We may take $d_j=.52$ and $c_j=.05$, so independent standard normal
slopes give a lower bound of $1-\Phi(.52)^8\approx94.34\%$.
Appendix~\ref{app:line-probability} proves the probability bounds
and the corollary.

\subsection{Alternation, winding and a finite-time pole}

\paragraph{Alternation in the reciprocal coordinate.}
For the observations $\pm(0,1)$, the minimizing line is vertical.
In $u$ the loss is $u^2/(1+u^2)$ and the gradient for
\eqref{eq:projective-metric} has component $2u$.
Adding $-\eta$ times this component to $u$ gives
$u_k=(1-2\eta)^ku_0$. For $1/2<\eta<1$ and $u_0\ne0$ the
loss decreases to zero, yet $z_k=1/u_k$ alternates in sign and
diverges in magnitude. For example, $u_0=1/4$ and $\eta=3/4$
give $4,-8,16,-32,\ldots$ in $z$. The sign changes come from the
discrete step in $u$. The growth of $|z_k|$ comes from the choice of
coordinates for the minimizing line.

\paragraph{Infinite winding under Euclidean gradient flow.}
Even a continuous trajectory can turn infinitely often.
We identify the complex plane with $\R^2$ and write $[1:z]=[u:1]$
on the overlap of the two charts of the complex projective line
$\mathbb{CP}^1$, the space of complex lines in $\C^2$.
For $u=re^{i\theta}$ with $0<r<e^{-1}$, we define
\[
 s=\log(1/r),\quad H=e^{-s^2/4},\quad \phi=\log s,\quad
 A=-\frac{Hs^2}{2(1+s^2)},\qquad L=H+A\sin(\theta-\phi).
\]
This constructed loss is positive for $r>0$ and extends smoothly by
zero at $u=0$. Indeed, each Cartesian derivative is bounded by a finite
sum of powers of $r^{-1}$ and $s$ times $H$. Each product tends to zero since
$r^{-1}=e^s$ and $H=e^{-s^2/4}$. A smooth radial cutoff blends it with a positive
constant outside a smaller disk, giving a loss on $\mathbb{CP}^1$.

Choose $r(0)>0$ in the smaller disk and $\theta(0)=\phi(r(0))$.
On $\theta=\phi(r)$ the negative Euclidean gradient in $u$ has polar components
\[
 \dot r=-H'+A\phi'=-H's^2/(1+s^2),\qquad
 \dot\theta=-A/r^2=\phi'\dot r ,
\]
where primes denote radial derivatives. This proves invariance of
the spiral. Inversion gives $|dz|^2=r^{-4}|du|^2$, so Euclidean
gradient flow in $z$ multiplies both components by $r^4$. The radial
velocity on this spiral is continuous and strictly negative for $r>0$,
excluding a positive limiting radius. Uniqueness at $u=0$ excludes
finite arrival. Thus $r\to0$,
$|z|\to\infty$ and the continuous argument of $z$ tends to $-\infty$,
while the represented line approaches a minimizer.

\paragraph{A finite-time pole.}
For the observations $\pm(1,1)$, let $\psi$ denote twice the line
angle. The loss is $1-\sin\psi$ and the metric is $d\psi^2/4$.
From $\psi(0)=5\pi/4$ the flow satisfies $\dot\psi=4\cos\psi$, hence
$\tan((\psi-\pi/2)/2)=e^{-4t}\tan(3\pi/8)$.
At $t_*=\tfrac14\log(1+\sqrt2)$ we have $\psi=\pi$ and $\dot\psi=-4$,
so $z=\tan(\psi/2)\sim 1/[2(t-t_*)]$ as $t\to t_*$.
The model crosses $u=0$ smoothly.
For the Euclidean flow in part~(i) of the \DivThm{}, divergence
occurs only as $t\to\infty$.

\section{Compactification by framing}
\label{sec:quivers}

How can training continue when weights diverge? We first identify the
models omitted by a choice of coordinates. For regression we continue
the original loss near the limiting model. For reconstruction we define
a smooth loss on the entire compact space.

\subsection{Framed representations and their compact quotient}

A \emph{quiver} $Q$ is a directed graph. We assume that $Q$ is finite
and acyclic and work over $\mathbb K=\R$ or $\C$. At vertex $i$
we fix a space $V_i=\mathbb K^{d_i}$
of internal states, $d_i\ge1$, and a space $F_i=\mathbb K^{n_i}$ with
fixed external coordinates. We use the standard inner products.
A representation specifies linear \emph{framings}
$e_i:F_i\to V_i$ and linear maps $A_a:V_{t(a)}\to V_{h(a)}$ along
arrows $a$ from tail $t(a)$ to head $h(a)$. It is \emph{generated} if
at each $i$ the map $\rho_i:\bigoplus_{p:j\to i}F_j\to V_i$ with
one block $A_p e_j$ per directed path is surjective. The sum is finite
by acyclicity. Here $A_p$ composes the maps in path order,
including the identity for the path of length zero. The framed quiver
moduli space $\mathcal M_Q$ identifies generated representations under
changes of internal basis, also called gauge transformations,
\begin{equation}
 e_i\mapsto g_i e_i,\qquad A_a\mapsto g_{h(a)}A_a g_{t(a)}^{-1},
 \qquad g_i\in\operatorname{GL}(V_i).
 \label{eq:quiver-gauge}
\end{equation}
We use the path construction of \citet[Sections~3 and~4.3]{jeffreys2021quiver}
to obtain normalized representatives for training.

The incoming matrix $B_i=[e_i,(A_a)_{h(a)=i}]$ takes the local input
and predecessor states. It has $m_i=n_i+\sum_{h(a)=i}d_{t(a)}$ columns.
A star denotes conjugate transpose, or transpose over $\R$.

\begin{proposition}[Compact normalized representatives]
\label{prop:compact-quiver}
If $m_i\ge d_i$ for every $i$, we have a homeomorphism
\begin{equation}
 \mathcal M_Q\simeq \mathcal S_Q/K_Q,\qquad
 \mathcal S_Q=\prod_i\{B_i\in\mathbb K^{d_i\times m_i}: B_iB_i^*=I_{d_i}\}.
 \label{eq:quiver-product}
\end{equation}
The factors are row Stiefel manifolds, consisting of matrices with
orthonormal rows. The product $K_Q$ of the orthogonal or unitary groups
of the $V_i$ acts freely by \eqref{eq:quiver-gauge}, so only the identity
fixes any given tuple. The quotient gives $\mathcal M_Q$ its compact
smooth manifold structure.
For $\mathbb K=\R$ and all $d_i=1$ the product
of spheres $\prod_i S^{m_i-1}$ is a finite cover of $\mathcal M_Q$.
If any $m_i<d_i$, the moduli space is empty.
\end{proposition}

\begin{proof}
Collecting paths by their last arrow gives
\begin{equation}
 G_i:=\rho_i\rho_i^*
 = e_i e_i^*+\sum_{h(a)=i} A_aG_{t(a)}A_a^* .
 \label{eq:path-gram-recursion}
\end{equation}
Generation makes every $G_i$ positive definite and every $B_i$ surjective,
requiring $m_i\ge d_i$. Since $\rho_i\mapsto g_i\rho_i$, taking
$g_i=G_i^{-1/2}$ gives $G_i'=g_iG_ig_i^*=I$ simultaneously, hence
the transformed incoming matrices have orthonormal rows.
Conversely the row conditions imply $G_i=I$ by induction in an ordering
with all arrows pointing forward. A basis change between normalized
tuples satisfies $g_ig_i^*=I$, so inclusion and smooth normalization
induce inverse maps on the quotients. The action is free since
$g_i\rho_i=\rho_i$ forces $g_i=I$. A free action of a
compact Lie group on a compact smooth manifold gives a compact smooth
quotient, with a covering map for the finite group of vertex signs in
real rank one.
\end{proof}

\subsection{The Euclidean chart and the regression limit}
\label{sec:framing-chart}

If $n_i\ge d_i$ at every vertex, write $e_i=(D_i,E_i)$ with $D_i$ square. When each
\emph{pivot} $D_i$ is invertible, $g_i=D_i^{-1}$ gives the unique
representative with identity pivots, arbitrary remaining entries
$D_i^{-1}E_i$ and weights $D_{h(a)}^{-1}A_aD_{t(a)}$. A column acting
on the constant input $1$ encodes a bias. These representatives are generated, and perturbing
the pivots proves that this chart is dense, as in
\citet[Lemma~4.14]{jeffreys2021quiver} and
\citet[Section~4.3]{jeffreys2023uniform}.

For each pair $(a_j,v_j)$ in \eqref{eq:generic-network}, we use two vertices of dimension one
with framings $(1,a_j)$ and $1$, joined in that order by the arrow $v_j$.
For $a_j\ne0$, changing the first pivot by $g_1=1/a_j$ gives framing
$(s_j,1)$ and arrow $r_j$, where $s_j=1/a_j$ and $r_j=a_jv_j$.
The shared affine parameter $u\in\R^{p+1}$ remains in the original
Euclidean chart and continues to train. For $t=u^\top\tilde x$ and
all $s_j\ne0$, we have
\begin{equation}
 \sum_j\frac{\sigma(s_jr_jt)}{s_j}
   =\sum_j r_jt\int_0^1\sigma'(\lambda s_jr_jt)\,d\lambda .
 \label{eq:regression-extension}
\end{equation}
The right side is $C^2$ across each $s_j=0$. At $s=0$ the training
predictions are $b(\sum_j r_j)Xu$. At the limit in part~(ii) of the \DivThm{},
$r_j=T_*/m$ and $T_*u_*=\beta_*$, where $bX\beta_*=\hat y$.
The prediction derivatives in $u,r$ lie in the column space of $X$,
so the normal equations give $\partial_u E=\partial_r E=0$.
In the reciprocal coordinates we obtain
\[
 \partial_{s_j} E
 =\tfrac12\sigma''(0)\langle\hat y-y,(X\beta_*/m)^{\odot2}\rangle
 =\Gamma/(2m^2)\ne0 .
\]
Summing over $j$ gives the derivative $\Gamma/(2m)$ used in the
proof of the \DivThm{} to find better finite weights.
For any smooth Riemannian metric $g$ (a smoothly varying inner product
on tangent spaces), the gradient is defined by
$g(\grad E,v)=dE[v]$. Since $dE[-\grad E]<0$ at the limit, at least one
$s_j$ component of $-\grad E$ has sign opposite to $\Gamma$ and stays
bounded away from zero nearby. All $s_j$ approach zero with sign $\Gamma$.
Starting sufficiently late on the original trajectory, the new flow
therefore crosses a hypersurface $s_j=0$ before leaving this neighborhood,
since its speed is locally bounded.

This local continuation preserves $E$. To obtain a continuous loss on
the whole compact space, we must modify $E$ on the Euclidean chart.
Indeed, $E$ is unbounded as an output weight varies with a nonzero hidden response.
In the construction of \citet[Section~4.3.2, Eq.~(4.9)]{jeffreys2021quiver},
the Hermitian metrics on the vertex spaces approach the identity at
the chart origin. Hence the difference between the framed and Euclidean
predictions, and thus between the losses on fixed data, tends to zero there.

\subsection{A smooth reconstruction model and its metric}
\label{sec:smooth-predictor}

Jeffreys and Lau define gradient descent for nonlinear predictors on
framed quiver moduli by using fixed external coordinates and metrics
from paths \citep[Section~4]{jeffreys2021quiver}. In particular one
must check invariance under \eqref{eq:quiver-gauge}, since generally
$\tanh(gx)\ne g\tanh(x)$.

Our reconstruction model has two internal lines joined by one arrow.
Their fixed inputs
are $x\in\R^p$ and $h\in\R^q$. The diagram displays the two framings
and the trainable arrow,
\[
 \underset{x}{\R^p}\ \xrightarrow{\ v^\top\ }\ 
 \underset{\text{first vertex}}{\R}\ \xrightarrow{\ a\ }\
 \underset{\text{second vertex}}{\R}\ \xleftarrow{\ b^\top\ }\
 \underset{h}{\R^q},
 \qquad v\ne0,\quad (a,b)\ne0.
\]
Let $P_L,P_W$ project orthogonally onto the lines
$L=\operatorname{span}(v)$ and $W=\operatorname{span}((av,b))\subset L\oplus\R^q$.
Applying $\tanh$ entrywise in the fixed coordinates of $\R^p$, we obtain
the reconstruction in $\R^{p+q}$,
\begin{equation}
 f_{L,W}(x,h)=P_W\bigl(\tanh(P_Lx),h\bigr),\qquad
 (x,h)\in\R^p\times\R^q.
 \label{eq:quiver-predictor}
\end{equation}
Both projectors are invariant under $(v,a,b)\mapsto(\lambda v,\mu a/\lambda,\mu b)$ for
$\lambda\mu\ne0$. Normalization gives the same model on $S^{p-1}\times S^q$,
\begin{equation}
 N(v,a,b)=(v/r,ar/s,b/s),\qquad
 r=\|v\|,\qquad s=(a^2r^2+\|b\|^2)^{1/2}.
 \label{eq:frame-normalization}
\end{equation}
The predictor is smooth on the entire product, including $a=0$.
We can replace $\tanh$ in the external space by any smooth
activation, for example the approximation
$(t+\sqrt{t^2+\varepsilon^2})/2$ to $\max(t,0)$ with error at most
$\varepsilon/2$ per coordinate for $\varepsilon>0$.

The \emph{path metric} measures changes in the row spaces of all $\rho_i$.
On tangent vectors $\dot B$ at a normalized frame it induces the squared
seminorm
\begin{equation}
 \|\dot B\|_{\rm path}^2
 =\sum_i\|\dot\rho_i(I-\rho_i^*\rho_i)\|_F^2,\qquad
 \|D\|_F^2=\tr(DD^*).
 \label{eq:path-metric}
\end{equation}
This expression is $K_Q$-invariant. It vanishes exactly along changes of
basis. Indeed zero length implies $\dot\rho_i=\zeta_i\rho_i$, where
$\zeta_i=\dot\rho_i\rho_i^*$ satisfies $\zeta_i^*=-\zeta_i$ by differentiation of
$G_i=I$. Comparing blocks for paths of length zero and paths ending
in $a$, and using surjectivity of $\rho_{t(a)}$, gives
$\dot e_i=\zeta_i e_i$ and $\dot A_a=\zeta_{h(a)}A_a-A_a\zeta_{t(a)}$,
which is the infinitesimal action in \eqref{eq:quiver-gauge}. The converse follows directly.
Thus \eqref{eq:path-metric} defines a metric on the quotient.

In real rank one let $r_i=B_i^\top$ be the incoming unit vector and $a_b$ the
coefficient of arrow $b$. Orthogonality of $\rho_i$ and $\dot\rho_i$
gives $\|\dot\rho_i\|^2=\|\dot r_i\|^2+
\sum_{h(b)=i}a_b^2\|\dot\rho_{t(b)}\|^2$. Substitution from sinks to sources yields
\begin{equation}
 \|\dot r\|_{\rm path}^2=\sum_i w_i\|\dot r_i\|^2,\qquad
 w_i=1+\sum_{t(b)=i}a_b^2w_{h(b)} .
 \label{eq:path-weights}
\end{equation}
For \eqref{eq:quiver-predictor} the weights are $1+a^2$ and $1$ in normalized coordinates.

\subsection{Divergence and continuation for tree reconstruction}
\label{sec:tree-reconstruction}

We now allow any finite tree directed toward its root. Each vertex $i$
has a one-dimensional real state, an input $x_i\in\R^{p_i}$ with
$p_i\ge1$, and a unit incoming vector $((a_{ij})_{j\to i},b_i)$ with
$b_i\in\R^{p_i}$. We list the child blocks before the local block.
With $P_i=p_i+\sum_{j\to i}P_j$, the unit path vector $q_i=\rho_i^\top$
and reconstruction $z_i$ in $\R^{P_i}$ satisfy
\[
 q_i=((a_{ij}q_j)_{j\to i},b_i),\qquad
 z_i=q_iq_i^\top((\tanh z_j)_{j\to i},x_i).
\]
At a leaf $z_i=b_i b_i^\top x_i$, so the two-vertex tree gives
\eqref{eq:quiver-predictor}. Invariance of the projectors
under vertex signs makes the loss $F$ smooth on the entire quotient.
For $N$ examples with full inputs $x^{(l)}$ in this block order, we take
$F=c\sum_{l=1}^N\|z_{\rm root}^{(l)}-x^{(l)}\|^2$, where $c>0$ is fixed.
Mean squared error per coordinate uses $c=1/(NP_{\rm root})$.

We set one framing entry at each vertex equal to $1$. We denote the vector
of all free entries by $\theta$ and its root subvector by $v$. The normalized incoming vector at the root is
$r=d(Av,1)$ with $d=(1+\|Av\|^2)^{-1/2}$. By \eqref{eq:path-gram-recursion},
$A$ is diagonal with the child path norms before normalization on arrow
entries and ones on framing entries. Thus $A\succeq I$ is independent of
$v$. The normalized pivot $d$ is positive in this chart, which therefore
omits the \emph{root face} $d=0$. Let
$\mathcal G=(\mathcal G_{\rm free},\mathcal G_d)$ be the root component
of the negative path-metric gradient on the spheres. Its weight in
\eqref{eq:path-weights} is one.

\begin{proposition}[Divergence at a root framing]
\label{prop:tree-divergence}
\textup{(i)} Let $S$ in the Euclidean chart be nonempty, closed and forward invariant for
Euclidean gradient flow, with $d^{-1}\le C(1+\|\theta\|^2)$ on $S$ and
$\mathcal G_d<0$ on the closure $K$ of its normalized lifts. Every such
flow from $S$ diverges in norm, $d\to0$, and every model accumulation
point admits strict descent. Let $w$ be a free root framing entry or its
negative, with $w\ge0$ on $S$. Let $\beta=dw$ and let $\mathcal G_\beta$
be the correspondingly signed component of $\mathcal G$. If $\mathcal G_\beta>0$ on $K\cap\{d=\beta=0\}$,
then $w\to+\infty$.

\textup{(ii)} Suppose the root has $q\ge2$ external coordinates. For
each $N\ge1$, generic tuples of $N$ inputs have the following property
for every choice of framing pivots and every smooth Riemannian metric.
There is a nonempty open set of initial conditions, possibly depending
on the pivots and metric, from which Euclidean
gradient flow diverges in norm. Every accumulation point of the represented
models admits strict descent. From the same initial models, gradient flow
in the given metric crosses the root face in finite time.
\end{proposition}

\begin{proof}
\emph{Fixed data.} Holding the child parameters fixed gives
$D_vr[\delta v]=d(I-rr^\top)(A\delta v,0)$. Since $\mathcal G\perp r$,
we obtain $\dot v=dA^\top\mathcal G_{\rm free}$. Thus
\begin{equation}
 \frac{d}{dt}\|v\|^2=-2d\,\mathcal G_d,\qquad
 \dot w=d\,\mathcal G_\beta .
 \label{eq:root-drift}
\end{equation}
The first derivative is positive, so $S$ contains no critical point.
Since the squared loss is nonnegative, part~(i) of the \DivThm{}
gives divergence in norm. The energy estimate in its proof gives
$\|\theta(t)\|^2=O(1+t)$, hence $\int_0^\infty d(t)\,dt=\infty$.
Since $-\mathcal G_d$ has a positive minimum on $K$, we get
$\|v\|\to\infty$, $d\to0$ and strict descent at every limit. For any
$M>0$, at late times with $w\le M$ we have $0\le\beta\le Md$, so
$\dot w=d\mathcal G_\beta\ge c_Md$ for some $c_M>0$ by compactness.
Since $\int_0^\infty d(t)\,dt=\infty$, $w$ must exceed $M$ and cannot return below it.

\emph{Generic inputs.} We partition the data matrix as $[X,H]$, where $X$
contains the inputs away from the root and $H=[U,h]$ contains the root
inputs, with pivot column $h$. For root path vector $(u,b)$ let $\ell$
collect the inner products of $u$ with the activated child outputs.
It is independent of $H$. Along the unit root vector the target has
coefficient $t=Xu+Hb$ and the reconstruction has coefficient $c'=\ell+Hb$.
The reduction in summed squared error relative to predicting zero is
\begin{equation}
 J=\|t\|^2-\|t-c'\|^2=\|Xu+Hb\|^2-\|Xu-\ell\|^2 .
 \label{eq:root-reduction}
\end{equation}
On $D=\{b_q=0\}$ we write $b=(\gamma,0)$ and $r_0=Xu+U\gamma$.
For fixed $X$, $V(U)=\max_D J$ is convex as a maximum of convex quadratics.
Choosing a nonzero column of $U$ shows $V(U)>0$ when $U\ne0$, hence
$r_0\ne0$ at every maximizer.

For almost every $U$ all maximizers have $\gamma\ne0$. Indeed, if the
slice $\gamma=0$ exists, we can choose a maximizer there using $X$ alone. If that
slice attains $V(U)>0$, so does this choice. Then $Xu\ne0$ and varying
$\gamma$ while scaling the root arrows by $\sqrt{1-\|\gamma\|^2}$
forces $U^\top Xu=0$, since the scale has zero derivative at $\gamma=0$.
This holds only on a proper linear subspace of the possible $U$. By convexity along coordinate
lines and Fubini's theorem all partial derivatives of $V$ exist almost
everywhere. Every maximizing quadratic touches $V$ from below and has
the same derivatives there. Thus $2r_0\gamma^\top$ is common and nonzero,
so all maximizing $r_0$ lie on one line. Setting $b_q=t$ and scaling the
other root entries by $\sqrt{1-t^2}$ gives derivative $2h^\top r_0$ of
$J$ at zero, nonzero simultaneously at all maximizers for almost every
$h$. Thus the differential of $F$ on the full space is nonzero
at every minimum of the restriction to $D$. This condition is
open by compactness and has full measure by Fubini's theorem. The
intersection over the finitely many pivot choices retains both properties.

\emph{Invariant region.} The sphere product is a finite cover, so $D$
descends to a smooth hypersurface in the quotient. We use $D$ for this
hypersurface as well. At every minimizer on $D$, $dF$ vanishes on
the tangent space of $D$ but is nonzero on the full tangent space.
Thus $\grad F$ in the given metric is transverse to $D$.
We write $m=\min_D F$ and let $\Psi_s$ be the local flow of
$\grad F/\|\grad F\|^2$. For $y\in D$, $(y,s)\mapsto\Psi_s(y)$ is
locally invertible near each minimizing pair $(y,0)$ and
$F(\Psi_s(y))=F(y)+s$. For small $\varepsilon>0$ the set
\[
 C=\{\Psi_s(y):y\in D,\ s\ge0,\ F(y)+s\le m+\varepsilon\}
\]
is compact, has interior and contains no critical point. Indeed,
compactness places all defining pairs in the indicated neighborhoods.
Local invertibility puts the boundary in $D\cup\{F=m+\varepsilon\}$.
The chart preimage is closed with interior by density. Euclidean descent
cannot exit through the upper level, and the chart omits $D$.
Part~(i) of the \DivThm{} gives divergence, and every accumulation
point in $C$ admits strict descent. The compact gradient flow retraces
$\Psi_s(y)$ with $\dot s=-\|\grad F\|^2\le-\min_C\|\grad F\|^2<0$,
crossing $D$ in finite time.
\end{proof}

\section{Convergence of SGD on compact model spaces}
\label{sec:compact-sgd}

\paragraph{Gradient flow for Morse functions.}
\label{par:morse-flow}
Let $(M,g)$ be a compact finite-dimensional smooth Riemannian manifold
without boundary. A $C^2$ function $F$ is \emph{Morse} if its Hessian
at each critical point is nonsingular, meaning that its matrix of second
derivatives there is invertible in any local coordinates. If the loss
function $F$ is Morse, every solution of $\dot x=-\grad F(x)$ converges
to one critical point. Indeed, the inverse function theorem isolates
the critical points, hence their compact set is finite. Compactness also
gives global existence. The squared gradient norm is integrable by the
energy identity and has bounded time derivative, so it tends to zero.
The accumulation set is the intersection of the nested compact connected
sets $\overline{\{x(t):t\ge T\}}$, $T\ge0$. It is nonempty, connected
and contained in the finite critical set, hence a singleton.

The same Morse function can give almost sure divergence in Euclidean
coordinates. Let $\varphi:\R^d\to U\subset M$ be a smooth chart
parametrization with smooth inverse. If $U$ omits every local minimum,
each critical point of $F\circ\varphi$ has a negative Hessian direction.
Indeed, at a critical point the Hessian transforms by congruence with
the invertible derivative of $\varphi$. Since $F$ is bounded below,
part~(iii) of the \DivThm{} gives divergence in norm for Euclidean
gradient flow from almost every initial point in $\R^d$.

The Morse condition holds on an open dense set of smooth functions
in the $C^2$ topology \citep[Section~1.1.2]{ledesma2023}. This genericity
concerns functions on $M$, whereas part~(ii) of the \DivThm{}
concerns training data. For stochastic gradients we follow
\citet[Theorem~2]{bonnabel2013} for convergence of the loss and
vanishing of the gradient. We give a conditional formulation and a
finite-time bound, allowing degenerate critical points.

For SGD we use a \emph{retraction} $R$, which maps a tangent vector $v\in T_xM$ near zero back
to a point $R_x(v)\in M$, with $R_x(0)=x$ and $DR_x(0)[v]=v$.
On a sphere one can add the tangent vector and normalize.
We take conditional expectations of tangent vectors in a measurable
orthonormal frame at the current point. Since this point is known
before sampling, the resulting vector is independent of the frame.

\begin{samepage}
\begin{theorem}[Convergence Theorem]
\label{thm:compact-sgd}
Let $(M,g)$ be as above, $F\in C^2(M)$ and $R$ a $C^2$ retraction on a
neighborhood of the closed tangent disk $\|v\|\le r$, $r>0$. For a
filtration $(\mathcal F_k)$, an increasing sequence of sigma-algebras,
let $x_k$ be $\mathcal F_k$-measurable and $G_k\in T_{x_k}M$ be
$\mathcal F_{k+1}$-measurable. Suppose almost surely
\begin{equation}
 x_{k+1}=R_{x_k}(-\eta_kG_k),\qquad
 \mathbb E[G_k\mid\mathcal F_k]=\grad F(x_k),\qquad
 \|G_k\|\le B
 \label{eq:manifold-sgd}
\end{equation}
for a constant $B>0$ and deterministic steps satisfying
\begin{equation}
 0<\eta_k B\le r,\qquad \sum_k\eta_k=\infty,\qquad \sum_k\eta_k^2<\infty .
 \label{eq:rm-steps}
\end{equation}
Write $h_k=\|\grad F(x_k)\|$ and $\Crit F=\{x:dF_x=0\}$. Almost surely
\begin{equation}
 F(x_k)\to F_\infty\in\R,\qquad h_k\to0,\qquad
 \operatorname{dist}(x_k,\Crit F)\to0 .
 \label{eq:sgd-conclusion}
\end{equation}
If $\Crit F$ is finite, $x_k$ converges almost surely to one critical
point. For some finite $L_R$ depending only on $F,R,g,r$ and every $T\ge1$,
\begin{equation}
 \frac{\sum_{k<T}\eta_k\mathbb E h_k^2}{\sum_{k<T}\eta_k}
 \le \frac{\mathbb E F(x_0)-\min_M F+(L_R B^2/2)\sum_{k<T}\eta_k^2}
          {\sum_{k<T}\eta_k}.
 \label{eq:finite-time-bound}
\end{equation}
\end{theorem}
\end{samepage}

\begin{proof}
Let $L_R$ bound the second derivative of $F\circ R_x$ in the tangent
variable on the compact disk bundle. Taylor expansion along $t\mapsto R_x(tv)$
gives $F(R_x(v))\le F(x)+dF_x[v]+L_R\|v\|^2/2$. The same curves give
$\operatorname{dist}(R_x(v),x)\le C_R\|v\|$ uniformly. Hence
\begin{equation}
 \mathbb E[F(x_{k+1})\mid\mathcal F_k]\le
 F(x_k)-\eta_k h_k^2+c\eta_k^2,\qquad c=L_R B^2/2 .
 \label{eq:conditional-descent}
\end{equation}
Summing expectations proves \eqref{eq:finite-time-bound} and yields
$\sum_k\eta_kh_k^2<\infty$ almost surely by monotone convergence.
By \eqref{eq:conditional-descent}, $F(x_k)-\min_M F+c\sum_{j\ge k}\eta_j^2$
is a nonnegative supermartingale. It converges almost surely
\citep{robbins1971}, so $F(x_k)$ does too.

A bounded Hessian makes the gradient norm Lipschitz on each component,
whence $|h_{k+1}-h_k|\le K\eta_k$ for some $K>0$. Since $\sum_k\eta_k$
diverges, $\liminf h_k=0$ almost surely. If $\limsup h_k>0$, infinitely
many disjoint passages from $h_k\ge\epsilon$ to $h_k\le\epsilon/2$ occur
for some $\epsilon>0$. Up to the first such lower endpoint each uses
steps totaling at least $\epsilon/(2K)$ and contributes at least
$\epsilon^3/(8K)$ to $\sum_k\eta_k h_k^2$, a contradiction. Thus $h_k\to0$.
Compactness puts all accumulation points in $\Crit F$ and gives the
distance conclusion. If $\Crit F$ is finite, we can choose balls around its points whose
closures are pairwise disjoint. Eventually the iterates stay in
their union and successive distances are at most $C_RB\eta_k\to0$.
They therefore remain in one ball and converge to its critical point.
\end{proof}

\begin{corollary}[Point convergence for Morse functions]
\label{cor:morse-sgd}
If the loss function $F$ is Morse, its critical set is finite.
Under the hypotheses of the \ConvThm{}, SGD therefore
converges almost surely to one critical point. This applies in particular
to a generic smooth function on the compact framed quiver moduli space
$\mathcal M_Q$ under the stated sampling and step conditions.
\end{corollary}

For a finite collection of $C^2$ sample losses, fresh uniform
minibatches conditional on the past give bounded unbiased gradients. Steps $\eta_k=\eta_0(1+k/k_0)^{-\alpha}$
with $k_0>0$, $1/2<\alpha\le1$ and $0<\eta_0B\le r$ satisfy
\eqref{eq:rm-steps}. The bound in \eqref{eq:finite-time-bound} only requires $0<\eta_k B\le r$,
so steps $\eta/\sqrt T$ for $k<T$ give
$T^{-1}\sum_{k<T}\mathbb E h_k^2=O(T^{-1/2})$ as $T\to\infty$.

\section{Training on framed quiver moduli}
\label{sec:algorithms}

\paragraph{Lifted updates.}
We first use the product metric on $\mathcal S_Q$ and its induced
quotient metric. For real rank one we also give the update for the
path metric \eqref{eq:path-weights}. The product metric uses the real matrix inner products
$\langle D,E\rangle=\operatorname{Re}\tr(DE^*)$. Let $D_i$ denote the
ambient gradient of any smooth extension of a sampled loss in $B_i$.
Projecting onto the tangent space $TB_i^*+B_iT^*=0$ removes the normal
component $\operatorname{sym}(D_iB_i^*)B_i$, where
$\operatorname{sym}(C)=(C+C^*)/2$. The step is
\begin{equation}
 T_i=D_i-\operatorname{sym}(D_iB_i^*)B_i,\quad
 Y_i=B_i-\eta_k T_i,\quad B_i^+=(Y_iY_i^*)^{-1/2}Y_i .
 \label{eq:polar-sgd}
\end{equation}
The last operation is the \emph{polar retraction}. Indeed
$Y_iY_i^*=I+\eta_k^2T_iT_i^*$, so it is defined for every step and
preserves the direction to first order. For one row this is unit
normalization.

\begin{corollary}[SGD on compact quiver models]
\label{cor:quiver-sgd}
Suppose the expected loss and the invariant sampled losses on
$\mathcal S_Q$ are $C^2$. Suppose the sampled tangent gradients are jointly
measurable in frame and sample and, for almost every sample, bounded
at all frames by a common deterministic constant. For fresh draws from
the defining distribution independent of the past, including the initialization,
and steps as in the \ConvThm{}, \eqref{eq:polar-sgd}
satisfies \eqref{eq:sgd-conclusion} on the product and on the quotient
with its induced metric. A finite critical set on the quotient suffices
for almost-sure convergence of the represented model to one critical point.
\end{corollary}
\begin{proof}
The uniform bound permits differentiation under the expectation, so
the \ConvThm{} applies on the product. The group acts
by isometries. At each frame the subspace perpendicular to its orbit,
called the horizontal space, maps isometrically to the quotient tangent
space by definition of the induced metric. Invariance makes each gradient
horizontal. Since the polar retraction commutes with the group action,
lifting a quotient tangent vector horizontally, retracting and projecting
defines a retraction on the quotient. Thus the projected iteration also
satisfies the \ConvThm{}.
\end{proof}

For real rank one the path metric requires dividing each $T_i$ by $w_i$
before the step. For \eqref{eq:quiver-predictor} the divisors are
$1+a^2$ and $1$, with $a$ the normalized arrow coefficient.
Each $w_i$ is smooth, bounded and satisfies $w_i\ge1$. The same proof applies since normalization
remains a retraction and vertex signs preserve the metric.

\paragraph{Switching charts.}
We call an update \emph{intrinsic} when it uses the chosen Riemannian
metric and retraction on the model space independently of the chart.
For coordinates $z$ and metric matrix $H(z)$, the gradient of a sample
loss $\ell$ has components $H(z)^{-1}\nabla_z\ell$. Using this direction and the
same retraction as on the quotient gives the identical model update
whether one stores a lifted frame or local coordinates. Changing the
pivot after the step preserves that model. For example, for a plane spanned by the
columns of a full-rank matrix $A$, we choose an invertible square row block
$A_J$ and represent the plane by $A(A_J)^{-1}$. Maximizing $|\det A_J|$
bounds each free entry by one by Cramer's rule. For lines this chooses
a largest-magnitude coordinate.

Coordinate addition defines a local retraction separately in each
chart. By compactness we can cover the manifold by finitely many compact
sets, each contained in a chart. Before sampling, measurably select
one such set containing the current point and use its chart.
The coordinates of each set stay a positive distance from the boundary
of the chart image. Thus for small enough steps the Taylor and distance
estimates of the \ConvThm{} hold uniformly for the metric gradient.
Euclidean SGD with chart switching uses $\nabla_z\ell$ in each chart.
This changes the metric on overlaps and requires a separate convergence
argument.

\section{Divergence certificates and statistical warnings}
\label{sec:divergence-diagnostic}

Part~(i) of the \DivThm{} proves divergence of the norm. Which
coordinate diverges, and can we detect its growth during training?
We call a sufficient condition for divergence a \emph{certificate}.
A \emph{warning} tests for outward drift at the current model, meaning
a positive expected increment in a signed coordinate $w=\sigma X_j$.

\subsection{Divergence of a specified coordinate}

Let $X\in\R^p$ list all trainable chart entries, $L\in C^1(\R^p)$,
$w(X)=\sigma X_j$ for a fixed sign $\sigma\in\{-1,1\}$, and
$S\subset\R^p$ be closed. Suppose that throughout $S$
\begin{equation}
 w(X)\ge0,\qquad a(X):=-\sigma\partial_j L(X)
 \ge \frac{c}{1+w(X)^2},\qquad c>0.
 \label{eq:coordinate-outward-drift}
\end{equation}
For a global Euclidean gradient flow remaining in $S$, differentiation
gives $\frac{d}{dt}(w+w^3/3)\ge c$, so $w(t)\to+\infty$.
For SGD we must control exit under the sampled updates themselves.

\begin{proposition}[Divergence of a specified SGD coordinate]
\label{prop:coordinate-sgd-divergence}
Under \eqref{eq:coordinate-outward-drift}, let $X_0\in S$ almost surely
and let $\tau=\inf\{k\ge0:X_k\notin S\}$, with $\inf\varnothing=\infty$.
For $k<\tau$, let $X_{k+1}=X_k-\eta_k(\nabla L(X_k)+\xi_{k+1})$
with deterministic $\eta_k>0$, $\sum_k\eta_k=\infty$ and
$\sum_k\eta_k^2<\infty$. Relative to a filtration $(\mathcal F_k)$,
let $X_k,\xi_{k+1}$ be measurable at times $k,k+1$ respectively.
Suppose $\zeta_{k+1}=\mathbf1_{\{k<\tau\}}\xi_{k+1,j}$ has conditional
mean zero and conditional second moment bounded by a constant $v<\infty$
given $\mathcal F_k$. Then
$\mathbb P\{\tau=\infty,\ w(X_k)\not\to+\infty\}=0$.
In particular, almost-sure invariance implies almost-sure divergence.
\end{proposition}

\begin{proof}
The martingale $M_n=-\sigma\sum_{k<n}\eta_k\zeta_{k+1}$ satisfies
$\mathbb E M_n^2\le v\sum_k\eta_k^2$ by orthogonality of its increments.
The $L^2$ martingale convergence theorem gives a finite almost-sure limit.
On $\{\tau=\infty\}$,
$w(X_n)=w(X_0)+\sum_{k<n}\eta_k a(X_k)+M_n$.
If the nondecreasing sum were bounded, $w(X_n)$ would converge to a
finite limit, bounding $a(X_n)$ away from zero by
\eqref{eq:coordinate-outward-drift} and contradicting $\sum_k\eta_k=\infty$.
\end{proof}

\subsection{Testing outward drift during training}

For unbiased SGD, the outward drift $a(X)$ is the mean
increment in $w$ divided by the step size. Here $k$ counts diagnostic
checks. Their times, coordinates and signs may depend on past observations.

\begin{proposition}[Simultaneous lower bounds for outward drift]
\label{prop:outward-confidence}
On an open chart $U$ let $\ell_i\in C^1(U)$ and
$L=N^{-1}\sum_{i=1}^N\ell_i$. At check $k\ge1$, let the state $X_k\in U$,
coordinate $j_k$, sign $\sigma_k\in\{-1,1\}$, sample size $m_k\ge1$
and finite bound $B_k\ge0$ be measurable with respect to the information
$\mathcal H_k$ available before sampling. Suppose
$|D_{ki}|\le B_k$ for every $i$, where
$D_{ki}=-\sigma_k\partial_{j_k}\ell_i(X_k)$. Conditional on $\mathcal H_k$,
let $\widehat d_k$ be the mean of $D_{ki}$ over $m_k$ independent
uniform draws of $i$ with replacement from $\{1,\ldots,N\}$.
For deterministic $\alpha_k>0$ with $\sum_k\alpha_k\le\delta<1$, the bounds
\begin{equation}
 d_k:=-\sigma_k\partial_{j_k}L(X_k)
 \ \ge\ \underline d_k:=
 \widehat d_k-B_k\sqrt{2\log(1/\alpha_k)/m_k}
 \label{eq:outward-confidence-bound}
\end{equation}
hold simultaneously at all performed checks with probability at least
$1-\delta$, provided the decision to perform check $k$ is $\mathcal H_k$-measurable.
\end{proposition}

\begin{proof}
Conditionally on $\mathcal H_k$, each draw has mean $d_k$ and lies in
$[-B_k,B_k]$. For $B_k>0$, Hoeffding's inequality
\citep[Theorem~2]{hoeffding1963} bounds the conditional probability
of a violation by $\alpha_k$. For $B_k=0$ the bound is exact.
Taking expectations over the decision event bounds the probability that check $k$
is performed and fails by $\alpha_k$. The union bound over $k$ gives
the claim.
\end{proof}

For $R$ runs we may use $\alpha_k=\delta/[Rk(k+1)]$ at the $k$th
check of each run, since $\sum_{k\ge1}1/[k(k+1)]=1$.
The sample maximum alone cannot justify $B_k$. With probability at least
$1-\delta$, no check declares positive drift when $d_k\le0$.
Proving divergence also requires control along future updates.

\subsection{A warning on the Grassmannian}
\label{sec:grassmann-chart}

For $1\le r<d$ a single vertex with no arrows gives the Grassmannian
$\Gr(r,d)$ of $r$-dimensional subspaces of $\R^d$. With normalized
framing $Q^\top$, the columns of $Q\in\R^{d\times r}$ span the subspace
and $Q^\top Q=I$.
We choose $r$ pivot rows $J$ with $Q_J$ invertible and denote the
remaining row indices by $K$. The graph coordinate $X=Q_KQ_J^{-1}$ satisfies
$\|X\|_2^2=\rho^{-2}-1$ for $\rho=\sigma_{\min}(Q_J)$, the smallest
singular value, since $X^\top X=Q_J^{-\top}Q_J^{-1}-I$.
Thus the operator norm $\|X\|_2$ diverges precisely as $\rho\to0$,
when the pivot block approaches loss of rank.

With the pivot rows first, we define $Y=\binom{I}{X}$,
$A_X=I+XX^\top$, $B_X=I+X^\top X$. Differentiating the projector
$P_X=YB_X^{-1}Y^\top$ gives
$DP_X[U]=(I-P_X)\binom{0}{U}B_X^{-1}Y^\top$ plus its transpose.
Since the lower diagonal block of $I-P_X$ is $A_X^{-1}$, the
Grassmann metric on matrices $U,V$ of the same size as $X$ is
\begin{equation}
 g_X(U,V)=\tfrac12\tr(DP_X[U]^\top DP_X[V])
 =\tr(B_X^{-1}U^\top A_X^{-1}V).
 \label{eq:grassmann-monitor-metric}
\end{equation}
The matrix $E_{ij}$ with a single 1 at $(i,j)$ and zeros elsewhere has length
$s_{ij}=\sqrt{(A_X^{-1})_{ii}(B_X^{-1})_{jj}}$.
At check $k$ we test an entry $X_{ij}$ of largest magnitude in $X=X_k$.
We resolve ties before sampling and take $\sigma$ to be the sign of
$X_{ij}$, with $\sigma=1$ at zero.
Since $d_k/s_{ij}$ is the derivative of $L$ along the unit vector
$-\sigma E_{ij}/s_{ij}$,
Cauchy--Schwarz gives
$\|\grad_g L\|_g\ge\max(0,\underline d_k)/s_{ij}$ on the simultaneous
coverage event. For thresholds $\rho_{\min},g_{\min}>0$, we issue
a warning when
\begin{equation}
 \rho\le\rho_{\min},\qquad \underline d_k>0,\qquad
 \underline d_k/s_{ij}\ge g_{\min}.
 \label{eq:chart-warning}
\end{equation}
This identifies outward drift near the chart boundary while the
model still has a substantial gradient. Changing pivots or lifting to
an orthonormal frame preserves the current projector.

\section{Synthetic-data experiments}
\label{sec:synthetic-experiments}

\subsection{Certified divergence on \texorpdfstring{$\Gr(2,4)$}{Gr(2,4)}}
\label{sec:grassmann-warning-experiment}

With $J=\{1,2\}$, we train all four entries of $X\in\R^{2\times2}$ with sample loss
$\ell_x=\|x-P_Xx\|^2$ on eight equally likely observations
\[
 x\in\{\pm(2e_1+2e_3),\ \pm4e_2,\ \pm2e_3,\ \pm e_4\},
\]
where $e_i$ are the standard basis vectors of $\R^4$.
For $X=\diag(z,0)$, the projector derivative gives
$\nabla_X\ell_x=-2[(I-P_X)x]_K (B_X^{-1}Y^\top x)^\top$.
This vanishes for $x$ along $e_2$ or $e_4$ and has at most its
$(1,1)$ entry nonzero otherwise. Thus every minibatch update preserves
the line $X=\diag(z,0)$ and the dynamics reduce to one scalar.
At $w=-z\ge1$, the values of
$\partial_{11}\ell_x$ in the displayed order are
\[
 \frac{8(w^2-1)}{(1+w^2)^2},\quad 0,\quad
 \frac{8w}{(1+w^2)^2},\quad 0.
\]
Each lies in $[0,2]$. Every minibatch step therefore preserves the
ray $z\le-1$ and the mean outward drift for $\sigma=-1$ is
$2(w^2+w-1)/(1+w^2)^2\ge1/(1+w^2)$.
Proposition~\ref{prop:coordinate-sgd-divergence} proves $z_k\to-\infty$
almost surely under the sampling and steps below. The same divergence
holds for gradient flow by \eqref{eq:coordinate-outward-drift}.

The mean loss $L(z)=(z^2-2z+2)/(1+z^2)+1/4$ tends to $5/4$. The limiting plane
$\operatorname{span}(e_2,e_3)$ admits further descent, since replacing
$e_3$ by $e_3+u e_1$ gives derivative $-2$ at $u=0$.
The covariance on $\operatorname{span}(e_1,e_3)$ has rows $(1,1)$ and
$(1,2)$, and $e_2,e_4$ have variances $4,1/4$. Hence the optimal plane
has finite $z=(1+\sqrt5)/2$ and minimum loss $(3-\sqrt5)/2+1/4$.

\begin{figure}[t]
\centering
\includegraphics[width=\linewidth]{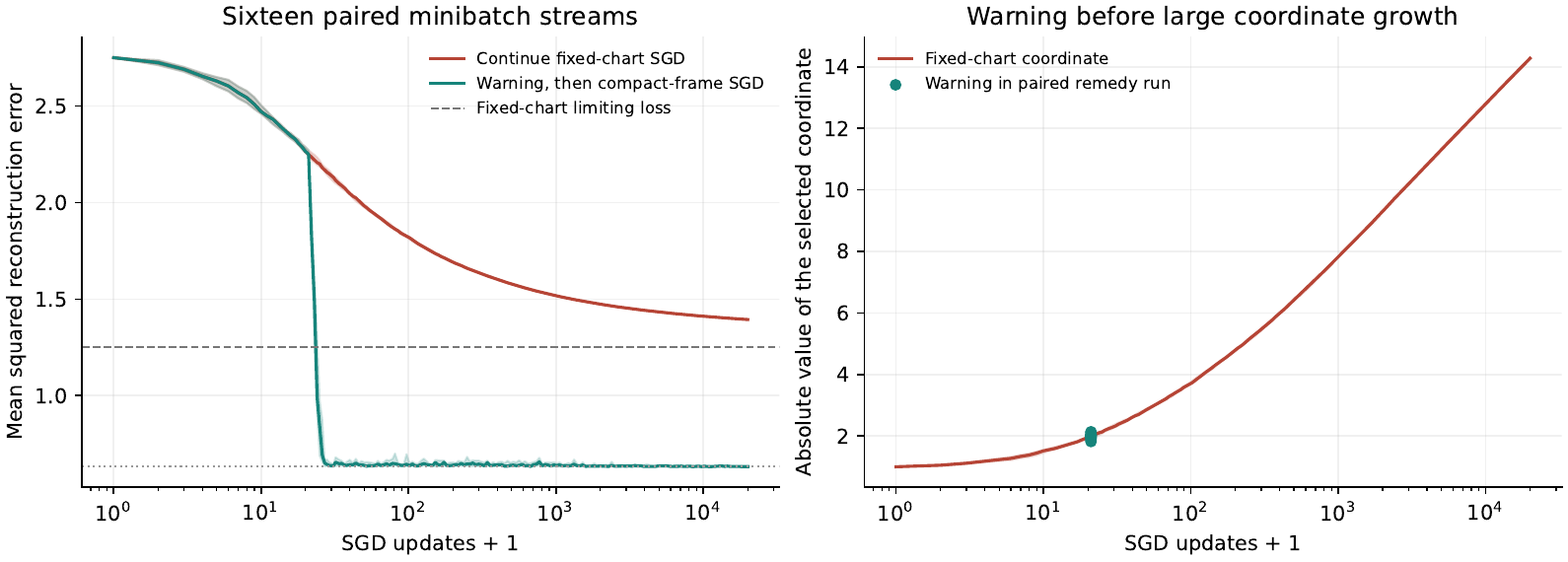}
\caption{For the 16 runs from $z=-1$, the curves show medians and the
shading spans the 25th to 75th percentiles. In the left panel the two
continuations coincide until the warning. The dashed line marks the
limiting loss in the fixed chart and the dotted line marks the global
minimum. In the right panel the markers locate the warnings.}
\label{fig:grassmann-warning}
\end{figure}

\paragraph{Paired continuations.}
We ran 16 pairs of trajectories from each of $z=-1$ and $z=1$.
Within each pair, the two trajectories used the same eight independent
uniform draws with replacement at each of 20,000 updates and the same
step size $\eta_k=0.1(1+k/1000)^{-3/4}$.
One run stayed in the initial chart. At the first warning the paired
run switched to the orthonormal factor $Q$ in $Y=QR$, with $R$ upper
triangular. This changed the projector by less than $4.2\times10^{-16}$
in Frobenius norm. Subsequent steps took the orthonormal factor of
$Q+2\eta_k(I-QQ^\top)\widehat C Q$, with $\widehat C$ the minibatch
second moment about zero.

Until the first warning we screened $\rho$ every ten updates.
When $\rho\le0.5$ we drew 512 fresh observations and used the bound
$B=8\max\{|z^2-1|,|z|\}/(1+z^2)^2$ for either sign of $z$.
With $g_{\min}=0.1$ and $\alpha_k=0.01/[32k(k+1)]$ at the $k$th such check in each run,
Proposition~\ref{prop:outward-confidence} gives at least $99\%$
simultaneous coverage across all 32 runs. All 16 runs from $z=-1$
triggered a warning at the first eligible check, at update 20.
At these checks $\underline d_k$ ranged from $0.171$ to $0.274$ and
$\underline d_k/s_{11}$ from $0.945$ to $1.274$. The median final loss
fell from $1.394252$ to $0.632867$ with the change of training rule
(Figure~\ref{fig:grassmann-warning}).

All 16 controls from $z=1$ also reached $\rho\le0.5$, yet none of their
461 checks triggered a warning. Indeed, for $z\ge1$ every sample derivative
is at most $8(z^2-1)/(1+z^2)^2\le4(z-1)$, so steps of size at most $.1$
preserve $z\ge1$. At an eligible check $z\ge\sqrt3$ and the outward drift
$-L'(z)=-2(z^2-z-1)/(1+z^2)^2$ is negative.
Both methods gave a median loss of $0.632054$. All 477 recorded lower
bounds lay below their exact means.

\subsection{Projection controls}
\label{sec:synthetic-projection}

\paragraph{Stochastic training on a line.}
\label{sec:stochastic-test}
For the four observations in Corollary~\ref{cor:stochastic-divergence}
we ran 32 trials from $z_0=-0.8$. All three methods shared independent
uniform draws with replacement, one per step, and used
$\eta_k=0.05(1+k/100)^{-3/4}$. At update 30,000 the median loss was
$1.520704$ in the fixed chart and $0.033567$ on unit vectors, against
an optimum of $0.033483$ to six decimal places. Implementing the same
unit-vector update with the larger absolute component as pivot gave projectors agreeing
entrywise within $1.12\times10^{-15}$ across all updates and runs.

\paragraph{Noisy two-plane reconstruction.}
For 32 independent trials we drew 1,000 training and 1,000 test
vectors each from the centered Gaussian with covariance
$\diag(.01,.01,1.01,.51)$. The population optimum
$\operatorname{span}(e_3,e_4)$ lies outside the initial chart, whereas
sampling generally moves the empirical optimum off the boundary.
All methods began with $J=\{1,2\}$ and $X_0=\left(\begin{smallmatrix}.55&.19\\-.19&.55\end{smallmatrix}\right)^{-1}$
and ran for 300 full-batch iterations. We added a multiple of
$-\nabla_X L$ for Euclidean descent or $-A_X\nabla_X L\,B_X$ for Grassmann
descent. Armijo backtracking halved the step from $.75$ until the loss
decreased by at least $10^{-4}$ times the predicted linear decrease,
allowing $10^{-14}$ slack and skipping steps of size at most $2^{-35}$.
After each accepted step the switching methods changed pivots to the
row pair of $Y$ with largest absolute determinant if it exceeded two.

With chart switching, both Euclidean and Grassmann descent attained
an absolute training-loss gap below $10^{-6}$ in all 32 trials. Fixed-chart
Euclidean descent missed that tolerance in all 32 trials. The optimum uses the
two leading eigenvectors of the empirical second moment about zero.
Median test squared reconstruction error per vector was $.02030$
for both switching methods and $.06184$ for the fixed chart.
These comparisons concern equal iteration budgets.

\section{Real-data experiments}
\label{sec:experiments}
For each task we ask where divergence is guaranteed and whether the
recorded weights lie in such a region. We compare held-out performance
under common update limits within each task.
\subsection{Two-layer reconstruction on BoolQ}
\label{sec:boolq-reconstruction}

We train both layers of \eqref{eq:quiver-predictor}. A ratio of framing
entries at the second vertex plays the role of the slope in Figure~\ref{fig:mechanism}.

\paragraph{Data and task.}
For each BoolQ passage--question pair \citep{clark2019boolq}, we omit
the answer and take the last prompt token's 896-dimensional hidden vector
from a frozen Qwen2.5-0.5B-Instruct model \citep{qwen25instruct}.
We center the vectors, project onto the first $n$ directions of one random
orthonormal system and divide by the root mean square of all projected
fitting entries. Both mean and scale use only the 7,544 fitting pairs.
We tune on 1,883 pairs and evaluate on 3,270 development pairs, of which
776 share a normalized passage with the fitting set. The target is the
projected vector itself. We train and evaluate by mean squared error (MSE) per coordinate.

The two framings receive the first and last $n/2$ coordinates.
We fix the recorded projection (see Corollary~\ref{cor:generic-projection}
for fresh projections). For $n=4$ we learn a line $L\subset\R^2$ and a line
$W\subset L\oplus\R^2$, with lifted frames on $S^1\times S^2$.
In run 16 the framings are $v=(z,1)$ and $b=(-w,1)$ in the initial
chart. With arrow coefficient $a$, we have $L=[z:1]$ and
$W=[az:a:-w:1]$. The sign convention $w=-b_1/b_2$ preserves
the Euclidean metric.

\paragraph{A region that guarantees divergence.}
We selected run 16 after inspecting the results. Using the fitting data
alone, we verified the inequalities in Appendix~\ref{app:boolq-proof} for
\begin{equation}
\label{eq:boolq-region}
\begin{aligned}
 B=\{(z,a,w):\ &.09\le z\le .70,\quad .740-.700z\le a\le .640+.750z,\\
 &.665+.480z\le w\le .610+2.200z\},\\
 T=\{(z,a,w):\ &z\ge .70,\quad a\ge0,\quad w\ge1\}.
\end{aligned}
\end{equation}
We verify membership before rounding the two triples for display.
\[
 \underbrace{(.095395,.680931,.715969)}_{\text{initial condition of run 16}}\in B,\qquad
 \underbrace{(4.443859,1.920800,9.221592)}_{\text{fixed-chart SGD at step }20{,}000}\in T .
\]

\begin{corollary}[Two flows from the same BoolQ model]
\label{cor:boolq-flow}
For the four-coordinate fitting loss, $B\cup T$ is forward invariant
under Euclidean gradient flow. Every such flow starting there reaches
$T$ in finite time and satisfies $b_1/b_2\to-\infty$. At each accumulation
point of the models the loss has directional derivative at most $-.095$
in some unit direction for the path metric. From either recorded triple,
gradient flow in the path metric crosses $b_2=0$ in finite time.
\end{corollary}
\begin{proof}
Appendix~\ref{app:boolq-proof} verifies entry into $T$, its invariance
and the two gradient signs of Proposition~\ref{prop:tree-divergence}(i)
for the free root entries $(a,-w)$. The proposition gives $w\to+\infty$.
The appendix bounds the derivative at every accumulation point and
verifies crossing from the two recorded triples using a separate
invariant region for compact flow.
\end{proof}

\begin{figure}[!tb]
\centering
\includegraphics[width=.93\linewidth]{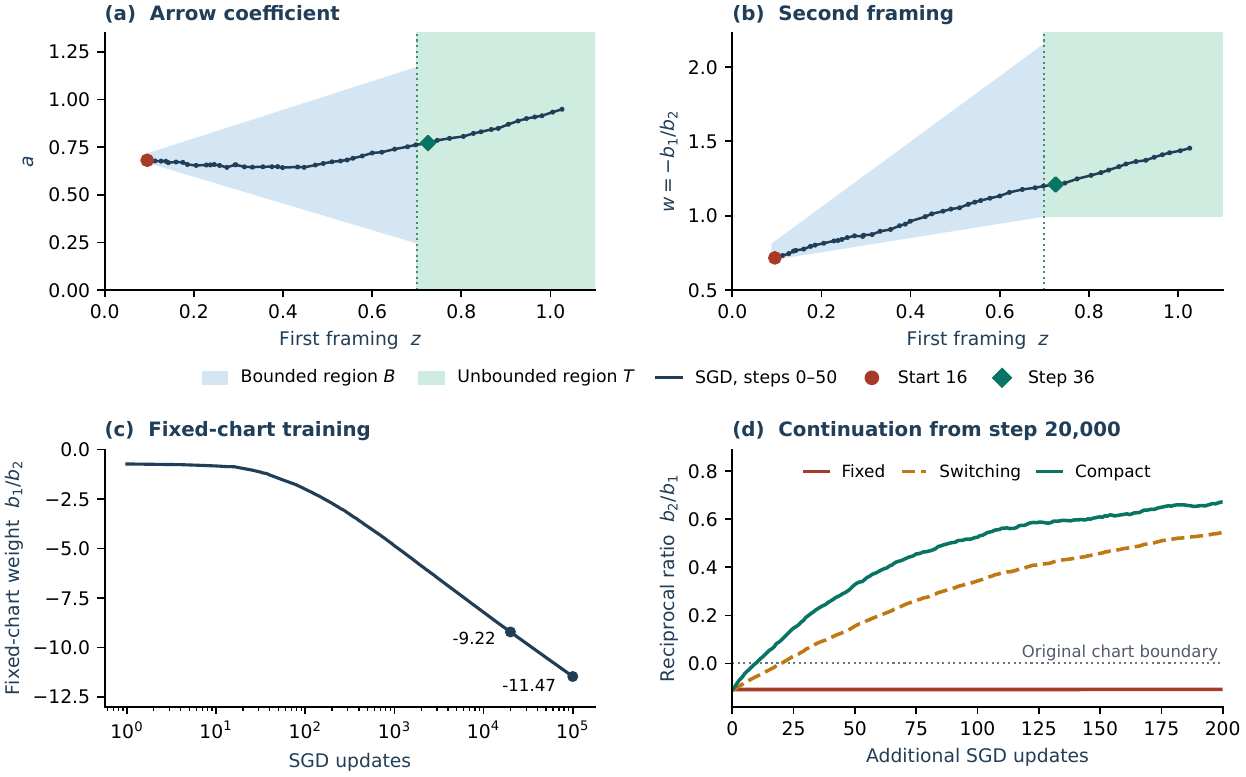}
\caption{For BoolQ run 16, panels (a) and (b) show the first 50 updates
in two projections of~\eqref{eq:boolq-region}. The bounds must hold at
the same $z$. Panel (c) tracks $b_1/b_2=-w$. After the restart at
step 20,000, panel (d) shows $b_2/b_1$ changing sign after 10 steps of
path-metric SGD and 21 of Euclidean SGD with chart switching.}
\label{fig:boolq-divergence}
\end{figure}

\begin{proposition}[Initialization on BoolQ]
\label{prop:boolq-probability}
Fix the four-coordinate fitting data and the recorded projection.
Draw independent standard Gaussian vectors $G\in\R^2$ and $H\in\R^3$.
Set $q=G/\|G\|$. Choose the largest component $q_j$ in magnitude as
the first denominator, then the largest component in magnitude of
$(q_jH_1,H_2,H_3)$ as the second.
The probability $p_B$ of choosing the chart of run 16 and starting
in $B\cup T$ satisfies
\[
 .00034887<p_B<.00034941 .
\]
Consequently the probability of divergence under Euclidean gradient
flow is at least $p_B$.
\end{proposition}

The pivot rule gives $|w|<1$ almost surely, excluding $T$ at initialization.
Appendix~\ref{app:boolq-probability} gives $p_B\approx0.0349\%$.
We selected $B$ after inspecting run 16, so $1/16$ does not estimate $p_B$.

\paragraph{Stochastic training.}
We compare Euclidean SGD in fixed and switching charts with SGD in
the path metric, implemented in switching charts and on lifted spheres.
The four methods share initial models and minibatches of 128 independent
uniform draws with replacement. We use
$\eta_j=\eta_0(1+j/1000)^{-3/4}$, $j\ge0$, and tune $\eta_0$ separately
for each update rule (Appendix~\ref{app:boolq-protocol}). For both path-metric implementations,
smooth losses on compact frames, a finite sample set, unbiased sampling
and globally defined normalization give almost-sure loss convergence
and vanishing gradient norm by the \ConvThm{}.

\begin{table}[!htbp]
\centering
\small
\begin{tabular}{@{}lrrrrr@{}}
\toprule
Dimension & Fixed & Switching & Compact & Reduction & Wins\\
\midrule
\multicolumn{6}{@{}l}{\emph{Separate tuning, 20,000 updates}}\\
32 (primary) & .724751 & .722609 & .722650 & $.299\%$ & 14/16\\
64 (primary) & .712873 & .708861 & .708886 & $.541\%$ & 16/16\\
4 (exploratory) & .544026 & .543995 & .544026 & $-.001\%$ & 7/16\\
8 (exploratory) & .663292 & .662329 & .662300 & $.150\%$ & 9/16\\
\midrule
\multicolumn{6}{@{}l}{\emph{Selected restarts, 100,000 total updates}}\\
4, run 15 & .557898 & .543978 & .543993 & $2.49\%$ & \\
4, run 16 & .633067 & .544033 & .544061 & $14.06\%$ & \\
8, run 2 & .687501 & .662216 & .662286 & $3.67\%$ & \\
8, run 4 & .673166 & .662050 & .661966 & $1.66\%$ & \\
8, run 14 & .680952 & .662044 & .661991 & $2.78\%$ & \\
\bottomrule
\end{tabular}
\caption{Held-out BoolQ MSE. The upper rows give medians over 16 initial
conditions. The lower rows show individual continuations. Fixed and Switching use
Euclidean gradients. Compact denotes both path-metric methods, whose
predictions agree within $10^{-13}$ entrywise. We compute the reduction
$100(1-\mathrm{MSE}_{\rm compact}/\mathrm{MSE}_{\rm fixed})\%$ for each
pair before taking medians. Wins count pairs in which Compact has lower MSE than Fixed.}
\label{tab:boolq-reconstruction}
\end{table}

In both primary dimensions, Switching had the lowest median MSE,
closely followed by Compact.
At $n=4$, the median relative reduction in held-out MSE across 16
initializations was $-0.001\%$ at step 20,000
(Table~\ref{tab:boolq-reconstruction}). For 14 initial conditions the relative change in MSE was less than
$.06\%$ in magnitude. In runs 15 and 16, compact SGD reduced MSE by
$3.07\%$ and $14.68\%$, respectively, at step 20,000. In run 16 the
two fixed-chart projectors $P_L,P_W$ moved $1.344$ and $1.201$ from
initialization in Frobenius norm.
Fixed-chart SGD entered $T$ at step 36
and stayed there through step 100,000 (Figure~\ref{fig:boolq-divergence}).
The ratio $b_1/b_2$ fell from $-9.222$ at step 20,000 to $-11.474$.
Appendix~\ref{app:boolq-sgd} proves almost-sure divergence on the event
of eventually remaining in $T$. The probability of this event is unknown.

\paragraph{Continuing from the same predictor.}
After inspecting the results, we continued all fixed-chart runs at
$n=4,8$ where, at step 20,000, the path-gradient norm was at least
$.05$ and
$(\|v\|^2+a^2+\|b\|^2)^{1/2}$ had grown by at least $20\%$.
All branches started at the fixed-chart checkpoint, shared subsequent
batches and retained its $\eta_0$ and step counter.

At the checkpoint of run 16, the ratio $b_2/b_1$ of the second layer's framing weights was
$-.10844$. After 200 more updates it reached $.67180$ with path-metric
SGD, $.54506$ with Euclidean switching and $-.10828$ with fixed-chart SGD.
For this selected checkpoint, Euclidean switching and both path-metric
methods each reduced held-out MSE by $14.06\%$ (rounded) relative to
continued fixed-chart SGD at 100,000 total steps.

\subsection{Reconstructing hidden vectors on \texorpdfstring{$\Gr(64,128)$}{Gr(64,128)}}
\label{sec:gr64}

Does switching also help when the optimum has finite chart coordinates?
We compare two choices of axes for the same subspaces. We take hidden
vectors $h\in\R^{128}$ from six frozen next-byte predictors, three each
for \href{https://github.com/karpathy/char-rnn/blob/master/data/tinyshakespeare/input.txt}{Tiny Shakespeare}
and WikiText-2 \citep{merity2017}. Per corpus we
reuse 8,192 training, 4,096 validation and 16,384 test contexts.
Prior use of the test contexts makes this comparison exploratory.
Let $\mu,C$ be the training mean and covariance with divisor $N=8{,}192$.
For a basis $Q$ of 64 orthonormal columns spanning $V$, the frame $Q^\top$ encodes $h$ as
$Q^\top(h-\mu)$. With $P_V=QQ^\top$, reconstruction and training MSE are
\begin{equation}
 \widehat h=\mu+P_V(h-\mu),\qquad
 L(V)=\frac{1}{128N}\sum_i\|h_i-\widehat h_i\|^2
     =\frac{\tr C-\tr(CP_V)}{128}.
 \label{eq:gr64-loss}
\end{equation}

\paragraph{Paired principal directions.}
We order the principal directions $u_i$ of $C$ by decreasing variance.
We sample four sets of independent uniform line angles and reuse them
across the six predictors. Each initial subspace is the direct sum of
one line per plane spanned by $u_{2j-1},u_{2j}$. In principal component
analysis (PCA) coordinates we use these axes or rotate them by $\pi/8$
within each plane. We choose the axis along which the initial line has
the larger absolute component as its pivot. We then train all 4,096
entries of the graph matrix $X$. The optimum $V_*=\operatorname{span}
(u_1,\ldots,u_{64})$ contains both directions in the first 32 planes
and none in the others. Its pivot projection has rank 32, so approaching
$V_*$ forces $\|X\|_F\to\infty$. We can prove divergence without
assuming convergence to $V_*$.

\begin{corollary}[Divergence in paired principal coordinates]
\label{cor:gr64}
Let $L(V)=(\tr C-\tr(CP_V))/(2r)$ on $\Gr(r,2r)$, $r\ge2$.
Suppose $C$ has eigenvalues $\lambda_1>\cdots>\lambda_{2r}\ge0$
and the chart uses one pivot from an orthonormal basis of each plane
spanned by consecutive pairs of eigenvectors.
For $\ell(X)=L(V(X))$, the open set
$\{\ell<b\}$, $b=(2r)^{-1}\sum_{j=1}^r\lambda_{2j}$, is nonempty.
Euclidean gradient flow from every matrix in this set diverges in norm.
\end{corollary}
For all six covariances we verified distinct eigenvalues and $b>.231901$.
All 96 matrices saved after fixed-chart SGD or Adam \citep{kingma2015}
across 24 initial conditions and two orientations satisfy $\ell(X)<.064533$ in the
charts of the \emph{exact} principal directions of the stored data
(Appendix~\ref{app:gr64}). Euclidean gradient flow restarted from
each matrix in these exact coordinates therefore diverges.

\paragraph{How often do the weights diverge?}
Part~(iii) of the \DivThm{} gives an almost-sure conclusion for
random matrices. For individual matrices, sums of squared weights
give an additional test that can succeed even when $\ell>b$.

\begin{proposition}[Divergence in a fixed graph chart]
\label{prop:gr64-matrix}
Let the covariance $C$ have distinct eigenvalues and let
$L(V)=(\tr C-\tr(CP_V))/n$ on $\Gr(k,n)$. If the span of the leading
$k$ eigenvectors lies outside the chart, Euclidean gradient flow diverges
in norm almost surely under any initialization with a joint density on
all entries of $X$.

In the paired charts of Corollary~\ref{cor:gr64}, we order both the pivot
and remaining axes by pair. Divergence holds from every $X$ satisfying
\[
 \max_{1\le k<r} S_k(X)>0,\qquad
 S_k(X)=\sum_{i\le k<j}(X_{ij}^2-X_{ji}^2).
\]
This event has probability $1-1/r$ if the joint density is invariant
under simultaneous cyclic permutation of the rows and columns.
\end{proposition}

For independent identically distributed Gaussian entries of positive
variance the test thus certifies $98.4375\%$ of initial matrices at $r=64$.
Our experiment instead draws only 64 angles. Its initial $X$ is diagonal,
so all $S_k$ vanish and $\ell(X)\ge b$. Exact full gradient flow
preserves diagonality. It therefore retains one line per plane and
cannot reach $V_*$. We can still compute the exact divergence probability.

\begin{proposition}[One random line per pair]
\label{prop:gr64-angles}
In Corollary~\ref{cor:gr64}, let the initial line angles in the principal
planes be independent and uniform modulo $\pi$. We rotate the axes in
each plane by $\tau\in[0,\pi/4)$ and fix the pivot at the larger absolute
component of the initial line. If $p_\tau$ denotes the probability that
the slope in a given plane diverges under Euclidean gradient flow of $\ell$, then
\[
 \mathbb P(\|X(t)\|_F\to\infty)=1-(1-p_\tau)^r,\qquad
 p_0=\tfrac12,\qquad p_\tau=\tfrac14-\tau/\pi\quad(0<\tau<\pi/4).
\]
\end{proposition}

At $r=64$ the probability of at least one divergent slope is $1-2^{-64}$ without rotation and
$1-(7/8)^{64}\approx99.9806\%$ after rotation by $\pi/8$.
For a divergent slope in the first case, the missing line minimizes
the loss in its plane. In the second case, angular gradient flow crosses
the missing line in finite time and further reduces the loss.
Appendix~\ref{app:paired-probability} proves all three results and
checks the initial angles. These conclusions concern exact principal
directions and the full gradient. Rounding may change the pivot rank,
and minibatches can mix the planes, so the results leave the eventual
behavior of the fixed-chart stochastic runs open.

\paragraph{Original neuron coordinates.}
We select 64 pivot entries of $h-\mu$ in the original neuron basis
by pivoted QR and row swaps. Let $A$ and $B$ denote the pivot
and remaining rows, respectively, of a basis matrix for $V_*$.
Appendix~\ref{app:gr64} verifies that $A$ is invertible for all 24
choices of initial chart.
The computed Frobenius norms of $X_*=BA^{-1}$ range from $71.3$ to $861.5$
(median $155.3$), while fixed SGD ends between $27.8$ and $31.3$.
For unit singular vectors $u,v$ corresponding to $\|X\|_2$,
\eqref{eq:grassmann-monitor-metric} gives
$\|uv^\top\|_{g_X}=(1+\|X\|_2^2)^{-1}$. A unit coordinate step in
this direction can therefore have very small first-order effect
on the subspace.

\begin{figure}[!htbp]
\centering
\includegraphics[width=.96\linewidth]{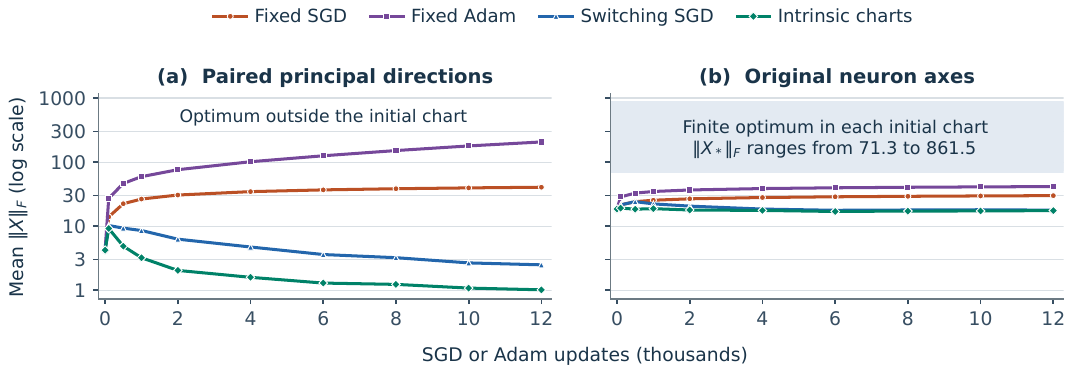}
\caption{The curves show the mean Frobenius norm in the current chart
over 24 initial conditions. In (a) we first average the two PCA orientations
for each initial condition. The band in (b) gives the range of optimal
norms in the initial neuron charts. A switch can change the norm while
preserving the subspace.}
\label{fig:gr64}
\end{figure}

\begin{table}[!htb]
\centering
\small
\setlength{\tabcolsep}{4pt}
\begin{tabular}{@{}lrrrr@{}}
\toprule
&\multicolumn{2}{c}{PCA coordinates}&\multicolumn{2}{c}{Neuron coordinates}\\
\cmidrule(lr){2-3}\cmidrule(l){4-5}
Method & Shakespeare & WikiText-2 & Shakespeare & WikiText-2\\
\midrule
Fixed SGD & .067029 & .060227 & .065973 & .059170 \\
Fixed Adam & .065101 & .058205 & .065536 & .058721 \\
Switching SGD & .064114 & .057319 & .064271 & .057537 \\
Switching at fixed SGD rate & .064206 & .057399 & .064271 & .057537 \\
Intrinsic charts or lifted frames & .063814 & .057070 & .063814 & .057070 \\
Direct PCA & .063700 & .056933 & .063700 & .056933 \\
\bottomrule
\end{tabular}
\caption{We report test MSE per hidden coordinate after 12,000 updates.
For PCA coordinates we first average the two orientations for each
initial condition. We then average over four initial conditions per
predictor and three predictors per corpus. Direct PCA minimizes training MSE.}
\label{tab:gr64}
\end{table}

\paragraph{Matched comparisons.}
With common initial projectors and minibatches, intrinsic SGD
reduced test MSE relative to fixed SGD for all 24 initial conditions
in both coordinate systems
(Table~\ref{tab:gr64}). The reductions in mean MSE on Shakespeare and WikiText-2
were $4.80\%$ and $5.24\%$ in PCA coordinates and $3.27\%$ and $3.55\%$
in neuron coordinates. At the fixed SGD rate, three or four switches
in PCA charts reduced MSE by $4.21\%$ and $4.70\%$. A single switch in
neuron charts reduced it by $2.58\%$ and $2.76\%$. In PCA charts the mean
norm rose from $4.22$ to $40.51$ for fixed SGD and $206.11$ for Adam
(Figure~\ref{fig:gr64}), even though Adam attained lower error.

\subsection{Next-byte prediction on a product of lines}
\label{sec:larger-language}

We now optimize prediction loss directly. On Tiny Shakespeare and
WikiText-2 \citep{merity2017}, three frozen predictors per corpus
map the previous 32 bytes to 256 scores. Each predictor concatenates
32 learned 16-dimensional embeddings, applies an affine map and $\tanh$
to produce a hidden row $h_i\in\R^{256}$, then uses an affine readout
with weights $O$ and bias $b$. We select the best validation checkpoint
during 30,000 Adam updates. These predictors have twice the hidden width
of those in Section~\ref{sec:gr64}.

We freeze all predictor weights and biases. We pair consecutive principal
directions of the centered training rows in decreasing order of variance,
forming $U_j\in\R^{256\times2}$. We learn only the 128 lines, one per
plane. For $u_j=(\cos\theta_j,\sin\theta_j)^\top$, the ideal projection
formula uses the uncentered row $h_i$. The scores and mean
negative log probability of the observed bytes $y_i$ are
\begin{align}
 a_i &=h_i\Big(\sum_{j=1}^{128}U_ju_ju_j^\top U_j^\top\Big)O+b,
 \label{eq:larger-language-projector}\\
 F(\theta)&=\frac1n\sum_{i=1}^n
 \Big(\log\sum_{k=0}^{255}\exp a_{ik}-a_{iy_i}\Big).
 \label{eq:larger-language-loss}
\end{align}
For the certificate in Appendix~\ref{app:larger-language}, let
$H_{ij},O_{jk}\in\R^2$ be the stored coordinates of hidden row $i$
and readout column $k$ in plane $j$. We use \eqref{eq:larger-language-loss} with
\[
 a_{ik}=A_{ik}+\sum_{j=1}^{128}(H_{ij}^{\top}u_j)(O_{jk}^{\top}u_j).
\]
The stored offset $A$ is the uncompressed score matrix minus the computed
product of the hidden and readout matrices in the full principal basis.
In exact arithmetic $A_{ik}=b_k$. Rounding makes it vary slightly by row.

The quiver has 128 isolated vertices, each with internal dimension one
and framing dimension two. The common readout couples all 128 factors
of $(\mathbb{RP}^1)^{128}$ in the loss. The lifted space is $(S^1)^{128}$.

We divide Shakespeare into contiguous training, validation and test
sets in proportions $80\%$, $10\%$ and $10\%$. For WikiText-2 we use
the official splits of the raw text. No context crosses a split boundary
or, on WikiText-2, an article boundary. Each corpus supplies 32,768
distinct training positions, 4,096 validation and 16,384 test targets.
Contexts can overlap. The held-out pools
were also used in earlier development.

For each predictor we reuse the same four random initial sets of lines
in both chart orientations, $0$ and $\pi/8$. Choosing the component of
larger magnitude as denominator gives $|z_j|\le1$ initially. We match
the initial models and the minibatches of 256 draws with replacement
across methods. For chart center $p_j$, ratio
$z_j=\tan(\theta_j-p_j)$ and sampled angular derivative $\widehat g_j$,
ordinary SGD gives
\begin{equation}
 z_j^+=z_j-\eta_t\widehat g_j/(1+z_j^2).
 \label{eq:larger-flat-update}
\end{equation}
The switching variant replaces $(p_j,z_j^+)$ by
$(p_j+\pi/2,-1/z_j^+)$ for $|z_j^+|>1.5$. The intrinsic variants
normalize a tangent step on each circle. We run 20,000 updates with
$\eta_t=\eta_0(1+t/1000)^{-3/4}$. We choose $\eta_0$ at orientation zero
by median validation loss after 5,000 updates from two separate initial
conditions and reuse it after rotation. We test $\{.1,.3,1\}$ for SGD
and $\{.001,.01,.1\}$ for Adam with parameters $(.9,.999,10^{-8})$.

\begin{table}[!htbp]
\centering
\small
\begin{tabular}{@{}lrrrrrr@{}}
\toprule
&\multicolumn{3}{c}{Tiny Shakespeare}&\multicolumn{3}{c}{WikiText-2}\\
\cmidrule(lr){2-4}\cmidrule(l){5-7}
Method & Loss & Perplexity & Accuracy & Loss & Perplexity & Accuracy\\
\midrule
Fixed SGD & 2.61919 & 13.7247 & 32.079\% & 2.24294 & 9.4210 & 37.772\%\\
Fixed Adam & 2.61353 & 13.6471 & 32.294\% & 2.23338 & 9.3313 & 38.029\%\\
Switching SGD & 2.59237 & 13.3614 & 32.531\% & 2.21923 & 9.2003 & 38.401\%\\
Intrinsic or lifted & 2.56251 & 12.9683 & 33.327\% & 2.21774 & 9.1865 & 38.409\%\\
\bottomrule
\end{tabular}
\caption{We average test loss in nats (natural logarithm units) per byte
over four initializations and two orientations, then over the three
predictors. Perplexity is the exponential of this average. Accuracy is the percentage
of targets for which the highest-scoring byte is correct.}
\label{tab:larger-language}
\end{table}

The lifted update lowered test loss relative to fixed SGD in all 48
paired comparisons (Table~\ref{tab:larger-language}). The mean reductions
per predictor were $.02435,.06908,.07663$ nats per byte on Shakespeare
and $.02579,.02654,.02329$ on WikiText-2.
On Tiny Shakespeare, perplexity fell by $5.51\%$ and accuracy rose by
$1.25$ percentage points. On WikiText-2 the corresponding changes were
$2.49\%$ and $0.64$ percentage points. Ordinary switching lowered test
loss in 47 of 48 pairs.
For each predictor we also continued the fixed run with the largest
training loss gap relative to the lift. After 250 full-batch steps we
branched from the same model for 500 further accepted steps per method,
using Armijo backtracking.
The lifted method lowered test loss in all six comparisons with fixed-chart descent.
On the first Shakespeare predictor accuracy fell from $32.31\%$ to
$31.70\%$ despite the lower loss.

\paragraph{Where can we prove divergence?}
At the end of each fixed-chart continuation we selected the three
coordinates of largest magnitude. This gave 18 candidate chart boundaries.
For each candidate we fixed the corresponding line at its missing
direction and optimized the other 127 angles.
Appendix~\ref{app:larger-language} verifies regions of divergent
Euclidean gradient flow in eight of nine Shakespeare cases and all
nine WikiText-2 cases. One test was inconclusive. The verified regions
require a coordinate of magnitude greater than $2.19\times10^{16}$,
whereas the largest magnitude over the six selected fixed SGD runs and
continuations was $12.51$. Thus for each of the six objectives we have
a region of initial conditions from which Euclidean gradient flow must
diverge. The recorded iterates lay outside these regions. Their eventual
behavior remains open, and being outside does not imply convergence.

\subsection{Measured feature pairs and full networks}
\label{sec:long-learning}

We test the divergence criterion on selected feature pairs and train
both layers of \eqref{eq:quiver-predictor} on all features.

\begin{table}[!htbp]
\centering
\small
\setlength{\tabcolsep}{4pt}
\begin{tabular}{@{}lrrrrrrr@{}}
\toprule
&\multicolumn{3}{c}{Feature pairs}&\multicolumn{4}{c}{Full network}\\
\cmidrule(lr){2-4}\cmidrule(l){5-8}
& Eligible & Fixed & Intrinsic & \multicolumn{2}{c}{At tolerance}
 &\multicolumn{2}{c}{Test MSE}\\
Dataset & pairs & loss & loss & Fixed & Intrinsic & Fixed & Intrinsic\\
\midrule
Wine & 24/78 & .317431 & .050034 & 1/16 & 16/16 & .001083 & .000995\\
WDBC & 257/435 & .376197 & .011255 & 0/16 & 16/16 & .084515 & .083698\\
Diabetes & 16/45 & .474284 & .052194 & 4/16 & 16/16 & .307792 & .307614\\
Air Quality & 6/10 & .284698 & .042081 & 14/16 & 16/16 & .737844 & .737844\\
\bottomrule
\end{tabular}
\caption{The left panel counts feature pairs passing the covariance test
and reports training loss divided by the covariance trace for one selected
pair per dataset. The right panel counts runs reaching a gradient norm of
at most $10^{-6}$ in the path metric and reports median test MSE per
coordinate. Fixed uses Euclidean descent in the initial chart. The two
intrinsic implementations agree to the precision shown.}
\label{tab:long-learning}
\end{table}

We use the scikit-learn 1.9.1 releases of
\href{https://scikit-learn.org/stable/modules/generated/sklearn.datasets.load_wine.html}{Wine},
\href{https://scikit-learn.org/stable/modules/generated/sklearn.datasets.load_breast_cancer.html}{Wisconsin Diagnostic Breast Cancer} (WDBC)
and \href{https://scikit-learn.org/stable/modules/generated/sklearn.datasets.load_diabetes.html}{Diabetes}
(\texttt{scaled=False}), and the five sensor responses in
\href{https://archive.ics.uci.edu/dataset/360/air+quality}{Air Quality}
\citep{devito2008}. We discard rows with missing or nonfinite sensor
responses, including the missing-value code $-200$. The training,
validation and test sets have sizes $106/36/36$, $341/114/114$, $265/88/89$
and $5394/1798/1799$, respectively. The first three splits are random,
stratified by class for Wine and WDBC. Air Quality uses chronological
order. We center by training means and retain relative feature scales.

We order each pair by increasing variance and require
$c>a>0$ and $b/\sqrt{ac}\ge .3$ in the training covariance.
We illustrate the test with total phenols and flavanoids, mean and worst
radius, LDL and total serum cholesterol (\texttt{s2}, \texttt{s1}), and sensors
\texttt{S1(CO)} and \texttt{S5(O3)}, respectively.

\begin{proposition}[Random slopes for measured feature pairs]
\label{prop:measured-probability}
For each of the 303 pairs satisfying the covariance test in
Table~\ref{tab:long-learning}, fix the training covariance and draw
$z_0\sim\mathcal N(0,1)$. Under Euclidean gradient flow the minimum
divergence probability across these pairs is $16.33\%$ to two decimal
places. For 258 pairs the probability exceeds $30\%$. For the four
selected pairs in table order the probabilities are $27.34\%$,
$23.55\%$, $18.87\%$ and $28.96\%$, respectively, to two decimal places.
\end{proposition}

Appendix~\ref{app:measured-probability} computes these probabilities
for fresh initial slopes. Of the 258 pairs above $30\%$, 228 come from WDBC.
For each of the four selected pairs we deliberately started all three
methods at $z_0=(-1+z_-)/2<z_-$, where Proposition~\ref{prop:projection-divergence}
guarantees divergence of fixed-chart descent. We ran 100,000 full-batch
updates with step $.1$ on the trace-normalized loss. The two intrinsic
methods came within $10^{-12}$ of the optimal loss in at most 93 steps
on each of the four pairs.

For the full networks, we divide all features by the square root of
their average training variance and use input blocks of sizes
$6+7$, $10+20$, $4+6$ and $2+3$ in the supplied feature order.

We optimize mean squared vector error and report MSE per coordinate.
We choose step bounds from $\{.1,.35,1.2,4\}$ by mean validation error
over four initial conditions. We switch charts when a coordinate exceeds
$1.6$ in magnitude. For each dataset we run full-batch descent from
16 new initial conditions shared across methods. Armijo backtracking halves the step until
the loss decreases by at least $10^{-4}$ times the predicted linear
decrease. We allow 100,000 accepted steps for Wine and 20,000 for each
other dataset. Both intrinsic methods and Euclidean descent with chart
switching reached the gradient tolerance in all 64 runs. Fixed-chart
descent reached it in 19 of 64 (Table~\ref{tab:long-learning}). The median
test errors for Euclidean switching agree with the intrinsic methods
to six decimal places.

On Wine, the median Euclidean norm of the fixed-chart weights grew
from $21.48$ after 500 steps to $53.46$ at 20,000 and $79.18$ at the
final checkpoint. One run reached tolerance at step 20,166. In all
15 others the norm increased at every recorded checkpoint from 20,000
through 100,000 steps. In 11 it grew from $52$--$56$ to $77$--$84$.
The matched compact endpoints for these 11 runs had finite norms of
about 449 to 8,816 in the original charts. Thus the observed growth is also consistent with slow
progress toward finite weights. The proof for the selected pairs
leaves divergence of the full network open.

\section{Discussion}

As the line in Figure~\ref{fig:mechanism} approaches the vertical,
the loss derivative in the slope tends to zero. At the vertical,
the derivative in the reciprocal coordinate is $-5$. This distinction explains
why the regression network in part~(ii) of the \DivThm{} can
still improve after all its output weights diverge. The statistic
$\Gamma$ computed before training determines both the direction of
divergence and the derivative $\Gamma/(2m^2)$ in each reciprocal
coordinate at the limit, with the products $a_jv_j$ and $u$ fixed.

What does compactification change in practice? In BoolQ run 16,
the coordinate $b_1/b_2$ diverges under Euclidean gradient flow.
The reciprocal $b_2/b_1$ passes smoothly through zero under the
path-metric flow. A chart change preserves the current model but changes
the next Euclidean step. In the paired SGD experiment, switching charts
alone recovered nearly the entire improvement in held-out error.
In the original neuron coordinates of Section~\ref{sec:gr64}, the
optimal subspace already has finite coordinates. Here a unit change
in the graph matrix can move the subspace very little. A single
chart change improved reconstruction, and using the Grassmann
metric reduced the error further.

The distinction between a proof of divergence and an early warning
is especially important for prediction. For paired principal directions,
one loss comparison certifies divergence of gradient flow restarted at
each of 96 saved matrices in exact principal coordinates. For next-byte
prediction, every verified region lies far beyond the observed coordinates.
Can we certify divergence from a recorded checkpoint of a coupled
prediction model while its coordinates are still moderate?

\paragraph{Reproducibility.}
The Lean formalization, code for the synthetic experiments, numerical
verification scripts and records underlying Tables~1--4 are available at
\url{https://github.com/lau-bu/quiver-learning-dynamics/releases/tag/v1.0}.
The README explains how to rerun the synthetic experiments and check
the real-data results against the saved records. Paths in the appendices
are relative to \nolinkurl{experiments/}. The release omits the raw hidden
vectors and the full coefficient arrays.
\acks{I thank Boston University for providing cloud computing resources.
I used AI tools to help design and run the experiments, prepare the manuscript,
and formalize proofs in Lean (see \citealp{lau2026verification} for the
interactive verification map). I have no competing interests to declare.}
\appendix
\section{Verification for BoolQ run 16}
\label{app:boolq-proof}

\paragraph{Interval arithmetic.}
Here and in Appendix~\ref{app:gr64} we take stored binary64 inputs
(including projected fitting rows) and decimal bounds as exact.
We round interval bounds outward. For finite binary64 products and
sums rounded to nearest, including fused operations, the rounding error
for $t$ is at most $u|t|+2^{-1022}$ with $u=2^{-53}$. Since $(1+u)^{2l}-1\le4lu$
for the lengths used, we allow $8(l+1)(2^{-52}\sum_i|a_ib_i|+2^{-1022})$
for a length-$l$ dot product of interval centers (at most $2l$ operations).
We propagate input radii separately.
We evaluate $\tanh$ monotonically at endpoints using
$\operatorname{sign}(t)(1-e^{-2|t|})/(1+e^{-2|t|})$. Subtracting
multiples of $\log 2$ enclosed at 160 bits with Arb \citep{johansson2017arb}
reduces the exponent to $[-1/2,1/2]$, where the degree-18 Taylor
remainder is at most $e^{1/2}2^{-19}/19!<2^{-72}$. The scripts
\nolinkurl{start16_certificate.py} and \nolinkurl{start16_compact.py}
in \nolinkurl{evidence/records/language/} reproduce these bounds.

\paragraph{The field in both representations.}
Let $\mathbb E$ denote the average over the fitting rows $(x,y,\xi,\zeta)$.
For $q=(\sin\theta,\cos\theta)^\top$ we define $Y_q=q_1x+q_2y$,
$U_q=q^\top\tanh(qY_q)$ and $m(\theta)=\mathbb E[Y_q^2-(Y_q-U_q)^2]$.
We also set $(p,u)=-\mathbb E[\binom{x}{y}(\xi,\zeta)]$, $k=p^\top q$,
$g=u^\top q$, $(H,h,J)=\mathbb E[(\xi^2,\xi\zeta,\zeta^2)]$.
To within $10^{-6}$ per entry, we obtain $p=(.511629,.054738)^\top$,
$u=(.199889,.196772)^\top$ and $(H,h,J)=(1.176094,.470551,.907434)$.
Reflecting the second coordinate of the normalized root frame
$(\alpha,-\beta,d)$ gives $r=(\alpha,\beta,d)^\top$. By~\eqref{eq:root-reduction},
the MSE and negative root gradient are
\begin{equation}
 \mathcal L=\tfrac14(\mathbb E[x^2+y^2+\xi^2+\zeta^2]-r^\top Cr),\quad
 C=\begin{pmatrix}m&k&-g\\ k&H&-h\\ -g&-h&J\end{pmatrix},\quad
 \mathcal G=\tfrac12(I-rr^\top)Cr.
 \label{eq:boolq-loss}
\end{equation}
In the fixed chart, $R=1+z^2$, $q=(z,1)/\sqrt R$, $s=a\sqrt R$,
$D=1+s^2+w^2$, $r=(s,w,1)/\sqrt D$. With $M=Rm$, $P=M'(z)/2$,
$K=p_1z+p_2$, $G=u_1z+u_2$, we have $r^\top Cr=N/D$ for
$N=Ma^2+2a(Kw-G)+Hw^2-2hw+J$. We write
$(Z,A,\Omega)=-2D^2\nabla_{z,a,w}\mathcal L$. Differentiation gives
\begin{equation}
\begin{aligned}
 Z&=(Pa^2+a(p_1w-u_1))D-za^2N,\\
 A&=(Ma+Kw-G)D-RaN,\qquad
 \Omega=(Ka+Hw-h)D-wN .
\end{aligned}
\label{eq:boolq-field}
\end{equation}

For $Y=zx+y$, $t=Y/R$, $e=Y-z\tanh(zt)-\tanh t$ we enclose
$M=\mathbb E[Y^2-e^2]$ and $P=\mathbb E[Yx-ee']$ using
$t'=(x-2zt)/R$ and
$e'=x-\tanh(zt)-z(1-\tanh^2(zt))(t+zt')-(1-\tanh^2 t)t'$.
On $I=[\arctan(.09),3\pi/4]$ we obtain
\begin{equation}
 .55<m<1.32,\quad
 m_\theta(\min I)/2>.080,\quad m_\theta(\max I)/2<-.270 .
 \label{eq:boolq-arc}
\end{equation}
To bound $M/R$ from below, we first use $z=\tan\theta\in[.09,1]$.
At $\theta=\pi/4$ we interchange $x$ and $y$ and use $z=\cot\theta$,
which decreases from $1$ to $-1$.
We begin with 32 equal intervals in each chart and bisect any interval
on which the bound remains unverified. This gives 39 and 32 intervals,
respectively. At the left endpoint $m_\theta/2=P-zm$ in the first
chart. At the right endpoint $m_\theta/2=-(P-zm)$ in the second.
Finally,
$m\le\mathbb E[Y_q^2]\le\max(\mathbb E[x^2],\mathbb E[y^2])
+|\mathbb E[xy]|<1.32$.

\paragraph{Entry and invariance under Euclidean flow.}
\label{app:boolq-tail}
We divide the $z$ interval $[.09,.70]$ into 128 equal parts. On each
face of $B$ where $a$ attains a bound, we substitute that affine bound
and subdivide the relative position of $w$ between its bounds into
128 equal parts. On the other two sloping faces we interchange $a$ and
$w$. To bound $Z/a$, we collect powers of $a$ and use its full allowed
range in each $(z,w)$ box. After multiplying the inward derivatives
of the four defining inequalities by $2D^2$, we obtain
\begin{equation}
\begin{array}{c|cc}
 &\text{lower face}&\text{upper face}\\ \hline
 a&A+.700Z>.037&.750Z-A>.354\\
 w&\Omega-.480Z>.033&2.200Z-\Omega>.419
\end{array}
\qquad Z/a>.427\quad\text{on }B .
\label{eq:boolq-face-bounds}
\end{equation}
The field points inward on the four sloping faces, and
$\dot z\ge .427(.25)/(2\max_B D^2)>0$ since $a\ge.25$.
Thus the only exit is at $z=.70$, reached in finite time with $w\ge1.001$.

In $T$, $k>.33$ and $g>.19$ by their minima at the endpoints of
$[\arctan(.70),\pi/2]$. At $a=0$, $A=(Kw-G)D>0$ since $K>G$.
At $z=.70$, $M\in[1.16896769,1.16896770]$ and
$P\in[.84435394,.84435395]$. Write $Z=aP_3(a,w)$.
In descending powers of $a$ the four coefficients of $P_3$ exceed
$.439$, $.184w+.173$, $.021w^2+.658w+.209$ and $.311(w^2+1)$.
Hence $Z\ge0$ even at $a=0$. At $w=1$,
\[
 \Omega=ks^3+(H-h-m)s^2+2gs+H-J
 >s(.33s^2-.615s+.38)+.26>0 .
\]
These inward or tangent inequalities guarantee invariance even at
corners. Indeed, for $X=(z,a,w)$, the nearest-point projection $\Pi$
onto $T$ and the field $f=-\nabla\mathcal L$ satisfy
$\langle X-\Pi X,f(\Pi X)\rangle\le0$. Since
$\nabla\|X-\Pi X\|^2=2(X-\Pi X)$, local Lipschitz continuity gives
$\frac{d}{dt}\|X-\Pi X\|^2\le C\|X-\Pi X\|^2$ on each compact time
interval. Gronwall's inequality keeps this distance zero for every
trajectory initially in $T$.

On $T$, $hw(s^2+w^2-1)\ge.47s^2$ since $h>.47$ and $w\ge1$. With $m>.55$,
\[
 -2D^{3/2}\mathcal G_d
 =(m-J)s^2+(H-J)w^2+2ksw+(gs+hw)(s^2+w^2-1)
 \ge .11s^2+.26w^2.
\]
The bound persists at limits with $d>0$. At $d=0$ we have
$\alpha,\beta\ge0$, $\alpha^2+\beta^2=1$. Thus
$\mathcal G_d=-(g\alpha+h\beta)/2\le-.095$, the loss derivative
in the unit direction of decreasing $d$. If also $\beta=0$,
$\mathcal G_\beta=k/2>.165$. Since $d^{-1}=\sqrt D\le1+z^2+a^2+w^2$,
Proposition~\ref{prop:tree-divergence}(i) applies.

\paragraph{Crossing under compact flow.}
\label{app:boolq-crossing}
Until $d$ reaches zero we use $s=\alpha/d$, $w=\beta/d$.
The weight of the angular component in \eqref{eq:path-weights} is
$1+\alpha^2=(1+2s^2+w^2)/D$. Thus \eqref{eq:boolq-loss} gives
\begin{equation}
\begin{aligned}
 2\dot s&=(m-J)s+kw-g+s(gs+hw),\\
 2\dot w&=(H-J)w+ks-h+w(gs+hw),\\
 2(1+2s^2+w^2)\dot\theta&=s(m_\theta s/2+k_\theta w-g_\theta).
\end{aligned}
\label{eq:boolq-compact-flow}
\end{equation}
Both recorded models satisfy
$\theta\in I$, $s\ge0$, $w\ge.715$, $s+.46w\ge1.01$.
On $I$, $k>.10$ and $0<g\le.175+.4k$ by the endpoint values and the
coefficients of $g-.4k$. At the left and right endpoints
$k_\theta w-g_\theta$ is positive and negative, respectively.
By~\eqref{eq:boolq-arc} the angular field points inward or is tangent.
At $s=0$, $w\ge1.01/.46>2.15$ gives $kw>g$.
On $s+.46w=1.01$ we have $1.01s<1$. Substituting the upper bound
on $g$ leaves coefficient $w+.46s+.4(1.01s-1)>0$ for $k$, so
\[
 2(\dot s+.46\dot w)\ge
 -.358s+.46(.268)w+.10(w+.46s)+.215(1.01s-1)+.47(1.01w-.46)>.003,
\]
by checking the affine bound at $w=.715,1.01/.46$.
For $.715\le w\le1$, $s\ge.55$ gives
$2\dot w\ge.268(.715)+.10(.55)-.471(1-.715^2)>.016$.
This proves invariance until $d=0$. Once $w\ge1$,
$2\dot w\ge .268w+.47(w^2-1)$, whose lower bound has integrable
reciprocal at infinity. The compact flow exists globally. If $d$ stayed
positive up to and including this finite time bound, $w=\beta/d$ would
remain bounded, a contradiction. At $d=0$, $\dot d=-(g\alpha+h\beta)/2<0$.
There $\beta>0$, since arrival from positive values precludes
$\beta=0$ with $\dot\beta=k/2>0$.

\paragraph{Fixed-chart SGD.}
\label{app:boolq-sgd}
Let $X_j=(z_j,a_j,w_j)$ and $V=a^2+w^2$.
We claim $\mathbb P(X_j\in T\text{ eventually and }w_j\not\to+\infty)=0$.
For an update $\Delta X=\eta f$ with a fresh uniform minibatch and
sampled field $\widehat{\mathcal G}$,
\eqref{eq:root-drift} gives
\[
 \Delta V=-2\eta d\,\widehat{\mathcal G}_d+\eta^2(f_a^2+f_w^2),
 \qquad \Delta w=\eta d\,\widehat{\mathcal G}_\beta .
\]
Bounded sampled sphere gradients yield $|f_a|\le C\sqrt R$,
$|f_w|\le C$ and $|f_z|\le C/\sqrt R$, as
$\|\partial_z q\|=1/R$ and $\|\partial_z r\|\le d|az|/\sqrt R\le1/\sqrt R$.
Squaring the $z$ update gives $R_n=O(1+t_n)$, $t_n=\sum_{j<n}\eta_j$.
Since $t_n=O(n^{1/4})$, $\sum\eta_j^2R_j<\infty$, so summing $\Delta V$
gives $V_n\le V_0+Ct_n+C\sum_{j<n}\eta_j^2R_j=O(1+t_n)$.
As $D\le1+RV$, $d_j\ge c/(1+t_j)$ for some $c>0$ and
$\sum_{j<n}\eta_jd_j\ge c\log(1+t_n)\to\infty$.

Replacing $\widehat{\mathcal G}$ by its conditional mean $\mathcal G$
changes the linear partial sums by almost surely convergent martingales
since $d_j$ is determined before sampling and the conditional variances
are bounded by $C\eta_j^2$ with $\sum\eta_j^2<\infty$. On paths eventually in $T$, uniform
negativity of $\mathcal G_d$ gives $V_j\to\infty$, hence $d_j\to0$.
For each integer $M\ge2$, $\mathcal G_\beta$ is uniformly positive at
late steps with $w\le M+1$ by compactness and $\beta=dw$.
Thus $w$ exceeds $M+1$ arbitrarily late. A late downcrossing of $M+1$
leaves $w>M+3/4$ since individual steps vanish. Positive drift and
martingale fluctuations below $1/4$ then preclude reaching $M$ before
exceeding $M+1$ again. This holds almost surely for all such $M$.
The set $B\cup T$ need not be invariant under SGD. From the initial
condition of run 16 with $\eta_0=.3$, the first minibatch consists
entirely of fitting row six with probability $7544^{-128}$. This gives
$z_1\in(.1595,.1596)$ and $w_1\in(.6601,.6602)$, placing $X_1$ outside
$B\cup T$.

\paragraph{Protocol.}
\label{app:boolq-protocol}
We group passages after case folding and whitespace normalization
before splitting them into fitting and tuning sets. The prompt contains
the passage, the question and the cue \texttt{Answer (yes or no):}
on successive lines. We truncate only the passage to fit 512 tokens.
We use the columns
of $Q$ in the factorization $QR$ of a Gaussian $896\times64$ matrix
(seed 87401), with $Q^\top Q=I$ and $R$ upper triangular with positive
diagonal. We sample the initial frames independently and uniformly.
The switching methods change charts when an entry exceeds $1.6$ in
magnitude. The intrinsic method also switches if a pivot denominator
has magnitude below $10^{-12}$. For each method we choose the initial
step from $\{.1,.3,1\}$ by mean tuning MSE after 3,000 steps
(seeds 87501 and 87502). Evaluation uses seeds 87601 through 87616.
In the order fixed-chart, switching and
path-metric SGD, the selected steps are $(.3,.1,.1)$ for $n=4$, $(1,.3,.1)$
for $n=8,32$ and $(1,1,.3)$ for $n=64$.

\paragraph{Fresh projections of fixed features.}
\label{app:projection-generic}

\begin{corollary}[Random projection of a fixed dataset]
\label{cor:generic-projection}
Let the tree in Proposition~\ref{prop:tree-divergence}(ii) have
$q\ge2$ root inputs. Let $T\in\R^{N\times d}$ be a centered fitting matrix
and $\Sigma=T^\top T/N$.
Suppose the number $r$ of projected coordinates equals the total input dimension of this tree and
$\operatorname{rank}[E,\Sigma E]=2r$ for some $E\in\R^{d\times r}$.
Then the conclusions of Proposition~\ref{prop:tree-divergence}(ii)
hold almost surely for a fresh orthonormal projection onto $r$
directions drawn by Gaussian QR and normalized as in Section~\ref{sec:boolq-reconstruction}, in exact arithmetic.
\end{corollary}

\begin{proof}
We partition the matrix of orthonormal directions as $A=[P,Q]\in\R^{d\times r}$,
where $Q$ contains the $q$ root directions. Then $X=TP/c$, $H=TQ/c$ and $c^2=\tr(A^\top\Sigma A)/r$.
The orthonormal frame has a density in local coordinates by the smooth QR
change of variables with positive diagonal. Almost surely
$[A,\Sigma A]$ has rank $2r$, since before orthonormalization a maximal
minor is a nonzero polynomial by the witness $E$, and the basis change
preserves rank.

For $B=P^\top\Sigma Q$, $G_0=Q^\top\Sigma Q$, varying $Q$ by $\Delta$
perpendicular to $A$ gives
$\delta B=P^\top\Sigma\Delta$ and
$\delta G_0=Q^\top\Sigma\Delta+\Delta^\top\Sigma Q$.
Since $R=(I-AA^\top)\Sigma A$ has full column rank,
$\Delta=R(R^\top R)^{-1}M$ gives $A^\top\Sigma\Delta=M$ for any
$M\in\R^{r\times q}$. Thus the map to $(P,B,G_0)$ has
surjective derivative, since variations of $P$ lift by rotations.
By the submersion theorem the map is locally a coordinate projection,
so its output has a density in local coordinates for $P$, all entries
of $B$ and the upper triangle of $G_0$. Replacing the last diagonal entry
of $G_0$ by $c^2=(\tr(P^\top\Sigma P)+\tr G_0)/r>0$ is invertible for fixed $P$.
Conditional on almost every $(P,c^2)$, $X$ is fixed and the entries of
$C=B/c^2$ and the upper triangle of $G=G_0/c^2$ except $G_{qq}$
jointly have a density.

In \eqref{eq:root-reduction}, $J/N=M_X+2u^\top Cb+b^\top Gb$
with $M_X=(\|Xu\|^2-\|Xu-\ell\|^2)/N$. On $D=\{b_q=0\}$,
$b=(\gamma,0)$, so $G_{qq}$ drops out. The maximum is positive
almost surely. If attained at $\gamma=0$, a maximizer on this slice
chosen using $X$ alone would force the first $q-1$ columns of $C$ to
be orthogonal to its fixed nonzero $u$.
The maximum on $D$ is convex in the remaining face coefficients as a
maximum of affine functions. The coordinate derivative argument of Proposition~\ref{prop:tree-divergence}(ii)
fixes $u\gamma^\top$ and $\gamma\gamma^\top$ simultaneously for all
maximizers, determining $(u,\gamma)$ up to common sign. The normal
derivative $2(\sum_i u_i C_{iq}+\sum_{j<q}\gamma_jG_{jq})$ is a nontrivial
linear form of the unused coefficients, which still have a density
conditional on the face coefficients. Thus the derivative is nonzero
almost surely. The same invariant-region construction applies, and
we intersect over the finitely many pivot choices.
\end{proof}

For the $N=7,544$ cached BoolQ fitting rows, let $A_0,B_0$ be the first
two blocks of 64 raw columns. Then
$N^2\Sigma_{65:128,1:64}=N B_0^\top A_0-(B_0^\top\mathbf1)(\mathbf1^\top A_0)$.
The raw features are dyadic rationals. Modulo the prime $65537$, we
obtain determinant $39893$ for the right side by Gaussian elimination.
Since $N$ is invertible modulo this prime, the covariance block has
determinant $39893N^{-128}\equiv6629$. Hence this block is nonsingular
over $\R$, so the first $r$ coordinate vectors work as $E$ for every
$r\leq64$. Almost every fresh projection thus admits an open set
of divergent initial conditions, with no quantitative claim on its probability.
The recorded initial condition is covered by Corollary~\ref{cor:boolq-flow}.

\section{Hidden-vector reconstruction on \texorpdfstring{$\Gr(64,128)$}{Gr(64,128)}}
\label{app:gr64}

\paragraph{Verification of the paired charts.}
We center the stored features by their exact training mean.
For each approximate eigenpair $(d_i,w_i)$ of $C$, expansion in an
orthonormal eigenbasis places some eigenvalue within
$\|Cw_i-d_iw_i\|/\|w_i\|$ of $d_i$. The 128 outward enclosures have
successive gaps above $6\times10^{-5}$ for each predictor, fixing the
ordering. Summing even-indexed lower bounds and dividing by 128 gives
$b>.231901$. We interpret the saved pivots and graph entries $X$
in the exact eigenbasis and form the graph basis $Z$, using
$\sqrt{2\pm\sqrt2}/2$ for cosine and
sine of $\pi/8$ where needed. Projection minimizes each column residual,
so for any $64\times128$ matrix $B$ and coordinate vectors $e_i$,
\[
 128\ell(X)\le\sum_i\lambda_i\|(I-ZB)e_i\|^2.
\]
We fix $B$ at a numerical least-squares solution for $ZB\simeq I$.
Interval evaluation gives $\ell(X)<.064533$ without assuming that
$B$ solves the least-squares problem exactly.

\paragraph{Neuron charts.}
Let $W=[w_1,\ldots,w_{64}]$, $D=\diag(d_1,\ldots,d_{64})$,
$P_*=P_{V_*}$. The disjoint enclosures give $d_{64}>\lambda_{65}$,
so eigenbasis expansion gives
$\|(I-P_*)W\|_F\le\|CW-WD\|_F/(d_{64}-\lambda_{65})$.
For each pivot set $J$ a numerical inverse $H$ of the row restriction $W_J$ gives
\[
 \|I-H(P_*W)_J\|_F\le
 \|I-HW_J\|_F+\|H\|_F\|(I-P_*)W\|_F<.010 .
\]
Thus $\|I-H(P_*W)_J\|_2<1$, so $(P_*W)_J$ is invertible.
The columns of $P_*W$ form a basis of $V_*$ with invertible pivot projection.
The file \nolinkurl{evidence/records/language/reconstruction_gr64/certificates.json}
records the bounds for the 96 saved matrices and 24 pivot choices.

\paragraph{Training.}
We optimize $64L$, half the mean squared vector residual, using
256 uniform draws with replacement per step.
Let $C_B$ be their second moment about the training mean and let
$T=(I-QQ^\top)C_BQ$. If the graph basis has thin QR factorization
$A=QR$ with $A_J=I$, $A_K=X$ on the complementary rows $K$, then
$\langle T,dA\,R^{-1}\rangle_F=\langle T_K R^{-\top},dX\rangle_F$
gives the Euclidean descent direction $T_KR^{-\top}$.
For intrinsic SGD we compute the graph coordinates of $Q+\eta T$. In the lifted
implementation we orthonormalize its columns. Both yield the same subspace since
$(Q+\eta T)^\top(Q+\eta T)=I+\eta^2T^\top T$. The largest recorded
projector discrepancy was below $2.25\times10^{-12}$ in Frobenius norm.
For continued independent sampling the finite smooth losses and
schedule of Section~\ref{sec:boolq-reconstruction} satisfy
the \ConvThm{}. The proof of Corollary~\ref{cor:gr64} gives finitely many
critical subspaces for a simple spectrum. Thus intrinsic
SGD converges almost surely to one critical subspace in exact arithmetic.

We choose pivots by pivoted QR factorization of $Q^\top$ followed by
row swaps until all graph entries have magnitude at most $1.5$. We
switch if an entry exceeds 2 in magnitude or the pivot block is singular.
For each predictor and update rule, we choose the smallest $\eta_0$
whose median validation MSE after 2,000 steps from two initial
conditions is within $10^{-10}$ of the minimum.
We test $\{.25,.5,1,2,4,8\}/\lambda_1$ for SGD and
$\{.0001,.0003,.001,.003,.01,.03\}$ for Adam with parameters
$(.9,.999,10^{-8})$ and the same rate decay. We reuse the unrotated
PCA rates after rotation and the lifted rate in all intrinsic charts.
In neuron coordinates Adam and both Euclidean SGD rules were tuned
separately and selected the largest candidates.

\section{Regions of divergence for next-byte prediction}
\label{app:larger-language}

\paragraph{A sufficient condition.}
Let $F$ be a $C^2$ loss on a product of $B\ge2$ projective lines, lifted to angles
of period $\pi$. We use coordinates $z_j=\tan(\theta_j-p_j)$ with
$|\theta_j-p_j|<\pi/2$. After relabeling, we fix the first angle at
a chart endpoint $c=p_1+\sigma\pi/2$, $\sigma=\pm1$. We call the set
$\theta_1=c$ the missing face and write $V(y)=F(c,y)$ for the loss
there, with the remaining angles $y$ inside their charts.

\begin{proposition}[A minimum along a missing face]
\label{prop:language-boundary}
Let $y_*$ be a critical point of $V$ with positive-definite Hessian.
If $-\sigma\partial_1F(c,y_*)>0$, there are a compact neighborhood
$K$ of $y_*$ and a width $0<\delta<\pi/2$ such that all Euclidean gradient flows
in $z$ starting with $y\in K$ and $\sigma z_1\ge\cot\delta$ diverge
in norm. From these same models, gradient flow in the product angular
metric crosses the missing face in finite time.
\end{proposition}
\begin{proof}
Inside the transverse charts choose a closed ball of strict convexity
about $y_*$ on which $-\sigma\partial_1F(c,y)>0$. Let $K$ be a sublevel
of $V$ in this ball with level strictly between $V(y_*)$ and the minimum
on the sphere. Write $q=\nabla V$ and choose
$0<a\le\min_{\partial K}\|q\|$. The diagonal
matrix $D=\diag_{j\ge2}\cos^4(y_j-p_j)$ satisfies
$dI\preceq D\preceq I$ on $K$ for some $d>0$.
Uniform continuity gives $\mu>0$ and
$0<\delta<\pi/2$ such that for $y\in K$ and
$\theta_1=c-\sigma s$, $0\le s\le\delta$,
\[
 -\sigma\partial_1 F\ge\mu,\qquad
 \|\partial_yF-q\|\le da/2.
\]
Since $\sigma z_1=\cot s$, the strip $0<s\le\delta$ corresponds to
$\sigma z_1\ge\cot\delta$. In Euclidean flow $\sigma\dot z_1\ge\mu/(1+z_1^2)$ and
$\dot V=-q^\top D\partial_yF\le-d\|q\|^2/2<0$ on the lateral boundary.
These inward inequalities give a closed forward-invariant set without
critical points. The loss is bounded below by compactness, so part~(i) of the \DivThm{} applies.
For angular flow the same estimate holds with $D=I$ and
$\dot s=\sigma\partial_1 F\le-\mu$, giving a crossing time at most $s(0)/\mu$.
\end{proof}

\paragraph{Certifying the minimum.}
For \eqref{eq:larger-language-loss} we take the stored binary64 coefficients
$A_{ik},H_{ij},O_{jk}$ of Section~\ref{sec:larger-language} and chart centers
$p_j$ as exact real numbers. For each candidate $y_0$, let $T$ be the
transpose of a numerical inverse Cholesky factor of the transverse Hessian.
With $W(v)=V(y_0+Tv)$, interval bounds verify
\[
 \nabla^2 W(v)\succeq m I\quad(\|v\|\le r),\qquad
 \|\nabla W(0)\|\le\kappa<mr/4,\qquad m>0.
\]
The eigenvalue bound uses the smallest diagonal entry after subtracting
the sum of absolute off-diagonal entries in each row. Positivity
implies $T$ is invertible. At $\|v\|=r$ the increase over $W(0)$
is at least $mr^2/2-\kappa r>mr^2/4$. Thus the minimum is interior.
For $0<\varepsilon\le mr^2/8$ we take $K$ to be the image under
$v\mapsto y_0+Tv$ of $W\le W(0)+\varepsilon$ in this ball.
On its boundary, strong convexity gives
$\|\nabla W\|^2\ge2m(W-\min W)\ge2m\varepsilon$, so we can use
$a=\sqrt{2m\varepsilon}/\|T\|_F$.

\paragraph{Certifying the width.}
Set $M_{ij}=\|H_{ij}\|\max_k\|O_{jk}\|/2$.
Expanding $(H_{ij}^\top u_j)(O_{jk}^\top u_j)$ in
$\cos(2\theta_j),\sin(2\theta_j)$ bounds its first two
derivatives by $2M_{ij}$ and $4M_{ij}$. The Hessian of the logarithm of
the exponential sum is the probability-weighted mean score Hessian
plus the covariance of the score gradients. Subtracting the observed
score contributes at most another $4M_{ij}$ on the diagonal. By Cauchy--Schwarz,
\[
 |\partial^2_{j\ell}F|\le Q_{j\ell}
 =\frac1n\sum_i(4M_{ij}M_{i\ell}+8\mathbf1_{j=\ell}M_{ij}).
\]
We bound $-\sigma\partial_1F(c,y)$ below by $\nu>0$ and $D$ below
by $dI$ on the angular box about $y_0$ of radii $r\|T_{j,:}\|_2$.
Since $d>0$, shifting each transverse angle by a fixed multiple of $\pi$
places the whole box inside the transverse charts.
We evaluate the missing line as $(-\sin p_1,\cos p_1)$ up to sign,
avoiding rounding $p_1+\pi/2$. The proof works for
$\mu=\nu/2$ and any verified positive
$\delta\le\min\{1/4,\nu/(2Q_{11}),da/(2\|Q_{2:B,1}\|)\}$,
where $B=128$ and zero denominators impose no restriction.

We enclose all derivatives jointly over the 32,768 targets and 256
classes, rounding interval bounds outwards. The checks assume
round-to-nearest binary64 arithmetic, including fused operations,
with explicit summation and underflow bounds and no reduced-precision
matrix products. Trigonometric bounds use 160-bit Arb arithmetic
\citep{johansson2017arb}. Exponentials use interval reduction to
$[-1/2,1/2]$ and a degree-18 Taylor polynomial with remainder bounded
by $2^{-72}$, with a checked fallback for wider intervals. The tests
verify 17 regions, all with $\cot\delta>2.19\times10^{16}$.
For Shakespeare predictor 31001, factor 21 (zero-based), the bounds
did not establish positive definiteness on the chosen box.
In \nolinkurl{evidence/records/language/larger_replication/},
\nolinkurl{theorem_checks.json} records all 18 tests and the hashes of
the coefficient arrays. The file \nolinkurl{VERIFICATION_METHOD.md}
gives the arithmetic derivation.

\paragraph{Ordinary switching SGD.}
For the switching rule following \eqref{eq:larger-flat-update}, the
angular gradient tends to zero almost surely under the following conditions. Suppose sampled
angular gradients are conditionally unbiased and uniformly bounded,
and positive deterministic steps have divergent sum and summable squares. Chart changes leave angles
unchanged modulo $\pi$, and the stored ratios stay within $1.5$.
Before changing charts, Taylor expansion of $\arctan$ gives the local angular increment
$\Delta_j=-\eta_t(1+z_j^2)^{-2}\widehat g_j+O(\eta_t^2)$ uniformly.
Thus the expected decrease conditional on the past is at least
$(1+1.5^2)^{-2}\eta_t\|\nabla F\|^2-O(\eta_t^2)$.
Since $\|\Delta\|=O(\eta_t)$, the summability and excursion arguments
of the \ConvThm{} give convergence of the loss and
vanishing angular gradient almost surely, with point convergence for
a finite critical set.

\section{Two further families with generic divergence}
\label{app:generic-extensions}

We use the definition of generic data in Section~\ref{sec:divergence}.
For each nonnegative squared loss $L$ below, the energy estimate in the
\DivThm{} gives $\|\xi(t)-\xi(0)\|\le\sqrt{tL(\xi(0))}$ for the full
parameter vector $\xi$, so Euclidean gradient flow exists for all time.

\begin{proposition}[Two supervised outputs]
\label{prop:generic-two-outputs}
For any $N\geq1$ fixed inputs, let a $C^2$ network produce a feature
matrix $B(\theta)\in\R^{N\times k}$ with one row per input and a column
of ones. Suppose $\theta$, $a\in\R^k$ and $w\in\R^q$ follow Euclidean gradient flow for
$L=(\|h-y\|^2+\|hw^\top-Y\|_F^2)/2$, where $h=B(\theta)a$.
For generic targets $(y,Y)\in\R^N\times\R^{N\times q}$, $q\geq1$,
there is a nonempty open set of initial conditions for which
$\|w\|\to\infty$ and $h\to0$. The limiting loss strictly exceeds the
loss at some finite weight vector.
\end{proposition}

\begin{proof}
Let $K$ be the closure of all $rd^\top$ with $r=B(\theta)c$ and $\|d\|=1$.
We denote the Frobenius inner product by $\langle\cdot,\cdot\rangle_F$.
Nearest matrices exist by closedness and satisfy $\|Z\|_F\le2\|Y\|_F$
since $0\in K$. For almost every $Y$ the nearest $Z$ is unique. Indeed the finite
convex function $\max_{Z\in K}(\langle Y,Z\rangle_F-\|Z\|_F^2/2)$ has
all coordinate derivatives almost everywhere by one-dimensional convexity
and Fubini. Each maximizing affine function touches it from below, so its
coefficients must equal these derivatives. The nearest matrix is nonzero
if any column mean of $Y$ is nonzero, since $K$ contains all matrices
with identical rows. For each nonzero $Z$, the condition $y^\top Z=0$
defines a proper subspace. Thus $y^\top Z\ne0$ for every nearest $Z$
on a set of full measure by Fubini. The set is open by the bound on
nearest matrices and passage to convergent subsequences.

For $w\ne0$, we write $\rho=\|w\|$, $d=w/\rho$, $r=\rho h$ and
$m=(\operatorname{dist}(Y,K)^2+\|y\|^2)/2$. Since $\|y^\top rd^\top\|=|\langle y,r\rangle|$, compactness of
bounded closed subsets of $K$ gives $b,\delta>0$
such that $\|rd^\top-Y\|_F^2\leq\operatorname{dist}(Y,K)^2+2\delta$ implies
$|\langle y,r\rangle|>2b$. For $0<e<\min(\delta,b)$ we define
$S=\{\rho\geq1,\ \langle y,r\rangle\leq-b,\ L\leq m+e\}$. Since
\[
 L=(\|rd^\top-Y\|_F^2+\|y\|^2)/2-\langle y,r\rangle/\rho+\|r\|^2/(2\rho^2),
\]
we have $\langle y,r\rangle<-2b$ on $S$ and $\rho=1$ would imply
$L\ge m+b>m+e$. Thus descent preserves $S$. To obtain interior points,
we approximate a nearest matrix by an attainable $rd^\top$ with
$\|rd^\top-Y\|_F^2<\operatorname{dist}(Y,K)^2+2e$, choosing the common
sign so that $\langle y,r\rangle<0$. We take $a=c/\rho$
and $w=\rho d$ for sufficiently large $\rho$.
Every nearest matrix is a nonzero limit of rank-one matrices, hence has
rank one. Choosing its factors with $\langle y,r\rangle>0$ gives loss
below $m$ at sufficiently large fixed $\rho$, as do close attainable pairs.
Finally $a^\top\nabla_a L=h^\top\nabla_h L$, so the terms from $hw^\top$ cancel in
$\frac12\frac{d}{dt}(\|w\|^2-\|a\|^2)=\|h\|^2-\langle y,h\rangle\geq b/\rho$.
Its lower bound has infinite integral by the growth estimate. Thus
$\rho\to\infty$ and $h\to0$ since $r$ is bounded. The limiting
loss is at least $m$ by the displayed formula.
\end{proof}

\begin{proposition}[Deep networks with a fixed reference]
\label{prop:generic-reference}
Let $g_\theta(x)$ be scalar and jointly real analytic on $\R^P$ times
a connected open input domain. Suppose its differences from one fixed member
span an infinite-dimensional vector space of functions. For $N>P$,
fix a generic reference $\theta_0$. For generic data $(X,y)$ with
$X=(x_1,\ldots,x_N)$, consider Euclidean gradient flow in $a,\theta$ for
half the sum of squared errors of $a(g_\theta-g_{\theta_0})$.
There is a nonempty open set of initial
conditions from which $|a(t)|\sim(3\kappa t)^{1/3}$ for some $\kappa>0$. Sample predictions converge to the projection of $y$ onto the
span of the sampled parameter derivatives at $\theta_0$. Finite weights
attain strictly lower loss.
\end{proposition}

The hypothesis includes fully connected $\tanh$ networks of any positive
hidden depth with biases and linear output. On arbitrarily many inputs
ordered by distinct first coordinates, use one neuron per layer to
apply successive $\tanh$ functions to $s(x_1-\tau)$. As $s\to\infty$
the output approaches opposite nonzero constants on either side of $\tau$.
Thresholds between successive inputs and the constant output give
independent columns by row differences. Independence persists at finite
slope, and zero is realizable.

\begin{proof}
We write $H(\theta)=(g_\theta(x_i))_{i=1}^N$.
For generic $X$ the image has affine span $\R^N$. Indeed $N$ independent
function differences admit an invertible evaluation matrix since their
evaluation rows span $\R^N$. Its determinant is analytic, so its zero set
is null~\citep{mityagin2020}. Let $r$ be the maximum rank of $DH$ over all
$X,\theta$. By the same minor argument, generic $X$ admit points of rank
$r$. At some point of rank $r$, a second derivative must lie outside
$\operatorname{im}DH$.
Otherwise, by the constant rank theorem, a local image graph over its
tangent plane would have second derivatives tangent to the graph by the
chain rule and perpendicular to the base plane. Since projection onto
the base plane is injective on every graph tangent space, these derivatives
would vanish. Analyticity would put the whole image in an affine $r$-plane, impossible since $r<N$.
We can thus fix inputs and parameters at which an $r$-minor of $DH$
and an $(r+1)$-minor of the matrix augmented by second derivatives
are both nonzero. Analyticity in $\theta_0$ at these fixed inputs gives
both conditions for generic $\theta_0$. At each such reference,
analyticity in $X$ gives both conditions for generic inputs.

In the orthogonal splitting $T\oplus T^\perp$, $T=\operatorname{im}DH(\theta_0)$,
we write $H(\theta)-H(\theta_0)=(u,Q(u))$ locally, with $Du$ surjective,
$Q(0)=DQ(0)=0$ and $D^2Q(0)\ne0$. For $z_*$ the orthogonal projection of $y$ onto $T$, the polynomial
$k=-\langle y-z_*,D^2Q(0)[z_*,z_*]\rangle/2$ is generically nonzero
by polarization and independent choice of the two components of $y$.
Choosing columns of a minor of order $r$ that remains nonzero locally gives
a smoothly varying basis of $T$ and local graph coordinates depending smoothly
on $X$. Thus $k\ne0$ is open on this locus. Fubini gives full measure.
We set $\epsilon=\operatorname{sign}k$, $w=\epsilon a>0$, $s=1/w$, $z=au$.
The loss
\[
 G(s,z)=\tfrac12\|z-z_*\|^2+\tfrac12\|\epsilon Q(\epsilon sz)/s-(y-z_*)\|^2
\]
extends analytically with $G_s(0,z_*)=\kappa=|k|$. On a small closed
box $0\leq s\leq s_0$, $\|z-z_*\|\leq d$, we have $G_s\geq c>0$.
A sublevel with excess above $G(0,z_*)$ less than $\min(cs_0,d^2/2)$
avoids the sides and top since $G-G(0,z_*)\geq cs+\|z-z_*\|^2/2$. Local surjectivity of $u$
gives an open set of initial conditions strictly inside this sublevel
with $w_0$ arbitrarily large and $\theta$ in a small ball about $\theta_0$.

Until the trajectory leaves a larger closed ball in the same chart,
we write $p=G_z$ and
$A=Du(Du)^\top$. The Euclidean equations give
\[
 \dot w=s^2G_s-s\langle z,p\rangle,\qquad
 \dot\theta=-a(Du)^\top p,\qquad \dot z=(\dot w/w)z-w^2Ap.
\]
On the closed ball $\lambda I\le A\le MI$ for some $\lambda>0$.
All estimates are uniform in $w_0$ and the time of first exit.
Energy dissipation gives
$\int_0^t w^2\|p\|^2\leq C$. Integrating $(w^3)'=3G_s-3w\langle z,p\rangle$
yields $w^3\geq w_0^3+3ct-C\sqrt t\geq w_0^3/2+ct$ for large $w_0$.
Since $G_{zz}(0,z)=I$, we shrink the box so that
$M\|G_{zz}-I\|<\lambda/2$, giving $p^\top G_{zz}Ap\geq(\lambda/2)\|p\|^2$. Differentiation gives
$\dot p=-w^2G_{zz}Ap+O(w^{-3}+w^{-2}\|p\|)$, hence almost everywhere
$(\|p\|/w)'\leq-c_2w\|p\|+Cw^{-4}$ with $c_2>0$.
The lower bound for $w^3$ gives $\int_0^t w^{-4}\leq C/w_0$.
As $p$ stays bounded, integration gives
$\int_0^t\|\dot\theta\|\leq C\int_0^t w\|p\|\leq C'/w_0$.
For large $w_0$ this is smaller than the distance between the ball
boundaries, preventing exit. Since $s\to0$ and $\int_0^\infty w^2\|p\|^2<\infty$,
there is a sequence of times tending to infinity along which $p\to0$.
As $G_z(0,z)=z-z_*$, we have $z\to z_*$ along this sequence.
Monotonicity and the sublevel bound imply the same limit for the whole
flow. Averaging $(w^3)'$ gives $w^3/t\to3\kappa$ by Cauchy--Schwarz.
For small $s<0$ take $a=\epsilon/s$ and choose $\theta$ with
$u(\theta)=\epsilon s z_*$ by local surjectivity. These finite weights give
$G(s,z_*)<G(0,z_*)$ since $G_s(0,z_*)>0$.
\end{proof}

\section{Proofs of the initialization probability bounds}
\label{app:probability}
\subsection{Gaussian initialization of the regression network}
\label{app:regression-probability}

\paragraph{Proof of Proposition~\ref{prop:regression-probability}.}
The signed weights $(w_j,z_j)$ have the same law as $(a_j,v_j)$.
Under equal variances each pair has uniform angle. The condition
$w_j>|z_j|$ cuts out a sector of angle $\pi/2$, giving the upper bound
$4^{-m}$ by independence. The bound for $\min_jw_j>1$ follows from
$\Phi(-x)\le e^{-x^2/2}$ for $x\ge0$.

For the lower bound we use the notation in the proof of
part~(ii) of the \DivThm{}. Put $T_0=\|\beta_*\|/\sqrt{3/2}$.
We choose a small fixed $\tau\in(0,1)$ and a large fixed $W$. For every
$j$ we require $\sqrt m\,w_j$ and $\sqrt m\,z_j$ to differ from $W$
and $T_0/W$, respectively, by relative errors less than $\tau$. Then
\[
 (1-\tau)^2T_0<T<(1+\tau)^2T_0,\quad
 w_j>|z_j|,\quad \|z\|\le 2T_0/W,\quad
 J:=\sum_j w_jz_j^2\le\frac{8T_0^2}{W\sqrt m}.
\]
Given these pairs, we require $\|u-\beta_*/T\|<\rho m^{-1/4}$.
For sufficiently small $\tau,\rho$ and large $W$, the direction
of $u$ lies in $K$, $\|z\|<d$, and $1<I<2$ since $\|\beta_*/T_0\|^2=3/2$.
Uniform Taylor bounds give $R-r_*=bX(Tu-\beta_*)+O(J)$ and
$H_{r_*}(z_j)=O(z_j^2)$. The identity in \eqref{eq:regression-gap} yields
\[
 E-E_*\le C_1(\|Tu-\beta_*\|^2+J+J^2)
 \le C_2(\rho^2+W^{-1})/\sqrt m ,
\]
with constants independent of $m,\rho,W$ in this range. Increasing $W$
and reducing $\rho$ makes $C_2(\rho^2+W^{-1})<\delta$, as required in
\eqref{eq:regression-region}.

Each scaled pair has probability at least $q>0$ of lying in its fixed
rectangle, uniformly in $m$ because its variance lies in $[c_0,C_0]$.
By independence, conditional on these pairs the ball for $u$ has probability at least
$q_1m^{-(p+1)/4}$ for a constant $q_1>0$, since the Gaussian density
is bounded below on the compact set containing all these balls.
The product $q^m q_1m^{-(p+1)/4}$ is at least $e^{-Cm}$ since $p$ is fixed.

For variances $1/m$ and $1$, the probability per rectangle is at least
$q_2/\sqrt m$ for some $q_2>0$, since the density of $\sqrt m\,z_j$
on its fixed interval is bounded below by a positive constant times
$m^{-1/2}$. In standard normal coordinates $(\sqrt m\,w_j,z_j)$ the
sector $w_j>|z_j|$ has half-angle $\arctan(1/\sqrt m)$ and probability
$\arctan(1/\sqrt m)/\pi$. Both probability bounds thus have logarithm
$-\tfrac12m\log m+O(m)$.\hfill\BlackBox

For a fixed width, suppose the entries $\theta_k(0)$ of $(u,a,v)$ are
independent with laws $\mathcal N(0,s_k^2)$, $s_k>0$. Any box $\prod_k(l_k,h_k)\subset V_m$ with $l_k<h_k$ gives
the finite-width bound
$\mathbb P(V_m)\ge\prod_k[\Phi(h_k/s_k)-\Phi(l_k/s_k)]>0$ by independence.
Such a box exists by openness and nonemptiness.

\subsection{One line and several interacting lines}
\label{app:line-probability}

\paragraph{Proof of Proposition~\ref{prop:line-probability} and
Corollary~\ref{cor:stochastic-divergence}.}
By~\eqref{eq:projection-loss}, the two zeros $z_-<z_+$ of $L'$ satisfy
$z_-z_+=-1$. Every solution with $z_0>z_-$ moves monotonically toward
$z_+$ or stays there. The point $z_-$ is stationary. Thus divergence
occurs exactly for $z_0<z_-$. Integrating the Gaussian density gives
$\Phi(z_-/s)>\Phi(-1/s)$, with equality approached for $a=b=1$ as $c\downarrow1$.
For fixed data this probability tends to zero as $s\downarrow0$.

For a line uniform in angle, we use $z=\tan\theta$ for
$|\theta|\le\pi/4$ modulo $\pi$. The divergent interval in this chart
has length $\arctan z_-+\pi/4$. In the chart $u=\cot\theta$ the unstable
slope $1/z_-<-1$ lies outside the initial range $[-1,1]$. Dividing
the first length by $\pi$ gives~\eqref{eq:divergence-probability}.

For the four points, each sample $\pm(1,h)$, $h=2,3$, has loss
$(h-z)^2/(1+z^2)$ with derivative $2(z-h)(1+hz)/(1+z^2)^2>0$
for $z<-1/2$. The iterates decrease. At a finite limit both derivatives
would be bounded away from zero, contradicting the infinite step sum.
The limiting and minimum losses follow from $a=1$, $b=5/2$ and $c=13/2$.
Conversely, take only the sample $(1,2)$. The slope $-1/2$ is stationary.
For $z>-1/2$ we have
\[
 z^+-2=(1-\eta g(z))(z-2),\qquad
 g(z)=2(1+2z)/(1+z^2)^2 .
\]
Since $2z\le1+z^2$, we have $0<g(z)\le4$. The constant step
$\eta=1/4$ keeps the iterates between $z_0$ and $2$. Thus $z_0<-1/2$ is also
necessary for the guarantee over all sequences and schedules.\hfill\BlackBox

\paragraph{Proof of Proposition~\ref{prop:coupled-probability}.}
\label{proof:coupled-probability}
Every batch average has derivative at least $c_j/(1+z_j^2)$ in $z_j$
on the stated interval. Thus $z_j$ decreases and cannot have a finite
limit, by the preceding argument or its time integral for flow.
The slope vector field is bounded since the angular derivatives are
bounded on a compact space. By independence, the probability that at
least one $z_j(0)\le-d_j$ is $1-\prod_j\Phi(d_j/s_j)$. In the angular
metric we have $\dot\theta_j\le-c_j$ up to and including the missing
line by continuity, so crossing occurs by time $(\theta_j(0)+\pi/2)/c_j$.

For the eight lines, the two interaction terms involving $\theta_j$
contribute at most $1/10$ in absolute value to its derivative. For
$w=-z_j\ge .52$ the remaining derivative satisfies
\[
 \frac{2(w+h_{ij})(h_{ij}w-1)}{1+w^2}
 \ge\frac{2(w+2)(2w-1)}{1+w^2}>\frac3{20}.
\]
The last inequality is equivalent to $77w^2+120w-83>0$, which holds
at $.52$ and persists for larger $w$. The difference gives the claimed
$.05$ bound.\hfill\BlackBox

\subsection{Probability of the BoolQ divergence region}
\label{app:boolq-probability}

\paragraph{Proof of Proposition~\ref{prop:boolq-probability}.}
The coordinates in the chart of run 16 are
$z=G_1/G_2$, $a=q_2H_1/H_3$ and $w=-H_2/H_3$.
Apart from ties of probability zero, this chart is selected exactly
when $|z|,|a|,|w|<1$, which excludes $T$. The slope $z$ has density
$1/[\pi(1+z^2)]$. Set $s=a\sqrt{1+z^2}=\operatorname{sign}(G_2)H_1/H_3$.
Conditional on $G$, the pair $(s,w)$ has density
$1/[2\pi(1+s^2+w^2)^{3/2}]$ by reflection symmetry and integration
over $H_3$ with Jacobian $H_3^2$. Thus $(s,w)$ is independent of $z$ and
\[
 p_B=\int_{B\cap(-1,1)^3}
 \frac{dz\,da\,dw}{2\pi^2\sqrt{1+z^2}\,[1+(1+z^2)a^2+w^2]^{3/2}} .
\]
Let $H(s,w)=\arctan(sw/\sqrt{1+s^2+w^2})$. Since
$\partial_s\partial_w H=(1+s^2+w^2)^{-3/2}$, the integral at fixed $z$
over a rectangle is the four-corner difference of $H$ divided by $2\pi^2(1+z^2)$.
Write $[l_a,u_a]\times[l_w,u_w]$ for the section of $B$ at $z$ with
upper bounds capped at one, ignoring null boundaries and taking reversed
intervals to be empty. On each of 4,096 equal subintervals $[x,y]$ of
$[.09,.70]$, $l_a$ decreases and the other endpoints are nondecreasing.
Thus for $x\le z\le y$ the section contains
$[l_a(x),u_a(x)]\times[l_w(y),u_w(x)]$ and lies inside
$[l_a(y),u_a(y)]\times[l_w(x),u_w(y)]$, even when the section at $y$ is empty.
The integrand decreases in $z$ for fixed $a,w$.
Using the right endpoint on the inner rectangle and the left on the
outer gives the stated bounds (\nolinkurl{check_initialization.py}).
Corollary~\ref{cor:boolq-flow} gives divergence on this event.\hfill\BlackBox

\subsection{Divergence probabilities for subspace reconstruction}
\label{app:paired-probability}

\paragraph{Proof of Corollary~\ref{cor:gr64}.}
Since the graph chart is a local diffeomorphism, a finite critical
point represents a critical subspace on the Grassmannian.
Differentiating $\tr(Q^\top CQ)$ along all $T$ with $Q^\top T=0$ gives
$(I-P_V)CQ=0$. Thus $V$ is invariant under $C$ and spanned by eigenvectors,
since the eigenvalues are distinct. In a paired chart, omitting a pair
would make its pivot coordinate vanish on $V$. Invertibility of the pivot
projection therefore forces exactly one eigenvector per pair. Hence $X$
is diagonal and $\ell(X)\ge b$ at every finite critical point.

The leading $r$ eigenvectors give loss
$(2r)^{-1}\sum_{i=r+1}^{2r}\lambda_i<b$ since $2j\le r+j$, strictly for $j<r$.
Adding $\varepsilon I_r$ to the
pivot block of their basis gives subspaces in the chart for all sufficiently
small $\varepsilon>0$, since the determinant is monic in $\varepsilon$.
Continuity gives a nonempty open set $\{\ell<b\}$. For any $X_0$ in it,
the closed set $\{\ell\le\ell(X_0)\}$ is forward invariant and contains no
critical point. Part~(i) of the \DivThm{} applies since $\ell\ge0$.\hfill\BlackBox

\paragraph{Proof of Proposition~\ref{prop:gr64-matrix}.}
\label{proof:gr64-matrix}
On $\Gr(k,n)$ the same critical point calculation gives finitely many
critical subspaces. If the leading subspace lies outside the chart, each
finite critical subspace retains an eigenvector $u_j$ and omits some
$u_i$ with $\lambda_i>\lambda_j$. Rotating $u_j$ toward $u_i$ by a small
angle $s$ stays in the chart and changes $L$ by
$-(\lambda_i-\lambda_j)\sin^2(s)/n$. At the critical point the Hessian
on this tangent vector equals $-2(\lambda_i-\lambda_j)/n<0$.
Part~(iii) of the \DivThm{} applies on the entire chart.
In particular, for every $r\ge2$ the leading $r$ eigenvectors omit the
last pair, so their span lies outside every paired chart.

We use $Y,A_X,B_X,P_X$ of Section~\ref{sec:grassmann-chart} and put
$Z=\binom{-X^\top}{I}$. Since $I-P_X=ZA_X^{-1}Z^\top$, the projector
derivative in that section gives
\begin{equation}
 \dot X=-\nabla\ell(X)=r^{-1}A_X^{-1}Z^\top CYB_X^{-1}.
 \label{eq:paired-flow}
\end{equation}
Let $D$ project onto the first $k$ coordinate axes in $\R^r$. Then
$H=\diag(D,D)$ projects onto the first $2k$ eigenvectors even in rotated
paired charts. Differentiating $S_k=\tr(X^\top DX)-\tr(X^\top XD)$
gives $\nabla S_k=2(DX-XD)=2Z^\top HY$. Hence
\[
 \frac r2\dot S_k=\tr(P_XH(I-P_X)C)
 =\sum_{i\le 2k<j}(\lambda_i-\lambda_j)|u_i^\top P_Xu_j|^2\ge0.
\]
The last identity follows by expanding in the eigenbasis and using
$P_X^2=P_X$. If $S_k(X_0)>0$, the closed set
$\{S_k\ge S_k(X_0)\}$ is invariant and excludes every diagonal matrix.
Part~(i) of the \DivThm{} gives divergence. This test adds points
with $\ell>b$. Indeed, diagonal matrices can approximate the choice of the
weaker eigenline in every pair. A small nonzero entry in position $(1,r)$
keeps the loss above $b$ and makes all $S_k$ positive.

Write $d_i=\sum_j(X_{ij}^2-X_{ji}^2)$. Then $\sum_i d_i=0$ and
$S_k=\sum_{i\le k}d_i$. Almost surely $0,S_1,\ldots,S_{r-1}$ are distinct.
Each equality is the zero set of a nonzero polynomial, as one sees by
placing a single nonzero entry with row inside the intervening index
block and column outside it. Exactly one cyclic shift of the $d_i$
has all proper partial sums nonpositive. It starts just after the
largest partial sum. Simultaneously shifting rows and columns
shifts the $d_i$ cyclically. By invariance all proper partial sums are
nonpositive with probability $1/r$, so $\max_{k<r}S_k>0$ with probability
$1-1/r$.\hfill\BlackBox

\paragraph{A criterion in unrotated coordinates.}
If the pivots and remaining axes are eigenvectors, write $C=\diag(C_1,C_2)$,
$D=C_2X-XC_1$ and $J(X)=\tr(C_2XX^\top)-\tr(C_1X^\top X)$.
The only finite critical point is $0$. With $\gamma>0$ the smallest
gap between distinct eigenvalues, $\nabla J=2D$ and $D=Z^\top CY$ give
\[
 \frac r2\dot J=\|A_X^{-1/2}D B_X^{-1/2}\|_F^2
 \ge\frac{\gamma^2\|X\|_F^2}{(1+\|X\|_F^2)^2}.
\]
Thus $J>0$ at any time implies divergence by part~(i) of the \DivThm{}.
Conversely, the energy bound and Cauchy--Schwarz give
$\|X(t)\|_F^2\le K(1+t)$ for some $K>0$. On a divergent trajectory
$\|X\|_F\ge1$ eventually, so the last lower bound is at least
$\gamma^2/(4K(1+t))$ and $J\to\infty$. Hence the entire divergent set
is the increasing union of $\{X_0:J(X(n))>0\}$ for integers $n\ge0$,
each open by continuous dependence on $X_0$.

\paragraph{Proof of Proposition~\ref{prop:gr64-angles}.}
\label{proof:gr64-angles}
In the initial frame, rows belonging to different pairs are orthogonal.
Thus the pivoted QR procedure in Appendix~\ref{app:gr64} selects the
larger absolute component in each pair. The resulting graph entries
have magnitude at most one, so no swap occurs.
Since $C$ only mixes the two axes within each pair, \eqref{eq:paired-flow}
preserves diagonal matrices. In a single plane write $\theta$ for the
angle from $u_{2j-1}$ and $\Delta_j=\lambda_{2j-1}-\lambda_{2j}>0$.
The contribution to $\ell$ is
$(\lambda_{2j}+\Delta_j\sin^2\theta)/(2r)$. For pivot angle $p=\tau$
or $\tau+\pi/2$ take $\psi=\theta-p$ modulo $\pi$ in $(-\pi/2,\pi/2)$, with
$|\psi(0)|<\pi/4$ except at ties. The coordinate is $\pm\tan\psi$,
so its Euclidean gradient flow satisfies
\[
 \dot\psi=-\frac{\Delta_j}{2r}\cos^4\psi\,\sin(2(p+\psi)).
\]
With the first pivot the line tends to $\theta=0$ at a finite coordinate.
With the second pivot and $\tau=0$, the slope diverges on both sides of
the stationary line $\psi=0$, a total interval length of $\pi/2$.
For the second pivot and $\tau>0$ the stationary line $\psi=-\tau$
separates trajectories tending to the chart boundary $-\pi/2$ from those
tending to the finite minimizer $\pi/2-\tau$. The divergent interval is
$-\pi/4<\psi<-\tau$, of length $\pi/4-\tau$. Its boundary limit has
$\theta=\tau$, so the angular descent speed is strictly positive in
magnitude throughout the closed arc from the initial line to this limit.
Consequently angular flow crosses it in finite time. This improves the
fit in the plane while preserving one line per pair, which excludes the
global optimum. Ties and stationary lines have probability zero.
Dividing the divergent lengths by $\pi$ and using independence gives
the stated formula.\hfill\BlackBox

Comparing the stored binary64 angles (seeds 31201 through 31204)
with rational bounds on multiples of $\pi/8$ gives divergence counts
$(36,31,40,35)$ at $\tau=0$ and $(10,12,7,7)$ at $\tau=\pi/8$.
The reconstructed pivots match all 48 initial records for fixed-chart
SGD. As a numerical check, the initial Frobenius norms agree within $10^{-12}$
(\nolinkurl{check_regions.py}).

\subsection{Probabilities for measured feature pairs}
\label{app:measured-probability}

\paragraph{Proof of Proposition~\ref{prop:measured-probability}.}
We treat the stored covariance entries $c>a>0$ and $b>0$ in
\nolinkurl{evidence/regions.json} as exact binary fractions.
For $\delta=c-a$, Proposition~\ref{prop:line-probability} gives the
probability $\Phi(-x)$ with $x=2b/(\delta+\sqrt{\delta^2+4b^2})\in(0,1)$.
We bound the square root between successive multiples of $10^{-12}$
by integer squaring. To evaluate
$\Phi(-x)=1/2-(2\pi)^{-1/2}\int_0^x e^{-t^2/2}\,dt$,
we integrate 24 terms of the alternating series up to the lower bound
on $x$ and 25 up to the upper bound. These bound the integral from
below and above, respectively. We bound $\pi/4$ by the alternating series for
$\arctan(1/2)+\arctan(1/3)$. The resulting intervals determine the
rounded values in the proposition. In table order, $18$ of $24$,
$228$ of $257$, $12$ of $16$ and $0$ of $6$ pairs exceed $.30$.
The probability interval for worst symmetry and worst concave points
in WDBC lies inside $(.16326,.16328)$ and strictly below every other interval
(\nolinkurl{check_regions.py}).\hfill\BlackBox


\begin{thebibliography}{99}

\bibitem[Absil et~al.(2005)]{absil2005}
P.-A. Absil, Robert Mahony, and Ben Andrews.
\newblock \href{https://doi.org/10.1137/040605266}{Convergence of the iterates of descent methods for analytic cost functions.}
\newblock \emph{SIAM Journal on Optimization}, 16(2):531--547, 2005.

\bibitem[Absil et~al.(2008)]{absil2008}
P.-A. Absil, Robert Mahony, and Rodolphe Sepulchre.
\newblock \href{https://sites.uclouvain.be/absil/amsbook/}{\emph{Optimization Algorithms on Matrix Manifolds}.}
\newblock Princeton University Press, 2008.

\bibitem[Amari(1998)]{amari1998}
Shun-ichi Amari.
\newblock \href{https://doi.org/10.1162/089976698300017746}{Natural gradient works efficiently in learning.}
\newblock \emph{Neural Computation}, 10(2):251--276, 1998.

\bibitem[An et~al.(2026)]{an2026}
Kang An, Jiaxiang Li, Donald Goldfarb, and Shiqian Ma.
\newblock \href{https://arxiv.org/abs/2605.04418v2}{Demystifying manifold constraints in LLM pre-training.}
\newblock arXiv:2605.04418v2, 2026.

\bibitem[Armenta et~al.(2022)]{armenta2022}
Marco Armenta, Thomas Br\"ustle, Souheila Hassoun, and Markus Reineke.
\newblock \href{https://doi.org/10.1016/j.laa.2022.05.018}{Double framed moduli spaces of quiver representations.}
\newblock \emph{Linear Algebra and its Applications}, 650:98--131, 2022.

\bibitem[Bonnabel(2013)]{bonnabel2013}
Silv\`ere Bonnabel.
\newblock \href{https://doi.org/10.1109/TAC.2013.2254619}{Stochastic gradient descent on Riemannian manifolds.}
\newblock \emph{IEEE Transactions on Automatic Control}, 58(9):2217--2229, 2013.

\bibitem[Bottou et~al.(2018)]{bottou2018}
L\'eon Bottou, Frank E. Curtis, and Jorge Nocedal.
\newblock \href{https://doi.org/10.1137/16M1080173}{Optimization methods for large-scale machine learning.}
\newblock \emph{SIAM Review}, 60(2):223--311, 2018.

\bibitem[Boumal(2023)]{boumal2023}
Nicolas Boumal.
\newblock \href{https://www.nicolasboumal.net/book/}{\emph{An Introduction to Optimization on Smooth Manifolds}.}
\newblock Cambridge University Press, 2023.

\bibitem[Clark et~al.(2019)]{clark2019boolq}
Christopher Clark, Kenton Lee, Ming-Wei Chang, Tom Kwiatkowski, Michael Collins,
and Kristina Toutanova.
\newblock \href{https://doi.org/10.18653/v1/N19-1300}{BoolQ: Exploring the surprising difficulty of natural yes/no questions.}
\newblock In \emph{Proceedings of NAACL-HLT}, volume 1, pages 2924--2936, 2019.

\bibitem[Craw(2011)]{craw2011}
Alastair Craw.
\newblock \href{https://doi.org/10.1215/00127094-2010-217}{Quiver flag varieties and multigraded linear series.}
\newblock \emph{Duke Mathematical Journal}, 156(3):469--500, 2011.

\bibitem[Dereich and Kassing(2024)]{dereich2024}
Steffen Dereich and Sebastian Kassing.
\newblock \href{https://doi.org/10.4208/jml.240109}{Convergence of stochastic gradient descent schemes for \L{}ojasiewicz-landscapes.}
\newblock \emph{Journal of Machine Learning}, 3(3):245--281, 2024.

\bibitem[De~Vito et~al.(2008)]{devito2008}
S. De Vito, E. Massera, M. Piga, L. Martinotto, and G. Di Francia.
\newblock \href{https://doi.org/10.1016/j.snb.2007.09.060}{On field calibration of an electronic nose for benzene estimation
in an urban pollution monitoring scenario.}
\newblock \emph{Sensors and Actuators B: Chemical}, 129(2):750--757, 2008.

\bibitem[Edelman et~al.(1998)]{edelman1998}
Alan Edelman, Tom\'as A. Arias, and Steven T. Smith.
\newblock \href{https://math.mit.edu/~edelman/publications/geometry_of_algorithms.pdf}{The geometry of algorithms with orthogonality constraints.}
\newblock \emph{SIAM Journal on Matrix Analysis and Applications}, 20(2):303--353, 1998.

\bibitem[He et~al.(2025)]{he2025}
Chang He, Jiaxiang Li, Bo Jiang, Shiqian Ma, and Shuzhong Zhang.
\newblock \href{https://arxiv.org/abs/2508.03048v2}{On relatively smooth optimization over Riemannian manifolds.}
\newblock arXiv:2508.03048v2, 2025.

\bibitem[Hoeffding(1963)]{hoeffding1963}
Wassily Hoeffding.
\newblock \href{https://doi.org/10.1080/01621459.1963.10500830}{Probability inequalities for sums of bounded random variables.}
\newblock \emph{Journal of the American Statistical Association}, 58(301):13--30, 1963.

\bibitem[Jeffreys and Lau(2023a)]{jeffreys2021quiver}
George Jeffreys and Siu-Cheong Lau.
\newblock \href{https://doi.org/10.1007/s10208-022-09587-3}{K\"ahler geometry of framed quiver moduli and machine learning.}
\newblock \emph{Foundations of Computational Mathematics}, 23(5):1899--1957, 2023a.
Revised version \href{https://arxiv.org/abs/2101.11487v3}{arXiv:2101.11487v3}, 5 December 2026.

\bibitem[Jeffreys and Lau(2023b)]{jeffreys2023uniform}
George Jeffreys and Siu-Cheong Lau.
\newblock Noncommutative geometry of computational models and uniformization for framed quiver varieties.
\newblock \emph{Pure and Applied Mathematics Quarterly}, 19(2):731--789, 2023b.
\newblock Revised version \href{https://arxiv.org/abs/2201.05900v2}{arXiv:2201.05900v2}, 6 December 2026.

\bibitem[Ji and Telgarsky(2019)]{ji2019}
Ziwei Ji and Matus Telgarsky.
\newblock \href{https://proceedings.mlr.press/v99/ji19a.html}{The implicit bias of gradient descent on nonseparable data.}
\newblock In \emph{Proceedings of the Thirty-Second Conference on Learning Theory},
volume 99 of \emph{Proceedings of Machine Learning Research}, pages 1772--1798, 2019.

\bibitem[Ji and Telgarsky(2020)]{ji2020}
Ziwei Ji and Matus Telgarsky.
\newblock \href{https://proceedings.neurips.cc/paper/2020/hash/c76e4b2fa54f8506719a5c0dc14c2eb9-Abstract.html}{Directional convergence and alignment in deep learning.}
\newblock In \emph{Advances in Neural Information Processing Systems}, volume 33, 2020.

\bibitem[Jiang et~al.(2017)]{jiang2017}
Bo Jiang, Shiqian Ma, Anthony Man-Cho So, and Shuzhong Zhang.
\newblock \href{https://arxiv.org/abs/1705.09059}{Vector transport-free SVRG with general retraction for Riemannian optimization: Complexity analysis and practical implementation.}
\newblock arXiv:1705.09059, 2017.

\bibitem[Johansson(2017)]{johansson2017arb}
Fredrik Johansson.
\newblock \href{https://doi.org/10.1109/TC.2017.2690633}{Arb: Efficient arbitrary-precision midpoint-radius interval arithmetic.}
\newblock \emph{IEEE Transactions on Computers}, 66(8):1281--1292, 2017.

\bibitem[Josz and Li(2023)]{josz2023}
C\'edric Josz and Xiaopeng Li.
\newblock \href{https://doi.org/10.1137/22M1479531}{Certifying the absence of spurious local minima at infinity.}
\newblock \emph{SIAM Journal on Optimization}, 33(3):1416--1439, 2023.

\bibitem[Kingma and Ba(2015)]{kingma2015}
Diederik P. Kingma and Jimmy Ba.
\newblock \href{https://arxiv.org/abs/1412.6980}{Adam: A method for stochastic optimization.}
\newblock In \emph{International Conference on Learning Representations}, 2015.

\bibitem[Kranz et~al.(2025)]{kranz2025}
Julian Kranz, Davide Gallon, Steffen Dereich, and Arnulf Jentzen.
\newblock \href{https://doi.org/10.52202/085713-0138}{SAD neural networks: Divergent gradient flows and asymptotic optimality via o-minimal structures.}
\newblock In \emph{Advances in Neural Information Processing Systems}, volume 38, 2025.
Corrected version \href{https://arxiv.org/abs/2505.09572v3}{arXiv:2505.09572v3}, 12 January 2026.

\bibitem[Lau(2026)]{lau2026verification}
Siu-Cheong Lau.
\newblock Lean verification map for \emph{Divergence of Learning Dynamics and Compactification on Quiver Moduli}.
\newblock Boston University, 2026.\newline
\url{https://math.bu.edu/people/lau/Lau/Divergence_Verification.html}.

\bibitem[Ledesma et~al.(2023)]{ledesma2023}
Guido G. E. Ledesma, Dahisy V. S. Lima, Margarida P. Mello,
Ketty A. de Rezende, and Mariana R. da Silveira.
\newblock \href{https://coloquio34.impa.br/pdf/34CBM10-eBook.pdf}{\emph{Homotopical Dynamics for Gradient-like Flows}.}
\newblock 34th Brazilian Mathematics Colloquium, volume~10. IMPA, 2023.

\bibitem[Ledoux et~al.(2010)]{ledoux2009}
Veerle Ledoux, Simon J. A. Malham, and Vera Th\"ummler.
\newblock \href{https://arxiv.org/abs/0710.1037}{Grassmannian spectral shooting.}
\newblock \emph{Mathematics of Computation}, 79:1585--1619, 2010.

\bibitem[Lee et~al.(2016)]{lee2016}
Jason D. Lee, Max Simchowitz, Michael I. Jordan, and Benjamin Recht.
\newblock \href{https://proceedings.mlr.press/v49/lee16.html}{Gradient descent only converges to minimizers.}
\newblock In \emph{Proceedings of the 29th Annual Conference on Learning Theory}, volume 49 of \emph{Proceedings of Machine Learning Research}, pages 1246--1257, 2016.

\bibitem[Levin et~al.(2025)]{levin2025}
Eitan Levin, Joe Kileel, and Nicolas Boumal.
\newblock \href{https://doi.org/10.1007/s10107-024-02058-3}{The effect of smooth parametrizations on nonconvex optimization landscapes.}
\newblock \emph{Mathematical Programming}, 209:63--111, 2025.

\bibitem[Liang et~al.(2022)]{liang2022}
Shiyu Liang, Ruoyu Sun, and R.~Srikant.
\newblock \href{https://doi.org/10.1137/19M1299074}{Revisiting landscape analysis in deep neural networks: Eliminating decreasing paths to infinity.}
\newblock \emph{SIAM Journal on Optimization}, 32(4):2797--2827, 2022.

\bibitem[Lyu and Li(2020)]{lyu2020}
Kaifeng Lyu and Jian Li.
\newblock \href{https://arxiv.org/abs/1906.05890}{Gradient descent maximizes the margin of homogeneous neural networks.}
\newblock In \emph{International Conference on Learning Representations}, 2020.

\bibitem[Martinelli et~al.(2025)]{martinelli2025}
Flavio Martinelli, Alexander van Meegen, Berfin \c{S}im\c{s}ek, Wulfram Gerstner, and Johanni Brea.
\newblock \href{https://arxiv.org/abs/2506.14951v4}{Flat channels to infinity in neural loss landscapes.}
\newblock In \emph{Advances in Neural Information Processing Systems}, volume 38, 2025.
Revised version arXiv:2506.14951v4, 8 May 2026.

\bibitem[Merity et~al.(2017)]{merity2017}
Stephen Merity, Caiming Xiong, James Bradbury, and Richard Socher.
\newblock \href{https://arxiv.org/abs/1609.07843}{Pointer sentinel mixture models.}
\newblock In \emph{International Conference on Learning Representations}, 2017.
\newblock Data from \href{https://huggingface.co/datasets/Salesforce/wikitext/tree/b08601e04326c79dfdd32d625aee71d232d685c3/wikitext-2-raw-v1}{WikiText-2 raw v1, revision \texttt{b08601e04326}}.

\bibitem[Mityagin(2020)]{mityagin2020}
Boris S. Mityagin.
\newblock \href{https://doi.org/10.1134/S0001434620030189}{The zero set of a real analytic function.}
\newblock \emph{Mathematical Notes}, 107:529--530, 2020.

\bibitem[Panageas et~al.(2019)]{panageas2019}
Ioannis Panageas, Georgios Piliouras, and Xiao Wang.
\newblock \href{https://proceedings.neurips.cc/paper_files/paper/2019/hash/3fb04953d95a94367bb133f862402bce-Abstract.html}{First-order methods almost always avoid saddle points\textup{:} The case of vanishing step-sizes.}
\newblock In \emph{Advances in Neural Information Processing Systems}, volume 32, 2019.

\bibitem[Petersen et~al.(2021)]{petersen2021}
Philipp Petersen, Mones Raslan, and Felix Voigtlaender.
\newblock \href{https://doi.org/10.1007/s10208-020-09461-0}{Topological properties of the set of functions generated by neural networks of fixed size.}
\newblock \emph{Foundations of Computational Mathematics}, 21:375--444, 2021.

\bibitem[Qwen Team(n.d.)]{qwen25instruct}
Qwen Team.
\newblock \emph{Qwen2.5-0.5B-Instruct}. Model weights and tokenizer.
\newblock \href{https://huggingface.co/Qwen/Qwen2.5-0.5B-Instruct/tree/7ae557604adf67be50417f59c2c2f167def9a775}{Hugging Face, revision \texttt{7ae557604adf}}.

\bibitem[Reineke(2008)]{reineke2008framed}
Markus Reineke.
\newblock \href{https://doi.org/10.1016/j.jalgebra.2008.01.025}{Framed quiver moduli, cohomology, and quantum groups.}
\newblock \emph{Journal of Algebra}, 320(1):94--115, 2008.

\bibitem[Robbins and Siegmund(1971)]{robbins1971}
Herbert Robbins and David Siegmund.
\newblock \href{https://doi.org/10.1016/B978-0-12-604550-5.50015-8}{A convergence theorem for non negative almost supermartingales and some applications.}
\newblock In \emph{Optimizing Methods in Statistics}, pages 233--257. Academic Press, 1971.

\bibitem[Soudry et~al.(2018)]{soudry2018}
Daniel Soudry, Elad Hoffer, Mor Shpigel Nacson, Suriya Gunasekar, and Nathan Srebro.
\newblock \href{https://jmlr.org/papers/v19/18-188.html}{The implicit bias of gradient descent on separable data.}
\newblock \emph{Journal of Machine Learning Research}, 19(70):1--57, 2018.

\bibitem[Trager et~al.(2020)]{trager2020}
Matthew Trager, Kathl\'en Kohn, and Joan Bruna.
\newblock \href{https://arxiv.org/abs/1910.01671}{Pure and spurious critical points: A geometric study of linear networks.}
\newblock In \emph{International Conference on Learning Representations}, 2020.

\bibitem[Usevich and Markovsky(2014)]{usevich2014}
Konstantin Usevich and Ivan Markovsky.
\newblock \href{https://doi.org/10.1016/j.automatica.2014.04.010}{Optimization on a Grassmann manifold with application to system identification.}
\newblock \emph{Automatica}, 50(6):1656--1662, 2014.

\bibitem[Wang et~al.(2022)]{wang2022}
Bokun Wang, Shiqian Ma, and Lingzhou Xue.
\newblock \href{https://jmlr.org/papers/v23/21-0314.html}{Riemannian stochastic proximal gradient methods for nonsmooth optimization over the Stiefel manifold.}
\newblock \emph{Journal of Machine Learning Research}, 23(106):1--33, 2022.

\end{thebibliography}
\end{document}